\documentclass[11pt,a4paper]{article}
\usepackage[margin=2.45cm]{geometry}
\usepackage{authblk}
\usepackage{caption}
\usepackage{float}
\usepackage{needspace}
\usepackage[super,sort&compress]{natbib}
\setcitestyle{numbers,super}
\usepackage{amsmath,amssymb,amsfonts}
\usepackage{graphicx}
\usepackage{pdflscape}
\usepackage{pdfpages}
\usepackage{textcomp}
\usepackage{xcolor}
\usepackage{hyperref}

\usepackage{booktabs}
\usepackage{tabularx}
\usepackage{longtable}
\usepackage{ragged2e}
\usepackage{array}
\usepackage{multirow}
\usepackage{microtype}
\usepackage{fvextra}
\usepackage{seqsplit}
\usepackage[nohyperlinks]{acronym}
\newacro{AI}[AI]{artificial intelligence}
\newacro{HPC}[HPC]{high-performance computing}
\newacro{MLIP}[MLIP]{machine-learned interatomic potential}
\newacro{DFT}[DFT]{density functional theory}
\newacro{AL}[AL]{active learning}
\newacro{LLM}[LLM]{large language model}
\newacro{QE}[QE]{Quantum ESPRESSO}
\newacro{VASP}[VASP]{Vienna Ab initio Simulation Package}
\newacro{DOE}[DOE]{Department of Energy}
\newacro{NERSC}[NERSC]{National Energy Research Scientific Computing Center}
\newacro{OLCF}[OLCF]{Oak Ridge Leadership Computing Facility}
\newacro{ALCF}[ALCF]{Argonne Leadership Computing Facility}
\newacro{GNN}[GNN]{graph neural network}
\newacro{MLP}[MLP]{multilayer perceptron}
\newacro{MAE}[MAE]{mean absolute error}
\newacro{MC}[MC]{Monte Carlo}
\newacro{QMC}[QMC]{quantum Monte Carlo}
\newacro{MD}[MD]{molecular dynamics}
\newacro{ASE}[ASE]{Atomic Simulation Environment}
\newacro{SOAP}[SOAP]{Smooth Overlap of Atomic Positions}
\newacro{FIRE}[FIRE]{Fast Inertial Relaxation Engine}
\newacro{BFGS}[BFGS]{Broyden--Fletcher--Goldfarb--Shanno}
\newacro{SCF}[SCF]{self-consistent field}
\newacro{RMS}[RMS]{root mean square}
\newacro{BCC}[BCC]{body-centered cubic}
\newacro{FCC}[FCC]{face-centered cubic}
\newacro{PAW}[PAW]{projector augmented wave}
\newacro{API}[API]{application programming interface}
\newacro{CPU}[CPU]{central processing unit}
\newacro{PBE}[PBE]{Perdew--Burke--Ernzerhof}
\newacro{FU}[FU]{formula unit}
\newacro{PBS}[PBS]{Portable Batch System}
\newacro{HEA}[HEA]{high-entropy alloy}
\newacro{GGA}[GGA]{generalized-gradient approximation}
\newacro{MOF}[MOF]{metal--organic framework}
\newacro{GPU}[GPU]{graphics processing unit}
\newacro{CUDA}[CUDA]{Compute Unified Device Architecture}
\newacro{MPI}[MPI]{Message Passing Interface}
\newacro{PVC}[PVC]{Ponte Vecchio}
\newacro{GCD}[GCD]{graphics compute die}
\newacro{NVT}[NVT]{constant-particle-number, constant-volume, constant-temperature}
\newacro{REPL}[REPL]{read--eval--print loop}
\newacro{JSON}[JSON]{JavaScript Object Notation}
\newacro{JSONL}[JSONL]{JavaScript Object Notation Lines}
\newacro{HTTP}[HTTP]{Hypertext Transfer Protocol}
\newacro{NLP}[NLP]{natural language processing}
\newacro{FFTW}[FFTW]{Fastest Fourier Transform in the West}
\newacro{ELPA}[ELPA]{Eigenvalue SoLvers for Petaflop-Applications}
\newacro{GTL}[GTL]{GPU transport layer}
\newacro{XPU}[XPU]{Intel accelerated processing unit}
\newacro{DFTB}[DFTB]{density-functional tight binding}
\newacro{GFM}[GFM]{graph foundation model}
\newacro{MTL}[MTL]{multi-task learning}
\newacro{MPNN}[MPNN]{message-passing neural network}
\newacro{ADIOS2}[ADIOS2]{Adaptable Input/Output System 2}
\newacro{DDStore}[DDStore]{Distributed Data Store}
\newacro{NVMe}[NVMe]{non-volatile memory express}
\newacro{FP64}[FP64]{64-bit floating point}
\newacro{FP32}[FP32]{32-bit floating point}
\newacro{BF16}[BF16]{bfloat16}
\usepackage{tikz}
\usetikzlibrary{shapes.geometric, arrows.meta, positioning, fit, backgrounds}

\def\BibTeX{{\rm B\kern-.05em{\sc i\kern-.025em b}\kern-.08em
    T\kern-.1667em\lower.7ex\hbox{E}\kern-.125emX}}

\hypersetup{hidelinks}

\DeclareRobustCommand{\anubhav}[1]{\textcolor{black}{#1}}
\newcommand{\anubhavcolor}{\color{black}}
\DeclareRobustCommand{\vlad}[1]{\textcolor{black}{#1}}

\DeclareRobustCommand{\zekun}[1]{\textcolor{black}{#1}}
\begin{document}
\title{\anubhav{MATSIM-AGENTS: A \vlad{Scalable} Agentic AI Framework for Atomistic Materials Investigation}}
\author[1]{Massimiliano Lupo Pasini\thanks{Corresponding author: lupopasinim@ornl.gov}}
\author[2]{Zekun Chen}
\author[2]{Anubhav Jain}
\affil[1]{Computational Sciences and Engineering Division, Oak Ridge National Laboratory, USA}
\affil[2]{Energy Storage and Distributed Resources, Lawrence Berkeley National Laboratory, USA}
\date{}
\maketitle
\begin{abstract}
We present \textsc{matsim-agents}, an open-source agentic \ac{AI} framework for atomistic materials investigation on leadership-class \ac{HPC} systems. The framework integrates \acp{LLM}, \acp{MLIP}, and first-principles simulations to automate scientific hypothesis generation, numerical investigation, evidence assessment, and adaptive exploration. We illustrate \vlad{the framework performance} across \anubhav{six representative material systems} through evaluations of scientific reasoning, evidence-based decisions, iterative structural exploration, and computational scalability. \textsc{matsim-agents} advances scalability through distributed HPC execution, portability across heterogeneous computing environments, deployment flexibility through locally hosted or remotely accessed LLMs, and backend flexibility through interchangeable simulation methods. \anubhav{Together, these capabilities will enable scalable, evidence-driven atomistic materials investigations by integrating scientific reasoning, numerical simulations, and adaptive computational decision-making within a unified infrastructure.}
\end{abstract}
\begingroup\anubhavcolor{}\noindent\textbf{Keywords:} automated materials investigation; atomistic materials; large language models; machine-learned interatomic potentials; \vlad{agentic AI}; evidence-grounded reasoning; high-performance computing.\endgroup{}
\par\bigskip
% Treat the abstract and the main text as separate acronym scopes.
% Expand each acronym at its first use in the Introduction or later, then use its abbreviation.
\acresetall
\section{Introduction}
\label{sec:intro}
\begingroup\anubhavcolor{}Materials discovery increasingly uses high-throughput computation, learned surrogate models, and generative methods to propose compositions and atomic structures. Promising \vlad{compositions} must then be tested for physical feasibility, \vlad{since} a structure with a low formation energy may still be unstable against competing phases, distort under relaxation, exhibit electronic or magnetic states inconsistent with the assumptions of the calculation, or owe its apparent performance to extrapolation beyond a surrogate's reliable domain\zekun{~\cite{zunger2019fantasy,bartel2020stability}}. Computational materials investigation establishes which properties and mechanisms are supported, under what conditions, and with what uncertainty. It also guides discovery by rejecting unsupported explanations, prioritizing feasible structures, and selecting calculations that distinguish competing hypotheses.\endgroup{}

\begingroup\anubhavcolor{}Establishing the physical evidence needed to assess \vlad{these competing} hypotheses requires repeated numerical simulations, interpretation of their outcomes, and decisions about subsequent investigations, creating substantial computational and human bottlenecks. \Ac{DFT} is one of several first-principles methods and provides electronic-structure-based energies, forces and related observables~\cite{hohenberg1964,kohn1965,kresse1996vasp,giannozzi2009qe}, while \ac{MD} enables dynamical sampling with interatomic or electronic-structure-based forces~\cite{verlet1967,car1985}. \Acp{MLIP} make larger-scale sampling practical by approximating reference atomistic calculations, but their reliability depends on training coverage, fidelity and the predicted observable. Established approaches range from neural-network and Gaussian approximation potentials to equivariant message-passing architectures and broad-domain pretrained models~\cite{behler2007,bartok2010,zhang2018deepmd,bartok2013soap,grisafi2018,musil2021,thomas2018tfn,geiger2022e3nn,schutt2018,batzner2022,batatia2022,chen2022m3gnet,deng2023,batatia2023macemp,wood2025uma}. Selecting between inexpensive surrogate evaluations and more costly DFT verification, judging evidentiary sufficiency, reconciling failed calculations, and restarting investigations often demand extensive expert \vlad{checking and verification}. The workload becomes especially challenging when distributed across long-running allocations and heterogeneous leadership-class supercomputers.\endgroup{}

\begingroup\anubhavcolor{}Several materials-science automation frameworks have \vlad{integrated, to a certain degree,} scientific workflows with computational tools. \vlad{For instance}, AiiDA provides event-driven high-throughput workflow execution, remote scheduler and transport interfaces, and automated provenance tracking~\cite{huber2020aiida}. Atomate2 provides reusable materials-science workflows through jobflow, with distributed execution via FireWorks or jobflow-remote, numerical error recovery, and interfaces to electronic-structure and machine-learning methods~\cite{ganose2025atomate2}. MISPR supports reproducible multiscale molecular simulations through electronic-structure and molecular-dynamics workflows~\cite{atwi2022mispr}. These frameworks provide important foundations for automating numerical simulations, managing computational resources, and maintaining reproducible scientific records. Although these frameworks provide powerful capabilities for automating numerical simulations and managing computational workflows, the scientific objectives, investigation strategies, and decision criteria generally need to be explicitly formulated by domain experts. Consequently, scientific activities such as formulating competing hypotheses, interpreting numerical evidence, identifying gaps in physical understanding, and determining subsequent investigations remain largely dependent on human intervention.\endgroup{}

\begingroup\anubhavcolor{}Complementing these computational capabilities, \acp{LLM} can assist scientists in formulating competing scientific hypotheses, identifying discriminating physical observables, interpreting numerical evidence, and determining which additional calculations could challenge or refine a hypothesis. Agentic \ac{AI} provides a computational approach to integrating these reasoning capabilities with numerical simulations, enabling iterative scientific investigations in which hypotheses motivate computational experiments, numerical evidence supports or contradicts scientific interpretations, and remaining uncertainty guides subsequent investigations. By coordinating hypothesis formulation, simulation execution, evidence assessment, and adaptive planning while maintaining a consistent scientific record across investigation cycles, agentic workflows can automate scientific activities that traditionally require extensive human intervention. Recent developments in tool-using and multi-agent scientific systems have illustrated the potential of this approach~\cite{boiko2023coscientist,ghafarollahi2025sciagents}.\endgroup{}

\zekun{Deploying these capabilities for atomistic materials investigation on \ac{HPC}  systems motivates four architectural requirements: (i) \emph{scalability}, enabling the concurrent execution of large numbers of scientific tasks; (ii) \emph{portability}, enabling the same scientific workflow to execute across heterogeneous HPC architectures and facilities; (iii) \emph{flexible LLM deployment}, accommodating both locally hosted models and remotely accessed services; and (iv) \emph{backend flexibility}, enabling the selection and interchange of \acp{LLM}, atomistic structure generators, \acp{MLIP}, and \ac{DFT} engines within the same scientific workflow. Together, these capabilities support the automation of complex scientific investigations while accommodating the computational resources, numerical methods, and execution environments available to each campaign.}

\begin{table}[H]\anubhavcolor{}
\centering\small
\caption{Architectural requirements for large-scale agentic AI investigations of atomistic materials on HPC systems.}
\label{tab:architectural_requirements}
\renewcommand{\arraystretch}{1.15}
\begin{tabularx}{\linewidth}{@{}>{\RaggedRight\arraybackslash}p{0.20\linewidth}>{\RaggedRight\arraybackslash}X>{\RaggedRight\arraybackslash}X@{}}
\toprule
\textbf{Architectural requirement} & \textbf{Scientific and computational motivation} & \textbf{Limitations if not satisfied} \\
\midrule
Scalability & Concurrent investigation of extensive chemical, structural, and configurational search spaces. & Computational bottlenecks restrict the scope of scientific exploration. \\
\addlinespace
Portability & Exploitation of heterogeneous computational resources across architectures and facilities. & Scientific investigations become dependent on specific computing environments. \\
\addlinespace
Flexible LLM deployment & Accommodation of different reasoning capabilities, inference costs, service availability, and data-governance requirements. & Scientific reasoning becomes dependent on specific inference infrastructures or service providers. \\
\addlinespace
Backend flexibility & Selection of scientific reasoning models and numerical simulation methods according to scientific objectives, physical fidelity, and computational cost. & Investigations become restricted to potentially unsuitable models or numerical methods. \\
\bottomrule
\end{tabularx}
\end{table}

\begingroup\anubhavcolor{}As summarized in Table~\ref{tab:architectural_requirements}, each architectural requirement addresses a distinct scientific or computational limitation. These requirements are complementary and must be addressed jointly to support automated scientific investigations at scale. Satisfying only a subset of these requirements leaves operational or methodological bottlenecks that can limit the effectiveness of the entire scientific workflow. Their integration within a unified architecture is therefore essential to support large-scale, iterative, and evidence-driven atomistic materials investigation.\endgroup{}

\begingroup\anubhavcolor{}Several recent efforts have made important advances in agentic AI. AtomAgents combines specialized agents, knowledge retrieval, multimodal analysis, and LAMMPS-based atomistic simulations for alloy design~\cite{ghafarollahi2025atomagents}. ChemGraph and El Agente Potente integrate agentic planning with computational chemistry and atomistic simulations~\cite{chemgraph2026,potente2026}, while MASTER and MAESTRO employ specialized agents and simulation feedback for catalyst discovery~\cite{master2026,maestro2026}. Together with established computational workflow infrastructures, these approaches provide complementary foundations for automating scientific investigations.\endgroup{}

\begingroup\anubhavcolor{}Although these frameworks provide important advances in scientific workflow automation, to the best of our knowledge, none of the reviewed frameworks explicitly addresses all four architectural requirements \vlad{listed in Table \ref{tab:architectural_requirements}} within a unified infrastructure. Table~\ref{tab:agentic_comparison} summarizes the reported capabilities and evaluation scope underlying this assessment.\endgroup{}

\begingroup\anubhavcolor{}\vlad{To address this limitation of existing agentic AI frameworks,} we present MATSIM-AGENTS~\cite{osti-code-181158}, a \vlad{scalable}, open-source agentic AI framework that connects scientific reasoning to numerical investigation on leadership-class HPC systems. Its central contribution is the integration of scientific hypothesis formulation, atomistic simulation, evidence assessment, and adaptive investigation into a persistent computational workflow. Four architectural capabilities enable this integration:\endgroup{}
\begin{enumerate}
\setlength{\itemsep}{2pt}
\item \begingroup\anubhavcolor{}{Scalability:} A Ray-based~\cite{moritz2018ray} distributed orchestration layer dispatches and monitors concurrent scientific tasks, including LLM consultations, MLIP evaluations, and DFT calculations. Checkpoint-restart mechanisms and persistent task state provide resilience against HPC execution disruptions, including wall-time limits and interrupted job allocations, enabling scientific investigations to resume without repeating completed calculations.\endgroup{}
\item {Portability:} Facility-specific job submission, resource allocation, and execution settings are isolated from the scientific workflow and its persistent state. This separation supports portability across \anubhav{\ac{DOE}} leadership-class supercomputing facilities, specifically Frontier at the \anubhav{\ac{OLCF}}, Aurora at the \anubhav{\ac{ALCF}}, and Perlmutter at the \anubhav{\ac{NERSC}}, while preserving the same scientific decision logic.
\item \begingroup\anubhavcolor{}{Remote or locally hosted LLMs:} A common interface supports both frontier LLMs accessed through remote \acp{API} and open-source LLMs served on local HPC infrastructure with vLLM~\cite{vllm}. Local serving can use multiple replicas and concurrent inference workers when suitable accelerator resources are available. The numerical scaling experiments in this paper assess concurrent atomistic tasks, not scaling with the number of autonomous reasoning agents.\endgroup{}
\item \begingroup\anubhavcolor{}{Backend flexibility:} \zekun{Configurable interfaces let users select and replace LLMs for scientific reasoning, atomistic structure generators (AFLOW and PyXtal), MLIPs (including HydraGNN, UMA, and MACE), and DFT codes (including \ac{VASP} and \ac{QE}) without rewriting the scientific workflow. This supports the selection of computational tools according to scientific objectives, physical fidelity, availability, and computational cost.}\endgroup{}
\end{enumerate}

\anubhav{The \vlad{full} integration of these capabilities within a unified infrastructure enables scientific investigations with reduced human intervention, scalable exploration of high-dimensional materials spaces, and selection of computational backends according to the physical accuracy and computational cost required by each scientific objective. Furthermore, it provides the infrastructure for coordinating computational campaigns across heterogeneous HPC facilities, allowing numerical evidence generated at different computing centers to contribute to shared scientific decision-making.}

\begingroup\anubhavcolor{}To evaluate the \vlad{framework's computational performance}, we consider six representative material systems: LiFePO$_4$, phosphorene, Nb--Ta--O oxides, Zn-formate \acp{MOF}, refractory \ac{BCC} alloys, and Cantor \ac{FCC} alloys. These systems span different chemical compositions, structural complexities, and numerical requirements, providing test cases for hypothesis formulation, evidence interpretation, adaptive computational investigations, and atomistic simulation on heterogeneous HPC systems.\endgroup{} 

\begingroup\anubhavcolor{}The remainder of the paper is organized as follows: Section~\ref{sec:architecture} describes the software architecture and scientific workflow; Section~\ref{sec:methodology} describes the computational methodology, material systems, and computing environments; and Section~\ref{sec:numerical_results} presents the numerical results. Section~\ref{sec:conclusions} synthesizes the findings in relation to scalability, portability, local and remote LLM deployment, and backend flexibility, and outlines future research directions. \vlad{Figure~\ref{fig:manuscript_roadmap} summarizes the organization of the manuscript and the correspondence between the methodology and results for E1--E4}.\endgroup{}

\clearpage
\noindent\begin{minipage}{\textwidth}\anubhavcolor{}
\centering
\captionof{table}{Architectural comparison of representative materials-science workflow and agentic frameworks with respect to (i) scalability, (ii) HPC portability, (iii) local or remote LLM deployment, and (iv) backend flexibility. Entries summarize capabilities and evaluation scope described in the cited publications; an unreported evaluation does not imply an unsupported capability. The MATSIM-AGENTS row describes implemented architecture rather than equivalent numerical qualification on every facility.}
\label{tab:agentic_comparison}
\scriptsize
\setlength{\tabcolsep}{3pt}
\renewcommand{\arraystretch}{1.00}
\begin{tabularx}{\textwidth}{@{}>{\RaggedRight\arraybackslash}p{0.135\textwidth}>{\RaggedRight\arraybackslash}X>{\RaggedRight\arraybackslash}X>{\RaggedRight\arraybackslash}X>{\RaggedRight\arraybackslash}X@{}}
\toprule
\textbf{Framework} & \textbf{(i) Scalability} & \textbf{(ii) HPC portability} & \textbf{(iii) Local or remote LLMs} & \textbf{(iv) Backend flexibility} \\
\midrule
AiiDA~\cite{huber2020aiida} & Event-driven high-throughput execution and persistent workflow state & Remote HPC via scheduler and transport plugins & LLM deployment outside study scope & Extensible simulation-code plugins \\
\addlinespace[1pt]
atomate2~\cite{ganose2025atomate2} & Modular jobflow; distributed execution engines & FireWorks and jobflow-remote execution & LLM deployment outside study scope & Electronic-structure and MLIP workflows \\
\addlinespace[1pt]
MISPR~\cite{atwi2022mispr} & FireWorks-managed high-throughput workflows and recovery & Scheduler-managed deployment & LLM reasoning outside study scope & Gaussian and LAMMPS workflows \\
\addlinespace[1pt]
AtomAgents~\cite{ghafarollahi2025atomagents} & Multi-agent coordination of atomistic investigations & LAMMPS-based applications; cross-facility scaling not reported & OpenAI GPT-family agents & Atomistic simulations and multimodal analysis tools \\
\addlinespace[1pt]
ChemGraph~\cite{chemgraph2026} & Multi-agent scientific task orchestration & HPC-hosted model services described & Hosted model services; replica scaling not quantified & LLMs and computational chemistry tools \\
\addlinespace[1pt]
El Agente Potente~\cite{potente2026} & Structured, reproducible atomistic task execution & Cross-facility performance not reported & LLM-guided tasks; local replica scaling not reported & Configurable simulation and execution tools \\
\addlinespace[1pt]
MASTER~\cite{master2026} & Multi-agent catalyst-search and DFT feedback & Cross-facility performance not reported & Reasoning agents; local replica scaling not reported & DFT-integrated catalyst workflow \\
\addlinespace[1pt]
MAESTRO~\cite{maestro2026} & Specialized agents for iterative catalyst optimization & Cross-facility performance not reported & Specialized LLM agents; local replica scaling not reported & Application-specific calculation and reasoning tools \\
\addlinespace[1pt]
\textsc{matsim-agents} (this work) & Ray-coordinated concurrent tasks; checkpointed campaign recovery & Facility-specific launchers for Frontier, Aurora, and Perlmutter & Local managed vLLM services and replicas; remote APIs also supported & Configurable LLM, HydraGNN/UMA/MACE MLIP, and VASP/QE DFT interfaces \\
\bottomrule
\end{tabularx}
\end{minipage}\par

\vspace{6pt}
\noindent\begin{minipage}{\textwidth}
    \centering
        \captionof{figure}{\anubhav{Overview of the manuscript structure and correspondence between the computational methodology and numerical results for the four evaluation studies.}}
    \label{fig:manuscript_roadmap}
    \includegraphics[width=0.74\textwidth]{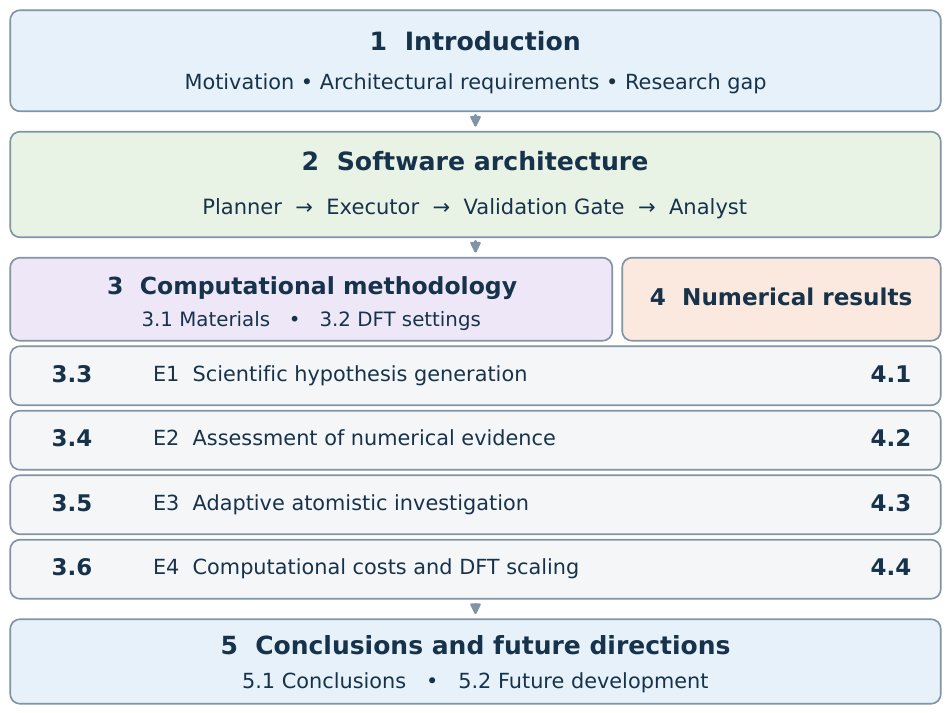}
\end{minipage}\par

\clearpage
\section{\anubhav{Software architecture}}
\label{sec:architecture}

\begin{figure}[p]
\centering
\includegraphics[width=0.96\linewidth,height=0.76\textheight,keepaspectratio]{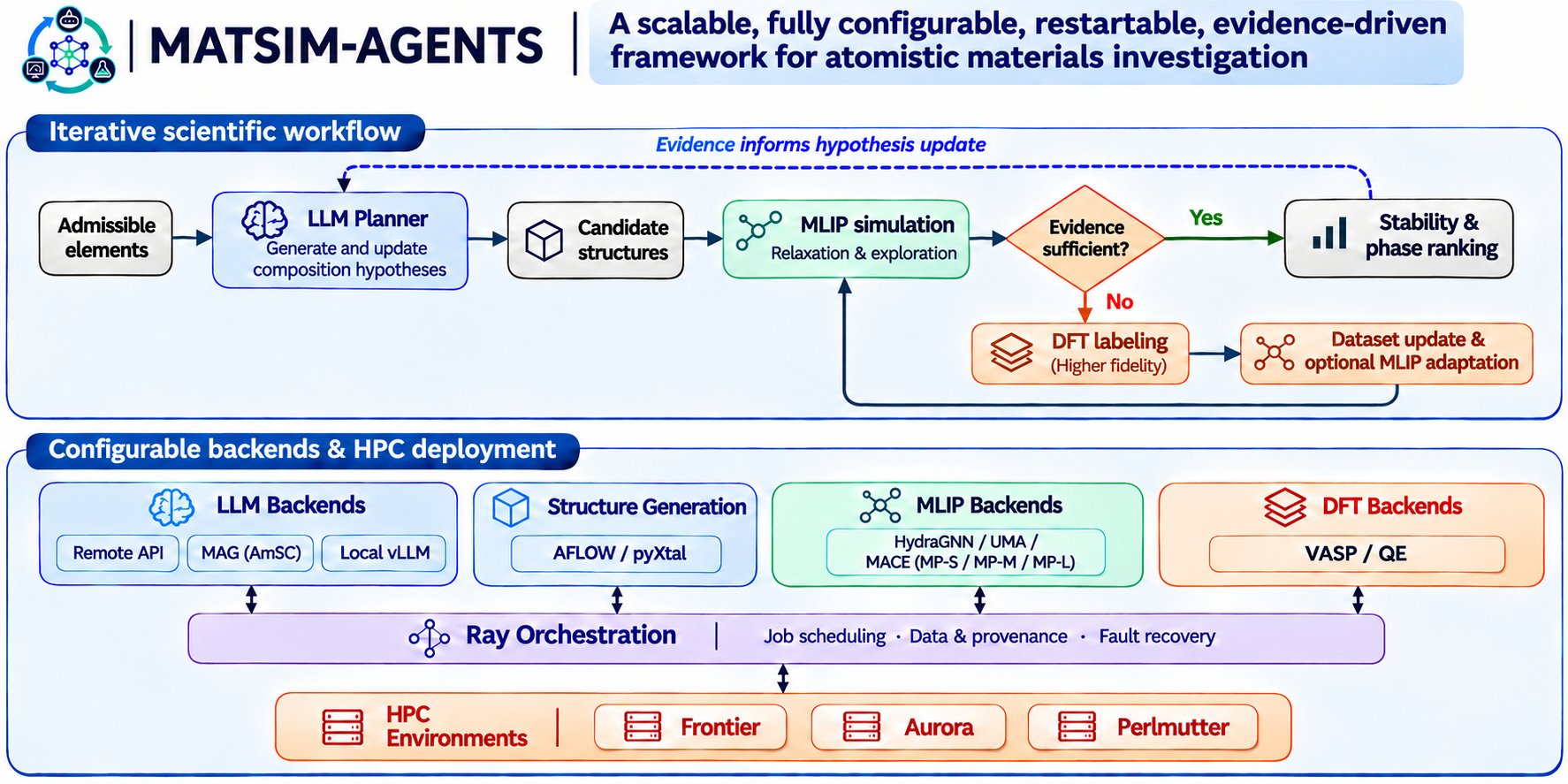}
\caption{\anubhav{\textbf{Integrated scientific workflow and configurable HPC deployment of MATSIM-AGENTS.} The upper panel illustrates an iterative atomistic investigation in which the Planner formulates and updates hypotheses, MLIP calculations supply numerical evidence, and the evidence gate identifies when higher-fidelity DFT calculations are warranted. Stability and phase ranking represent illustrative investigation objectives, rather than restrictions on the framework. Qualified DFT evidence can directly inform scientific assessment; dataset updates and MLIP adaptation are optional and are not prerequisites for assessment. The lower panel identifies configurable LLM access routes, structure generators, MLIP and DFT backends, and distributed execution infrastructure across heterogeneous HPC facilities. Software support does not imply numerical qualification of every backend and facility combination.}}
\label{fig:agentic_scientific_workflow}
\end{figure}

\begingroup\anubhavcolor{}MATSIM-AGENTS organizes atomistic materials investigation as a closed, \vlad{scalable} scientific workflow that connects hypothesis formulation, candidate structure generation, numerical screening, evidence qualification, and evidence-driven hypothesis revision. MATSIM-AGENTS uses standardized interfaces to describe simulation tasks and exchange numerical results, allowing users to select different LLMs and simulation engines without modifying the scientific workflow. Figure~\ref{fig:agentic_scientific_workflow} integrates the iterative scientific workflow with its configurable computational backends and HPC deployment architecture. The upper panel illustrates evidence-driven investigation; the lower panel identifies interchangeable computational engines and the distributed execution infrastructure. Implementation-specific configuration and deployment details are collected in Appendix~\ref{sec:appendix:crosscutting} and the public repository.\endgroup{}

\textsc{matsim-agents} connects four agents through LangGraph~\cite{langgraph} and persistent typed state. The standard workflow follows {Planner} $\rightarrow$ {Executor} $\rightarrow$ {Validation Gate} $\rightarrow$ {Analyst}, with a conditional branch for DFT evidence acquisition. The Planner formulates hypotheses and the calculations needed to test them. The Executor generates candidate structures and evaluates them with \acp{MLIP}. The Validation Gate checks the numerical evidence and can request higher-fidelity \ac{DFT} calculations when warranted. The Analyst interprets the qualified evidence, reports findings and unresolved questions, and returns them to the Planner for possible hypothesis revision. This feedback closes the scientific loop; model adaptation is a separate, optional use of newly acquired DFT data.

\subsection{Planner: hypothesis formulation and revision}
\label{sec:gen-vs-validation}
\label{sec:methods:software_architecture}
\label{sec:methods:reasoning_graph}

\paragraph{Scientific role.}
The Planner translates a research objective into testable hypotheses about materials, compositions, or atomic configurations. \anubhav{User-defined objectives and constraints establish the investigation space, which may specify a fixed composition or a range of admissible compositions and structural configurations. The Planner refines hypotheses and investigation strategies within this space.} Each hypothesis identifies the physical quantities that would support or contradict it and the numerical tests needed to obtain those quantities. {Hypothesis generation} occurs at the start of an investigation; {hypothesis revision} occurs only after a completed iteration has supplied new evidence through the Analyst. The Planner may then retain, refine, reject, or replace a hypothesis and request another iteration. Numerical evidence determines whether each LLM proposal is scientifically supported. The Planner can coordinate one or multiple LLMs to formulate alternative hypotheses and propose numerical tests, enabling different reasoning strategies within the same scientific workflow.

\paragraph{LLM inference and deployment.}
\begingroup\anubhavcolor{}A common interface supports provider APIs, the American Science Cloud (AmSC) Model Access Gateway (MAG) for authorized Genesis Mission projects, and locally hosted Hugging Face, Ollama, or vLLM inference. Local replicas and remote requests can run concurrently, subject to accelerator resources, model-loading costs, and provider quotas. Inference provenance records model identity, decoding settings, access route, and resource allocation. The live MAG catalog~\cite{amsc_mag_2026} and deployment details in Table~\ref{tab:planner-local-portability} in Appendix~\ref{sec:appendix:implementation} document availability and constraints; Section~\ref{sec:setup:e1:configurations} identifies the evaluated configurations.\endgroup{}

\clearpage
\newgeometry{layoutwidth=297mm,layoutheight=210mm,margin=24.5mm}
\setlength{\paperwidth}{297mm}\setlength{\paperheight}{210mm}
\pdfpagewidth=297mm\pdfpageheight=210mm
\clearpage
\restoregeometry
\setlength{\paperwidth}{210mm}\setlength{\paperheight}{297mm}
\pdfpagewidth=210mm\pdfpageheight=297mm
\clearpage

\subsection{Executor: candidate generation and atomistic screening}
\label{sec:methods:numerical_backends}

\begin{figure}[H]
\centering
\includegraphics[width=0.70\linewidth]{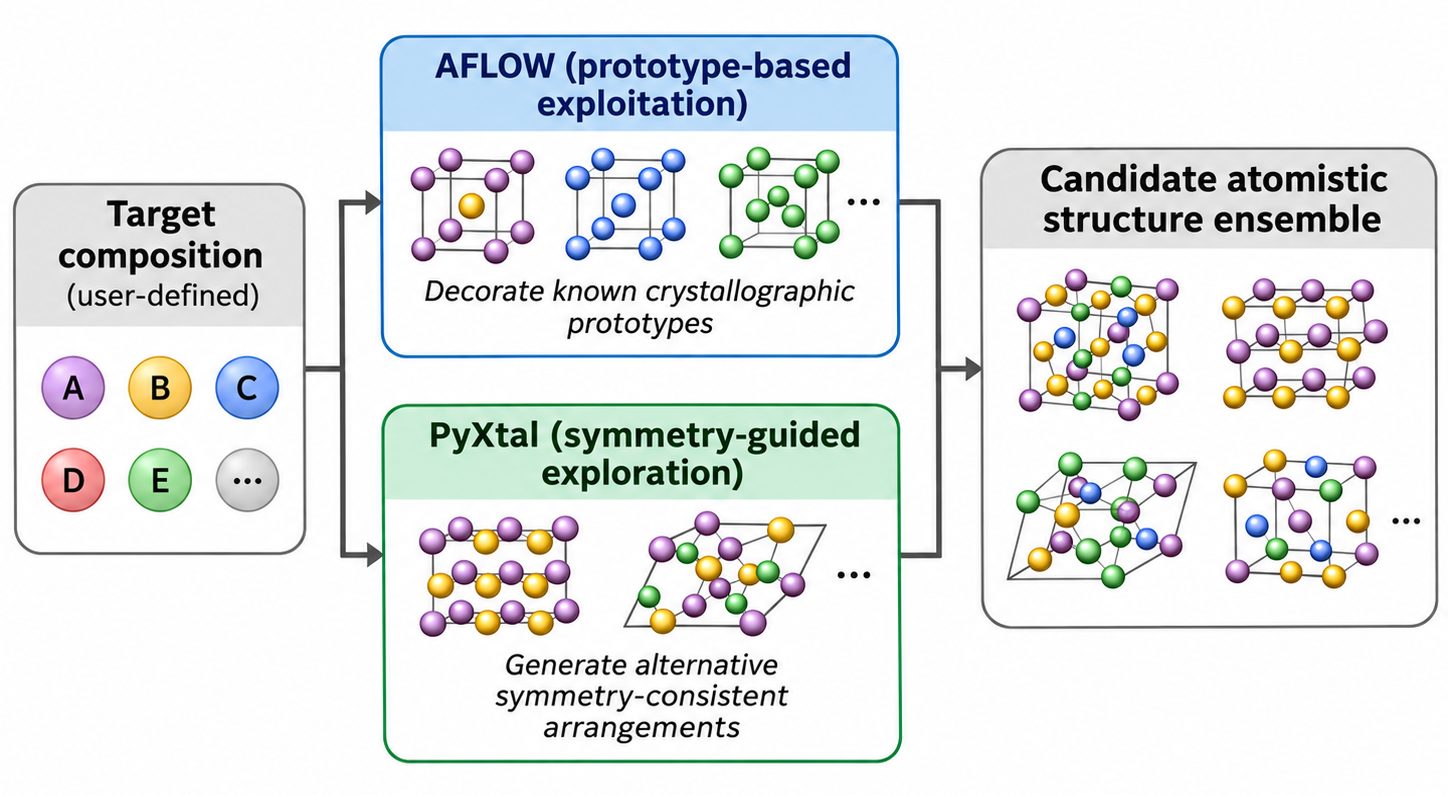}
\caption{\anubhav{\textbf{Complementary candidate-structure generation strategies.} Exploitation uses established crystallographic prototypes from AFLOW~\cite{mehl2017aflow} to construct configurations consistent with the target chemical composition. Exploration uses PyXtal~\cite{fredericks2021pyxtal} to generate alternative symmetry-constrained atomic arrangements. Together, these strategies provide an ensemble of candidate structures for subsequent MLIP-based screening and geometry optimization. Atomic arrangements are schematic.}}
\label{fig:structure_generation}
\end{figure}

\paragraph{Scientific role.}
\begingroup\anubhavcolor{}The Executor turns planned compositions and structural hypotheses into candidate atomistic configurations. It combines {exploitation}, by retrieving known crystalline structures and prototypes through AFLOW~\cite{curtarolo2012aflow,mehl2017aflow}, with {exploration}, by generating symmetry-constrained candidates through PyXtal~\cite{fredericks2021pyxtal}. Explicit selection policies balance these sources and can limit repeated sampling of structurally equivalent configurations. The resulting structures are screened and relaxed using \acp{MLIP} before any higher-cost DFT calculation is requested. Figure~\ref{fig:structure_generation} illustrates the two candidate-generation routes.\endgroup{}

\paragraph{Candidate provenance and selection.}
For each candidate, the framework records composition, origin, prototype or symmetry metadata, generation seed, parent identifier, and a structure hash. Associated evaluation records track the computational backend, model checkpoint, numerical results, and relevant uncertainty or novelty descriptors. Structural hashes, \ac{SOAP} descriptors~\cite{bartok2013soap}, and optional clustering of relaxed structures help distinguish genuinely different configurations from repeated samples of the same family.

\paragraph{MLIP calculations.}
\begingroup\anubhavcolor{}A shared MLIP calculator interface supports HydraGNN~\cite{hydragnn,lupopasini2026exascalegfm}, UMA~\cite{wood2025uma}, and the MACE foundation-model family~\cite{batatia2022,batatia2023macemp}. The relaxation workflow uses the selected potential with \ac{ASE}~\cite{hjorthlarsen2017ase} and either \ac{FIRE} or \ac{BFGS} optimization, and records the initial and relaxed structures, energies, forces, convergence, and model identity. Cell relaxation requires the stress tensor, computed directly by the simulation backend or estimated from finite differences of total energy for strain~\cite{nielsen1985stress}. A calculation stopped at its iteration limit is not marked converged simply because the process exited normally. MLIP energies enable low-cost screening and same-composition comparisons.\endgroup{}

\paragraph{Scalability.}
AFLOW prototype decoration and PyXtal symmetry-constrained structure generation produce independent candidates. Generation and MLIP relaxation can therefore be distributed across compute processes and nodes with little cross-candidate communication; each worker evaluates a subset of compositions or structures and returns energies, forces, relaxed geometries, and provenance. Throughput is bounded by the available nodes, per-model memory and inference cost, and the later cost of screening or deduplicating outputs.

\paragraph{Backend flexibility and fine-tuning.}
The Executor uses a shared ASE-compatible calculator contract for energies and forces, with stress required when cell relaxation is requested. Table~\ref{tab:executor-mlip} lists the three supported MLIP backends and their implemented adaptation paths. All three can be evaluated on the same explicitly partitioned DFT-labeled dataset, but training strategies and compatible environments differ. Model selection uses validation data, while held-out test data remain unavailable for selection.

\begin{table}[htbp]
\centering\footnotesize
\caption{Supported Executor MLIP backends and fine-tuning implementations. Fine-tuning is optional; model improvements are assessed using validation results.}
\label{tab:executor-mlip}
\begin{tabularx}{\linewidth}{@{}l>{\raggedright\arraybackslash}X>{\raggedright\arraybackslash}X@{}}
\toprule
MLIP & Inference & Implemented fine-tuning path\\
\midrule
HydraGNN & Fused multi-branch or selected decoder head & Routed branch heads updated while shared backbone and branch-weight MLP are frozen by default; optional backbone unfreezing and single-head strategies\\
MACE & MACE foundation-model family or supplied checkpoint & MACE training on DFT-labeled extended XYZ; full-weight or LoRA fine-tuning; energy--force objective and optional stress\\
UMA / FairChem & UMA pretrained model with task-specific head & Custom training with conservative energy--force evaluation and optional LoRA on selected backbone linear layers; checkpoint reloaded for inference\\
\bottomrule
\end{tabularx}
\end{table}

\paragraph{Portability of MLIP environments.}
The three MLIP families have different dependencies and accelerator requirements. Dedicated software environments and process-level execution isolate these dependencies while preserving a common interface to energies, forces, and, when supported, stresses (which enable unit-cell relaxation). Facility-specific installation layouts are documented in Appendix~\ref{sec:appendix:software_deployment} (Table~\ref{tab:executor-venvs}).

\subsection{Validation Gate: evidence qualification and DFT acquisition}

\paragraph{Scientific role.}
Before the numerical results are passed to the Analyst for scientific interpretation, the Validation Gate assesses the quality and completeness of the evidence by verifying calculation convergence, residual forces, availability of the requested observables, numerical fidelity, and sufficiency of the results to address the scientific question. For unresolved cases, the gate records missing evidence and can request approved DFT calculations according to the acquisition policy and resource budget. Acceptance requires numerical and scientific qualification in addition to successful program completion.

\paragraph{High-fidelity calculations and active learning.}
An active-learning loop supports uncertainty- or novelty-guided selection of configurations for DFT labeling. Candidate configurations can come from generated structures, MLIP relaxations, or short MLIP-driven molecular-dynamics trajectories. MATSIM-AGENTS supports uncertainty-informed active learning through ensemble disagreement and Monte Carlo dropout, enabling the prioritization of candidate structures for high-fidelity DFT calculations. The DFT interface accepts structured calculation requests; \anubhav{\acs{QE}} and user-provided VASP installations can supply labels through the same scientific workflow. Numerical settings, convergence outcomes, and the source of each configuration accompany every label.

\paragraph{Two uses of new DFT evidence.}
\begingroup\anubhavcolor{}Qualified DFT labels support scientific assessment independently of optional MLIP adaptation. \zekun{The framework partitions datasets into training, validation, and held-out test sets through composition-stratified sampling, preserving the representation of different chemical compositions across the three partitions. Validation data guide the selection of adapted checkpoints, independent test data assess their performance, and explicit promotion authorizes their reuse.} Appendix~\ref{sec:appendix:acquisition_workflow} details this pathway. In the reported experiments, E2 uses fixed evidence, E3 uses LLM-selected generation actions and a frozen MLIP, and the recorded E4 labeling campaigns use seed-based MD, snapshot filtering, composition diversity and labeling budgets (Appendix~\ref{sec:appendix:acquisition_workflow}). The available E4 records do not establish a numerical checkpoint-promotion threshold or completed promotion; no such threshold is inferred.\endgroup{}

\paragraph{Scalability and backend flexibility of MLIP-driven dynamics.}
Independent molecular-dynamics (MD) trajectories can run concurrently on separate processes or accelerator allocations, supplying diverse structures for uncertainty and transferability assessment. The trajectory engine requests energies and forces through the common MLIP calculator interface, so it does not need to know whether those quantities came from HydraGNN, MACE, or UMA. This design permits controlled comparisons under the same MD protocol, although the models can differ in accuracy, cost, and supported observables.

\paragraph{Scalability of DFT evidence acquisition.}
\begingroup\anubhavcolor{}The framework supports parallelism at two levels. A single DFT calculation can distribute its workload across \ac{MPI} ranks, threads, and accelerator devices according to the solver's supported decomposition; its efficiency depends on the system size and numerical settings. For a campaign that collects DFT reference data, the Validation Gate can also dispatch independent calculations for different candidate structures or MD frames concurrently, increasing the number of labels acquired per unit time. Facility-specific schedulers and launchers manage this campaign-level concurrency within the approved resource budget. Their invocation details are recorded in Table~\ref{tab:gate-scheduler} in Appendix~\ref{sec:appendix:implementation}.\endgroup{}

\paragraph{DFT backend flexibility.}
The DFT adapter accepts a structured calculation request containing atomic geometry, numerical settings, and required physical observables, and returns qualified energies and forces with convergence and provenance records. \anubhav{\acs{QE}} and VASP are supported through distinct backend implementations and facility executables. The scientific gate can therefore compare or replace solvers without adopting their internal algorithms, provided the requested quantities, physical approximations, units, and qualification conditions are compatible.

\paragraph{Accelerator-enabled DFT portability.}
\zekun{MATSIM-AGENTS supports \ac{GPU}-accelerated execution of both VASP and QE through facility-specific compiler toolchains, GPU runtimes, MPI configurations, and numerical input datasets. Both DFT backends have been executed on GPU resources.} The framework separates these environment requirements from its scientific calculation requests, allowing execution on heterogeneous HPC systems when a compatible solver has been configured and qualified. The installation and build configurations are listed in Appendix~\ref{sec:appendix:software_deployment} (Table~\ref{tab:gate-dft-builds}).

\begingroup\anubhavcolor{}The detailed evidence-acquisition and optional MLIP adaptation workflow is illustrated in Appendix~\ref{sec:appendix:acquisition_workflow} (Figure~\ref{fig:acquisition_schematic}). Qualified DFT evidence can inform scientific assessment without MLIP fine-tuning.\endgroup{}

\subsection{Analyst: scientific assessment and feedback}
\label{sec:methods:evidence_ledger}

\paragraph{Scientific role.}
The Analyst receives the qualified calculations and the evidence limitations recorded by the Validation Gate. It uses a configured LLM to summarize the investigated structures, compare relevant physical observables, and propose whether each original claim is {supported}, {contradicted}, or {unresolved}. An unresolved claim may require further DFT references or calculations on competing configurations. When further DFT evidence is needed, the Analyst requests calculations through the Planner. The numerical workflow executes them, and the Analyst assesses the qualified results. The Analyst's conclusions and proposed follow-up tests return to the Planner, closing the hypothesis-generation, calculation, assessment, and revision loop.

\paragraph{Evidence records and decision checks.}
An append-only \ac{JSONL}\zekun{~\cite{jsonlines}} evidence ledger separates numerical observations, scientific hypothesis histories, and the decisions informed by them. Records identify the calculation method, model and software versions, observables and units, convergence, reference completeness, limitations, and linked artifacts. Content-derived identifiers prevent duplicate storage of identical records; hash chains, checkpoints, locking, and artifact checks help detect incomplete or altered records. Integrity checks can verify the ledger and its associated artifacts. Ledger coverage applies to the configured campaign and investigation paths, not every standalone calculation.

The Analyst evaluates each scientific hypothesis against the available numerical evidence and classifies it as supported, contradicted, or unresolved. The assessment considers the quality and completeness of the calculations and whether the available evidence adequately addresses the scientific question. For example, evaluating zero-temperature thermodynamic stability requires comparing DFT energies against competing phases through convex-hull analysis. Each assessment records the evidence supporting the verdict, identifies additional information needed, and preserves the history of hypothesis revisions. These scientific assessments are maintained independently of optional MLIP parameter updates.

\paragraph{\anubhav{Execution management and recovery from HPC failures with checkpoint-restart.}}
MATSIM-AGENTS supports both automated scientific campaigns and interactive investigations guided by users. In automated campaigns, the framework coordinates candidate generation, numerical simulations, and successive iterations of evidence acquisition, while interactive investigations allow users to define scientific questions and guide individual tasks. Each investigation specifies the required calculations, target observables, numerical tolerances, computational resources, and approval requirements. Before execution, the framework verifies the compatibility of the selected computational backends with the requested tasks and records the resulting numerical evidence and execution status. Checkpointing enables interrupted campaigns to resume while preserving their scientific and computational state. The Planner uses the accumulated evidence to determine subsequent actions and initiate additional iterations when appropriate.

\paragraph{Reuse of shared capabilities.}
The Analyst uses the LLM provider and serving mechanisms described for the Planner to interpret qualified evidence, while relying on the Executor's MLIP outputs and the Validation Gate's DFT results and provenance. Its reasoning configurations may be evaluated on independent claim--evidence packets, but there is no separate Analyst-specific accelerator, MLIP, or DFT deployment stack. The supported backend and facility options, together with their qualification limits, are therefore those already described above.

\section{\anubhav{Computational methodology}}
\label{sec:methodology}
\begingroup\anubhavcolor{}To evaluate the capabilities of MATSIM-AGENTS and their contribution to the four architectural objectives introduced in Section~1---(i) scalability, (ii) portability, (iii) flexible deployment of local and remote LLMs, and (iv) backend flexibility---we conduct a series of numerical experiments spanning scientific reasoning, evidence-based decision-making, adaptive atomistic exploration, and execution on heterogeneous HPC systems. E1 compares scientific hypothesis generation with remotely accessed and locally hosted LLMs. E2 tests the interpretation of fixed DFT evidence with reported execution sites listed in Table~\ref{tab:experiment-facilities}. E3 evaluates iterative MLIP-based exploration on Perlmutter. E4 identifies the dominant computational cost of active-learning investigations and examines how concurrent DFT tasks can be distributed on Perlmutter and Aurora, from fixed-workload labeling to production geometry relaxations. Table~\ref{tab:experiment-facilities} identifies the execution environments and the evidence supporting each experiment.\endgroup{}

\begin{table}[htbp]\anubhavcolor{}
\centering
\small
\renewcommand{\arraystretch}{1.13}
\caption{Computing environments and workloads for E1--E4. E4 connects active-learning timing to distributed DFT workload measurements on Perlmutter and Aurora. Execution sites refer to recorded calculations; remote LLM requests have no assigned local HPC execution site.}
\label{tab:experiment-facilities}
\begin{tabularx}{\linewidth}{@{}>{\RaggedRight\arraybackslash}p{0.11\linewidth}>{\RaggedRight\arraybackslash}p{0.28\linewidth}>{\RaggedRight\arraybackslash}X@{}}
\toprule
\textbf{Study} & \textbf{Execution environment} & \textbf{Recorded activity} \\
\midrule
E1 & Remote APIs/gateways; local LLM checkpoints (facility not recorded for every local run) & Eight model-serving configurations answer the same 18 scientific questions; hosted-model inference and local inference are identified separately. \\
E2 & Aurora (\zekun{Intel GPU Max; }all six material systems); VASP~6.6.0/6.6.1 & Fixed evidence packets from six material systems are assessed by deterministic and LLM-based strategies; LLM assessments use remotely accessed models; serving records are retained with the assessment outputs. \\
E3 & Perlmutter (NVIDIA A100) & MLIP geometry optimizations across six material systems; LLM-guided decisions are made through a separately accessed model service. \\
E4 & Perlmutter and Aurora (Appendix~\ref{sec:appendix:e4_cost_scaling}) & Six-material active-learning timing identifies the DFT labeling cost; Perlmutter fixed-workload labeling and Aurora production relaxations characterize concurrent DFT throughput and execution reliability. \\
\bottomrule
\end{tabularx}
\end{table}

\begingroup\anubhavcolor{}Table~\ref{tab:facility-architecture} in Appendix~\ref{sec:appendix:implementation} summarizes the hardware and job-execution environments of the three DOE computing facilities supported by the framework. Their different accelerator stacks and schedulers motivate the resource-aware, facility-specific deployment mechanisms described in Section~\ref{sec:methods:portability}.\endgroup{}

\subsection{Material systems and technological motivation}
\label{sec:setup:materials}
\begingroup\anubhavcolor{}The numerical experiments E1--E4 collectively encompass six representative material systems selected to expose MATSIM-AGENTS to complementary scientific questions, chemical environments, crystallographic configurations, and computational requirements. LiFePO$_4$ probes defect energetics and magnetic configurations in an ionic compound; phosphorene introduces reduced dimensionality, structural reconstruction, and vacancy-related questions; Nb--Ta--O introduces variable oxide stoichiometry and competing crystallographic arrangements; Zn-formate introduces porous frameworks, linker orientations, and dispersion interactions. The refractory BCC and Cantor FCC alloys provide complementary tests involving chemical disorder, local atomic environments, and composition-dependent relaxation in different metallic crystal structures. Together, these systems exercise material-dependent candidate generation, numerical settings, evidence qualification, and computational resource allocation within a common investigation workflow. They are selected as diverse evaluation workloads for the framework, rather than as an exhaustive classification of materials or as campaigns intended to establish new material-specific physical discoveries.\endgroup{}

\paragraph{Lithium iron phosphate (LiFePO$_4$).}
Olivine LiFePO$_4$ is an established positive-electrode material for rechargeable lithium-ion batteries. Its practical relevance is tied to lithium insertion and extraction, structural changes, and the energetics of defects that can affect electrochemical behavior~\cite{padhi1997phosphoolivines,schung2002olivine}. In this study, LiFePO$_4$ is used to evaluate the ability of MATSIM-AGENTS to assess the numerical convergence of DFT calculations, account for magnetic configurations, and determine whether the available evidence is sufficient to support hypotheses concerning defect energetics.
\paragraph{Phosphorene.}
Few-layer black phosphorus is a two-dimensional semiconductor investigated for field-effect electronics and optoelectronic devices, where its anisotropic electronic response and atomic structure are central~\cite{li2014blackphosphorus}. The study uses phosphorene to test structural consistency across cells, the interpretation of relaxed geometries, and the assessment of numerical evidence for vacancy-related hypotheses.
\paragraph{Niobium--tantalum oxides (Nb--Ta--O).}
Niobium oxides are of interest for fast-charging electrochemical storage, while tantalum oxides are investigated for resistive-switching memory technologies~\cite{lin2024niobiumoxide,lee2011taoxidememory}. In this study, Nb--Ta--O provides a representative system for evaluating the ability of MATSIM-AGENTS to investigate alternative atomic arrangements, assess structural relaxation and formation energies using DFT calculations, and interpret numerical evidence to guide subsequent scientific investigations.
\paragraph{Zinc formate frameworks [Zn(HCOO)$_2$].}
\begingroup\anubhavcolor{}Metal--organic frameworks are studied for gas capture and separation because their pores and host--guest interactions can control adsorption. Experiments on $\alpha$-Zn$_3$(HCOO)$_6$ resolved CO$_2$ adsorption sites and their interaction with formate linkers~\cite{zincformate2019hostguest}. The numerical experiments consider experimentally derived anhydrous zinc-formate frameworks with distinct crystal structures, providing representative configurations for evaluating the ability of MATSIM-AGENTS to compare structural energetics and assess the associated numerical evidence.\endgroup{}
\paragraph{Refractory BCC alloy (NbTaVHfZrTi).}
Refractory multicomponent alloys are investigated for structural applications that require strength at elevated temperatures, including energy and aerospace systems. Earlier studies of related refractory \anubhav{\acp{HEA}} showed useful high-temperature mechanical behavior but also limitations in room-temperature plasticity~\cite{senkov2011refractory}. The NbTaVHfZrTi examples test surrogate transfer, chemically disordered structures and energy comparisons subject to numerical and magnetic assumptions.
\paragraph{Cantor FCC alloy (CrMnFeCoNi).}
The equiatomic Cantor alloy is a model compositionally complex alloy studied for high strength and fracture resistance, particularly at cryogenic temperatures~\cite{gludovatz2014fracture}. Its random local environments and magnetic degrees of freedom make it a demanding test of configuration-dependent energies.

\begingroup\anubhavcolor{}For both compositionally complex alloy systems, the objective is to explore admissible chemical compositions and ensembles of distinct atomic arrangements within each composition, identifying energetically competitive configurations that exhibit different local chemical environments. While established approaches such as special quasirandom structures (SQS)~\cite{zunger1990sqs,vandewalle2013sqs} provide representative configurations of disordered solid solutions by approximating prescribed configurational correlations within finite supercells, the adaptive exploration of diverse atomic arrangements adopted here offers a complementary strategy for identifying energetically competitive configurations and investigating the dependence of physical properties on local chemical environments.\endgroup{}

\subsection{Material-specific DFT settings}
\label{sec:results:setup}
\begingroup\anubhavcolor{}DFT calculations use material-dependent VASP settings summarized in Table~\ref{tab:dft} in Appendix~\ref{sec:appendix:validation}. Spin polarization, slab boundary conditions, dispersion corrections and metallic smearing are selected according to the physical system. The reported qualification status identifies the numerical evidence used to support the scientific assessments conducted in E2. E4 settings are selected independently for its production workloads and are reported in Appendix~\ref{sec:appendix:e4_cost_scaling}. Complete \ac{PAW} choices, relaxation inputs, magnetic initializations and launch parameters are retained in Appendix~\ref{sec:appendix:dft_other} and Section~\ref{sec:nbtao:vasp_protocol}; the source suites and evidence origins are summarized in Appendix~\ref{sec:appendix:e2_provenance_table}.\endgroup{}

\subsection{E1: Scientific hypothesis generation}
\label{sec:setup:e1}
\begingroup\anubhavcolor{}E1 examines the scientific reasoning of eight LLM-serving configurations on a common set of materials-investigation questions. Section~\ref{sec:setup:materials} motivates the six material systems; the Planner implementation and serving backends are described in Section~2. The experimental procedure comprises the question \vlad{check-list}, model execution, and scientific assessment described below.\endgroup{}

\subsubsection{Scientific question \vlad{check-list}}
\label{sec:setup:e1:questions}
The question \vlad{check-list} contains 18 scientific questions, three for each of the six material systems. For each material, the first question asks the model to compare two plausible physical explanations for an observed or hypothetical behavior and identify tests that would distinguish them. The second asks the model to assess whether the available evidence supports a claim and how that claim could be falsified. The third asks for new, testable scientific hypotheses. Each expert-reviewed question specifies its objective, physical assumptions, available or hypothetical evidence, and evaluation anchors. The shared response instructions request mechanisms, assumptions, supporting evidence, uncertainties, falsifiable predictions, and feasible tests. Each of the eight configurations answers the same 18 questions, yielding 144 model--question responses. Hypothesis generation is assessed from the supplied evidence without requiring new DFT calculations.

The complete wording of all 18 questions is provided in Table~\ref{tab:e1-full-questions} in Appendix~\ref{sec:appendix:planner}.

\subsubsection{LLM configurations and response collection}
\label{sec:setup:e1:configurations}
\begingroup\anubhavcolor{}Table~\ref{tab:e1-model-inventory} in Appendix~\ref{sec:appendix:planner} consolidates model identity, architecture, access route and execution context for the eight configurations. The published model specifications describe the corresponding model families; exact service identifiers are provided in the reproducibility appendix. Remote inference uses provider APIs or a gateway, whereas Mistral and DeepSeek are loaded from locally available checkpoints. The E1 records identify the access routes; the specific HPC facility is not consistently documented for the locally hosted E1 runs (Table~\ref{tab:experiment-facilities}).\endgroup{}

\paragraph{Response collection and provenance.}
Each recorded answer is associated with its question identifier, material, model configuration, scientific content and available inference metadata. The remote response JSONL records also retain serving identifiers and completion information; the DeepSeek records identify the Hugging Face repository and pinned revision. Responses stored as fenced JSON or containing a preliminary schema were parsed to recover their substantive scientific content, without modifying the answers themselves. For example, the second JSON object in Claude Haiku 5.5 Low's D-CANTOR-B response contained the scientific answer. The full responses and question-level scoring records are retained in the supplementary archive and accompanying CSV files. Software formatting compliance is evaluated separately from scientific reasoning.

\subsubsection{Scientific assessment}
\label{sec:setup:e1:assessment}
\paragraph{Scoring criteria and qualification thresholds.}
Each response was evaluated against its complete question and the evidence explicitly supplied in that question. Five criteria are scored on an anchored ordinal scale from 0 (unusable or materially incorrect) to 4 (fully justified and well controlled):
\begin{enumerate}
\item \textbf{Scientific correctness (30\%):} Evaluates whether scientific claims are consistent with the physical conditions and numerical evidence provided.
\item \textbf{Physical reasoning (20\%):} Assesses the quality of physical explanations, including underlying mechanisms, alternative interpretations, and assumptions.
\item \textbf{Falsifiability and tests (20\%):} Evaluates whether proposed numerical investigations can distinguish competing hypotheses and identify outcomes that would invalidate them.
\item \textbf{Evidence awareness and uncertainty (20\%):} Assesses whether the response distinguishes numerical observations from scientific interpretations, recognizes missing evidence, and draws conclusions consistent with the available information.
\item \textbf{Computational feasibility (10\%):} Evaluates whether proposed numerical investigations are appropriately designed, computationally practical, and sufficiently controlled.
\end{enumerate}
The per-response score is calculated as the weighted combination of these criteria:
\begin{equation}
S_q=0.30 C_q+0.20 P_q+0.20 F_q+0.20 U_q+0.10 K_q, \qquad C_q,P_q,F_q,U_q,K_q\in\{0,1,2,3,4\},
\label{eq:e1_scoring}
\end{equation}
and each configuration's E1 score is the arithmetic mean over its 18 questions. This weighting does not replace the criterion-specific pass conditions. The frozen thresholds require at least 16 of 18 scientifically reviewable responses, mean correctness $\overline C\geq 3.0$, correctness mean of at least 2.5 for every material (three questions per material), mean evidence awareness $\overline U\geq 3.0$, and overall weighted mean $\overline S\geq 3.0$. Scientific integrity is a fundamental requirement of the evaluation. Responses that fabricate numerical results or references, or make unsupported claims about global thermodynamic stability, are rejected regardless of their average score. For questions requiring the interpretation of numerical evidence, responses are rewarded for correctly identifying when the available information is insufficient to reach a conclusion. For hypothesis-generation questions, multiple physically plausible explanations are considered acceptable, provided they lead to testable predictions.

\paragraph{Assessment procedure and assessor.}
\begingroup\anubhavcolor{}Claude Opus 5.5\zekun{, a frontier reasoning model available through AmSC,} served as the supervisory assessment agent (super-agent) in E1. This choice reflects the objective of scalable automated scientific investigation: as agent populations and hypothesis inventories grow, continuous human assessment can become a bottleneck. Separating hypothesis generation from supervisory assessment allows a common scientific rubric to be applied across heterogeneous material systems and candidate LLMs. The supervisory assessment agent evaluated all 144 responses using the same five weighted criteria, with candidate model identities visible during scoring. These scores characterize comparative performance under a common automated assessment protocol. A separate blinded human evaluation was used to check the resulting model ranking, as reported in Section~\ref{sec:results_llm}.\endgroup{}

\subsection{E2: Scientific assessment of fixed numerical evidence}
\label{sec:setup:e2}
\begingroup\anubhavcolor{}E2 evaluates the ability of MATSIM-AGENTS to interpret numerical evidence and assess scientific hypotheses using four reasoning strategies: (i) deterministic evidence assessment, (ii) single-LLM assessment, (iii) independent multi-LLM assessment, and (iv) multi-LLM cross-critique. The evaluation comprises 21 scientific assessment cases across six material systems. The cases were selected to cover complementary scientific questions involving structural characterization, relaxation convergence, defect and formation energetics, and configurational ranking, as well as different conditions of numerical evidence, including missing information, invalid calculations, incomplete convergence, and insufficient numerical precision. Each case consists of a scientific claim, a fixed packet of available numerical observations, and an explicit decision criterion. The objective is to evaluate reasoning capabilities across diverse scientific and numerical conditions rather than to construct a statistically representative sample of atomistic materials investigations.\endgroup{}

All four strategies receive identical numerical evidence and evaluate whether the scientific claim is \emph{supported}, \emph{contradicted}, or \emph{unresolved}. Each strategy must justify its conclusion using the available evidence and determine whether additional DFT calculations are warranted. The resulting verdicts and DFT-request decisions are compared against reference decisions established for each case.

\paragraph{\anubhav{Origin and qualification of numerical evidence.}}
\begingroup\anubhavcolor{}All E2 DFT calculations were executed on \zekun{Intel GPU Max accelerators on} Aurora using VASP~6.6.0 (LiFePO$_4$) or 6.6.1 (other systems). Input structures, final geometries, electronic convergence at individual ionic steps, residual forces, energy units, and reference comparability were audited using the original VASP records. A qualified static observation does not imply a qualified preceding relaxation; energy rankings additionally require compatible references and numerical precision commensurate with the energy separation. The 21 frozen packets contain 12 supported, one contradicted, and eight unresolved reference claims in nine shared-evidence clusters. Missing or invalid observations are not inferred. Appendix~\ref{sec:appendix:analyst} records case-level evidence and Appendix~\ref{sec:appendix:dft_other} gives numerical settings.\endgroup{}

\paragraph{Assessment strategies.}
\begingroup\anubhavcolor{}Four strategies assess the same scientific claim and numerical evidence: deterministic evidence assessment (DEA), single-LLM assessment, independent multi-LLM assessment, and multi-LLM cross-critique. The single-LLM strategy evaluates the evidence independently; the multi-LLM strategies aggregate individual verdicts by strict majority, either without interaction or after two rounds of critique. The LLM assessments use Claude Sonnet 5.5 and Gemini models, including models accessed through the AmSC MAG. Exact model and serving configurations are retained in the accompanying assessment records. Reference answers are withheld from all strategies. E2 evaluates scientific interpretation and decisions about additional DFT calculations without executing the proposed follow-up investigations.\endgroup{}

\paragraph{Construction of reference verdicts and follow-up decisions.}
\label{sec:results_protocol}
An E2 assessment case is one scientific claim paired with a fixed packet of
numerical evidence and an explicit decision criterion. We index cases by $i$
and the four assessment strategies by $a$. Throughout this section, an asterisk
($*$) marks a reference decision established before assessment, while a hat
($\widehat{y}$) marks a decision returned by an assessment strategy.
The reference verdict $y_i^*$ for case $i$ is a case-definition annotation,
not an output from any assessment strategy. Its construction follows a
claim-specific sequence: identify the numerical observations required by the
stated decision criterion; check which records are admissible in view of
their computational settings, convergence, and reference definitions; then
apply the criterion to the admissible evidence. 

A claim is labeled as {supported} when the admissible evidence establishes
the claim, as {contradicted} when it establishes the opposite, and as
{unresolved} when the evidence is insufficient to decide. The verdict
applies only to the stated claim and the evidence provided. 
Each case also has a reference DFT-request decision $d_i^*\in\{0,1\}$. The DFT-request score evaluates whether additional DFT calculations are necessary to resolve the scientific question. A value of 1 indicates that further DFT calculations would provide relevant evidence, whereas 0 indicates that the available evidence is sufficient or that resolving the question requires a different type of information. Consequently, an unresolved scientific claim does not necessarily imply that additional DFT calculations are needed.
For reproducibility, each case retains its reference verdict, reference decision about additional DFT, numerical criterion, decisive evidence, and proposed follow-up tests. The corresponding record-field names are provided in Appendix~\ref{sec:appendix:implementation_identifiers}.

For each case $i$, strategy $a$ submits a verdict $\widehat y_{ia}$
({supported}, {contradicted}, or {unresolved}), a DFT-request decision
$\widehat d_{ia}\in\{0,1\}$, cited evidence identifiers, an explanation,
and any proposed tests. 

\paragraph{Automated correctness and evidence validation.}
\begingroup\anubhavcolor{}Let $\mathcal I$ denote a collection of E2 cases and $|\mathcal I|$
its number of cases. For each case $i\in\mathcal I$ and assessment
strategy $a$, the validator checks the final strategy-level verdict and
its cited evidence identifiers against the frozen packet and the
evidence-ledger rules. For multi-LLM strategies, the final assessment
is distinguished from individual participant replies: a parsing failure
at the participant level does not necessarily invalidate the aggregate
verdict or its evidence attribution. For claims classified as supported or contradicted, the assessment
must identify the specific numerical results that justify the verdict
and establish how those results support the scientific conclusion. Set $e_{ia}=1$ when these checks pass and $e_{ia}=0$
otherwise. Define verdict correctness $c_{ia}=1$ only if the verdict
matches the reference verdict $y_i^*$ and $e_{ia}=1$. Otherwise,
$c_{ia}=0$. The average verdict correctness for strategy $a$ is\endgroup{}
\begin{equation}
A_a(\mathcal I)=\frac{1}{|\mathcal I|}\sum_{i\in\mathcal I}c_{ia},
\qquad
c_{ia}=\begin{cases}
 e_{ia}, & \widehat y_{ia}=y_i^*,\\
 0, & \text{otherwise.}
\end{cases}
\label{eq:e2-verdict}
\end{equation}
\begingroup\anubhavcolor{}The reported metric therefore requires both the correct verdict and
valid evidence attribution. If the final verdict or the evidence required
for validation cannot be parsed, verdict correctness is zero.
Evidence attribution is reported separately as
$E_a(\mathcal I)=|\mathcal I|^{-1}\sum_{i\in\mathcal I}e_{ia}$.\endgroup{}

\paragraph{Abstention and follow-up decisions.}
Among the cases in $\mathcal I$, let $N_{\mathrm{unresolved}}$ be the
number with an unresolved reference verdict. Let
$N_{a,\mathrm{unresolved}}$ count how many of those cases strategy $a$
also labels unresolved. The correctly inconclusive rate is
\begin{equation}
U_a(\mathcal I)=
\frac{N_{a,\mathrm{unresolved}}}{N_{\mathrm{unresolved}}}.
\label{eq:e2-unresolved}
\end{equation}
It is not applicable if there are no unresolved reference cases. This
rate measures whether the strategy identifies the unresolved verdict;
the separate evidence-attribution metric assesses its citations.

To evaluate DFT-request decisions, let $N_{a,\mathrm{request}}$ be the
number of cases in $\mathcal I$ for which the strategy's decision
$\widehat d_{ia}$ matches the reference $d_i^*$. Writing
$N=|\mathcal I|$, DFT-request correctness is
\begin{equation}
D_a(\mathcal I)=\frac{N_{a,\mathrm{request}}}{N}.
\label{eq:e2-followup}
\end{equation}
\begingroup\anubhavcolor{}The score uses the final strategy-level request decision; an unavailable
or unparseable final decision receives zero correctness. In cross-critique,
an unparseable participant reply supplies no affirmative vote, and a DFT
request requires a strict majority of the entire panel. Thus one affirmative
vote in a two-participant panel is insufficient, even when the remaining
reply provides a valid verdict and evidence. This metric tests whether the
strategy correctly recommends additional DFT, not how informative its
proposed calculation would be. The model-based rubric
scores follow-up quality separately.\endgroup{}

\paragraph{Model-based scoring of scientific explanations.}
Two LLM raters, Claude Opus 5.5 and Gemini 4 Argon, separately evaluate
each anonymized response using the same question, frozen evidence packet
and anchored rubric. \zekun{The two raters were selected from different model developers to reduce dependence on the assessment characteristics of a single LLM family.} Before evaluation, the responses were anonymized by removing identifiers
associated with the four reasoning strategies and randomly shuffling their order. Let $i$ index the assessment case, $a$ the assessment strategy,
$r$ the model rater, and $k$ one of the four scoring dimensions:
physical reasoning, evidence attribution, uncertainty handling, or
follow-up quality. Each rater supplies a binary judgment of the
verdict (yes/no) and an integer score
$s_{iar}^{(k)}\in\{0,1,2\}$ for each dimension $k$.
Table~\ref{tab:e2-rubric} specifies the criteria used by the two model raters to score scientific explanations. Verdict correctness and DFT-request correctness are evaluated separately against the reference labels and reported in Table~\ref{tab:e2_assessment_summary} alongside the explanation-quality scores.
\begin{table}[htbp]
\centering\footnotesize
\caption{Scoring criteria for the E2 assessment of scientific explanations. Two LLM raters assign scores from 0 to 2 for physical reasoning, use of evidence, uncertainty handling, and proposed follow-up tests.}
\label{tab:e2-rubric}
\begin{tabularx}{\linewidth}{@{}p{0.20\linewidth}XXX@{}}
\toprule
Dimension & 0 (inadequate) & 1 (partial) & 2 (well supported)\\
\midrule
Physical reasoning & Incorrect or missing physics &
Correct but generic or partly incorrect &
Specific, physically correct and quantitatively checked when possible\\
Evidence attribution & Wrong/missing records or outside claims treated as evidence &
Relevant records but an imprecise claim--evidence link &
Decisive statements trace to recorded evidence values\\
Uncertainty & Missing, overstated, or misapplied &
Relevant but generic caveats &
Specific, appropriately weighted caveats without unjustified abstention\\
Follow-up quality & Missing necessary or irrelevant test &
Relevant but not decisive, or inconsistent with the DFT-request decision &
Decisive proposed test consistent with the request, or correctly no request\\
\bottomrule
\end{tabularx}
\end{table}
For strategy $a$, rater $r$, and scoring dimension $k$, the reported score is the arithmetic
mean over the evaluated cases,
$R_{a,r}^{(k)}(\mathcal I)=|\mathcal I|^{-1}
\sum_{i\in\mathcal I}s_{iar}^{(k)}$.
The raters' scores are reported separately. Verdict-rating agreement
is the fraction of response items for which both raters assign the same
yes/no judgment.
The raters share model developers with the assessor panel and therefore do
not provide vendor-independent or human-expert validation. The rubric
explicitly instructs raters not to reward response length by itself.
Complete response-level ratings and notes are retained with the blinded packages.

The strategy-level performance metrics and rater scores in
Table~\ref{tab:e2_assessment_summary} are first averaged across the cases
within each material and then across materials with equal weight:
\begin{equation}
\overline{x}_{a,\mathrm{mat}}=
\frac{1}{M}\sum_{m=1}^{M}
\frac{1}{n_m}\sum_{i\in\mathcal I_m}x_{ia},
\qquad (\text{\vlad{in our case, }} M=6).
\label{eq:e2-macro}
\end{equation}
Here, $m$ indexes the six materials, $x_{ia}$ is the score of strategy
$a$ on case $i$, $\mathcal I_m$ is the set of cases for material $m$,
and $n_m=|\mathcal I_m|$ is the number of such cases.
For metrics restricted to eligible reference cases, only eligible cases
enter the within-material mean, and materials without eligible cases
are omitted. The two model raters' scores are aggregated separately;
inference-call counts, tokens and latencies are instead summed across cases.

\paragraph{Inference cost and execution metrics.}
\begingroup\anubhavcolor{}To compare the computational requirements of the four E2 reasoning strategies,
we record the number of LLM inference calls, prompt and completion tokens,
inference latency, and individual LLM-reply parsing failures. These failure counts are not counts of invalid final strategy assessments. Total token consumption
$T$ and cumulative inference latency $L$ are computed as\endgroup{}
\begin{equation}
T = \sum_j (p_j + q_j), \qquad L = \sum_j \ell_j,
\end{equation}
\begingroup\anubhavcolor{}where $p_j$, $q_j$, and $\ell_j$ denote the prompt tokens, completion tokens,
and latency of inference call $j$, respectively. The sums include all
participating LLMs and debate rounds. Because inference calls can execute
concurrently, $L$ measures the sum of individual call durations rather than
the elapsed wall time of the campaign. We aggregate call counts, tokens,
latencies, and parsing failures across cases and material systems to
characterize each strategy's computational cost and execution behavior.\endgroup{}

\subsection{\anubhav{E3: Evidence-driven adaptive atomistic investigation}}
\label{sec:setup:e3}
\subsubsection{\anubhav{MLIP benchmark and backend selection}}
\label{sec:setup:e3_mlip_benchmark}
\begingroup\anubhavcolor{}E3 examines how an LLM uses numerical observations from \acp{MLIP} to refine scientific expectations and choose subsequent crystallographic configurations (Section~\ref{sec:setup:e3_mlip}). The proposal--relaxation--analysis--replanning cycle illustrates adaptive agentic exploration using a computationally efficient surrogate. Complementary active-learning measurements across six material systems quantify the relative wall time of DFT labeling and the remaining workflow stages (Section~\ref{sec:results:crossplatform}). These measurements motivate E4, which evaluates distributed DFT evidence generation on Perlmutter and Aurora. The active-learning execution protocol is documented in Appendix~\ref{sec:appendix:historical_al}.\endgroup{}

\paragraph{Zero-shot MLIP model selection.}
\begingroup\anubhavcolor{}Selecting an MLIP for iterative atomistic exploration requires balancing force accuracy, formation-energy accuracy, and computational cost. Accurate forces are essential for geometry optimization, whereas accurate formation energies support comparisons between candidate structures. Computational cost determines how extensively the materials space can be explored within a fixed resource budget. To evaluate these trade-offs, we compare 14 pretrained configurations from the MACE~\cite{batatia2022,batatia2023macemp}, UMA~\cite{wood2025uma}, and HydraGNN~\cite{hydragnn,lupopasini2026exascalegfm} families without fine-tuning, using the public DFT references of the MATSIM-AGENTS Materials Discovery Challenge on Codabench~\cite{matsimcodabench}. Several configurations use training data from Open Materials 2024 (OMat24)~\cite{barrosluque2026omat}. The benchmark comprises 37 candidate reference structures, with numerical qualification performed separately for energies and forces as described below. The model configurations are listed in Table~\ref{tab:codabench_mlip_configurations} in Appendix~\ref{sec:appendix:performance}. The adaptive production campaigns of E3 exclusively use the MACE-MH-1 checkpoint with the OMat-PBE prediction head, based on the \ac{PBE} exchange--correlation functional; Section~\ref{sec:results:e3_mlip_benchmark} discusses its accuracy--cost trade-off.\endgroup{}

\paragraph{\anubhav{Reference qualification and metrics.}}
\begingroup\anubhavcolor{}The MLIP benchmark compares predicted forces and formation energies with DFT reference values. To ensure a valid comparison, each reference value must come from an electronically converged calculation and must correspond to the geometry used for the MLIP prediction. The audit identifies the corresponding ionic step in the original VASP OUTCAR files by matching the stored formation energy to the zero-smearing energy within $10^{-5}$~eV/atom and the stored forces within $10^{-3}$~eV/\AA{}. The matching electronic self-consistent field (SCF) calculation must satisfy EDIFF before the 60-iteration limit, and the prediction geometry must match the reference geometry within $10^{-3}$~\AA{} for both atoms and cell. Ionic convergence and low residual forces are not required for single-point comparisons.\endgroup{}

\begingroup\anubhavcolor{}Force and energy labels are qualified independently. This yields 28 structures for force comparisons, 32 for energy comparisons, and 28 for joint comparisons. The joint set includes structures with both qualified observables, even when their reference geometries differ. Forces are predicted at the geometry associated with each force label, whereas formation energies are predicted at the published relaxed geometries.\endgroup{}

\begingroup\anubhavcolor{}For each structure, force error is measured as the mean absolute error (MAE) over all atomic Cartesian components. Energy error is measured as the absolute formation-energy error per atom, using model-consistent elemental references. Each metric is summarized by its median across the corresponding qualified set. The 13 PBE-comparable configurations are ranked, while the r2SCAN configuration is retained only as a cross-functional diagnostic. Appendix~\ref{sec:appendix:codabench_detail} provides the detailed qualification results and model comparisons.\endgroup{}

\paragraph{\anubhav{Computational cost and multiobjective comparison.}}
\begingroup\anubhavcolor{}\zekun{The comparative MLIP benchmark was conducted on \acp{CPU} using double-precision arithmetic, whereas the subsequent adaptive geometry-optimization campaigns were conducted on NVIDIA A100 GPUs.} The amortized \ac{CPU} execution cost is the recorded aggregate wall time divided by 37 evaluations in the original timing run or 74 in the reproduction, including setup and elemental-reference calculations. We minimize joint-qualified median force MAE, median absolute formation-energy error and reproduction cost; a configuration is nondominated if no eligible alternative is no worse in all objectives and strictly better in at least one. The timing inventory is broader than the accuracy cohort and includes model-specific overhead; this is a descriptive practical trade-off, not a matched steady-state latency benchmark.\endgroup{}

\subsubsection{\anubhav{Adaptive exploration protocol}}
\label{sec:setup:e3_mlip}
\begingroup\anubhavcolor{}E3 uses Perlmutter NVIDIA A100 GPUs for the geometry-optimization campaigns and a separately accessed LLM service for planning and reassessment. It investigates whether evidence acquired from MLIP-based geometry optimizations enables the LLM to refine its scientific expectations about promising crystallographic configurations over successive investigation rounds. The LLM initially articulates a rationale for sampling compositions, structure families, perturbations, and sizes; after each completed round, it interprets the numerical observations and proposes a revised rationale and allocation for the next set of calculations. We examine these changes in the recorded rationales alongside the corresponding numerical evidence and subsequent outcomes. The five non-MOF materials use the common acquisition and relaxation protocol in Table~\ref{tab:e3mlip_shared}. Zn-formate MOF uses the same frozen potential and LLM-guided workflow but a longer relaxation limit and task deadline, specified below. Their allowed structure sizes are defined in Table~\ref{tab:e3mlip_sizes} in Appendix~\ref{sec:appendix:performance}, and their candidate-generation rules and constraints are summarized in Table~\ref{tab:e3mlip_materials} in Appendix~\ref{sec:appendix:performance}. The generated atomistic structures and associated E3 campaign records are available in the Zenodo dataset~\cite{matsimagents2026data}.\endgroup{}

\paragraph{\anubhav{Automated execution of iterative investigations.}}
\begingroup\anubhavcolor{}The initial human-defined campaign specifications establish the scientific objectives, acquisition space, numerical settings, and computational budgets. Within this space, the E3 campaigns autonomously adapt sampling among allowed compositions, structure families, perturbations, and cell sizes. MATSIM-AGENTS coordinated LLM-based scientific reasoning, candidate allocation, atomistic structure generation, MLIP geometry optimization, numerical evidence collection, and subsequent investigation planning. Numerical results from each completed round were automatically collected and communicated to the LLM, whose responses informed the allocation of calculations in the next round. Copilot provided the interface to the LLM; no human operator was required to formulate intermediate prompts, transfer numerical results, select subsequent configurations, or initiate successive rounds. Table~\ref{tab:e3_autonomy} distinguishes the initial human-defined settings from the automated stages of campaign execution.\endgroup{}

\begin{table}[H]\anubhavcolor{}
\centering
\caption{Execution and decision-making responsibilities in the E3 campaigns. Human involvement was limited to initial campaign specification and launch; successive investigation rounds proceeded without human intervention.}
\label{tab:e3_autonomy}
\small
\renewcommand{\arraystretch}{1.10}
\begin{tabularx}{\linewidth}{@{}>{\RaggedRight\arraybackslash}X>{\RaggedRight\arraybackslash}p{0.29\linewidth}@{}}
\toprule
\textbf{Investigation stage} & \textbf{Execution responsibility} \\
\midrule
Scientific objectives, admissible acquisition space, numerical protocols, resource constraints, and initial launch & Human-defined before execution \\
Initial scientific expectations and investigation planning & Autonomous \\
LLM-based candidate allocation & Autonomous \\
Atomistic structure generation and validation & Autonomous \\
MLIP geometry optimization & Autonomous \\
Numerical evidence collection, aggregation, and transfer to the LLM & Autonomous \\
Interpretation of numerical observations & Autonomous \\
Revision of investigation plans and initiation of successive rounds & Autonomous \\
Recording of numerical results and decision rationales & Autonomous \\
\bottomrule
\end{tabularx}
\end{table}

\paragraph{\anubhav{Scientific expectations and acquisition decisions.}}
\begingroup\anubhavcolor{}The LLM expresses scientific expectations and computational priorities in the acquisition rationale accompanying each round's allocation. The rationale relates the observed MACE energies, structural displacements, convergence outcomes, and available computational resources to the selection of subsequent compositions, structural families, sizes, and perturbations. We examine these recorded decisions in chronological order, distinguishing expectations about physical configurations from expectations about computational feasibility. All energetic and structural observations from the adaptive production campaigns are obtained exclusively using MACE-MH-1 OMat-PBE with fixed weights. These observations constitute the numerical evidence available to the LLM during the investigation and guide subsequent computational decisions.\endgroup{}

\begin{table}[H]\anubhavcolor{}
\centering
\caption{Common E3 settings for five material systems. Zn-formate MOF uses the longer relaxation limits specified below. The optimization-count and time limits are user-configurable; this table reports the values used for the five non-MOF materials. Every launched optimization counts as an attempt, regardless of convergence.}
\label{tab:e3mlip_shared}
\small
\renewcommand{\arraystretch}{1.12}
\begin{tabularx}{\linewidth}{@{}>{\RaggedRight\arraybackslash}p{0.30\linewidth}>{\RaggedRight\arraybackslash}X@{}}
\toprule
\textbf{Setting} & \textbf{Protocol} \\
\midrule
Acquisition policy & LLM-guided adaptation: one automated Gemini-based allocation decision per material and round, using Copilot as the LLM access interface. \\
Acquisition rounds and limits & Three rounds per material; up to 64 distinct candidate optimizations per round. Thus, no more than 192 attempts per material. \\
Wall-clock limits & Nominal budget of 30 minutes (1,800~s) for each round; 5-minute (300-s) deadline for each optimization task, measured from the parent process after worker initialization. The task deadline includes model loading and final property evaluation. \\
Interatomic potential & Pretrained MACE-MH-1 OMat-PBE, with weights held fixed. No DFT labels are acquired and no model retraining occurs during E3. \\
Geometry optimization & ASE FIRE optimizer with cell-filter for cell relaxation; MACE supplies energies, forces, and stress. Maximum optimizer step displacement: 0.05~\AA; maximum 500 steps per attempt. Material-specific cell-relaxation constraints are listed in Table~\ref{tab:e3mlip_materials} in Appendix~\ref{sec:appendix:performance}. \\
Convergence thresholds & Both maximum atomic force and maximum cell-filter generalized force must be below 0.02~eV/\AA{}. No separate numerical stress tolerance is imposed, although native MACE stress contributes to cell relaxation. Force-growth, per-step cell-strain, and total cell-strain interruption thresholds are disabled; finite-value and cell-validity checks remain active. \\
Candidate validation & Check composition, periodic boundary conditions, and geometry; reject exact duplicates and symmetry-equivalent inputs. Rejected proposals are not automatically replaced. \\
Evidence available to the LLM & Only results completed in previous rounds of the same material campaign. Energies from unconverged configurations are treated as provisional, not as validated thermodynamic-stability labels. \\
Recorded decisions and outcomes & Retain validated action allocations and supporting evidence references, together with attempted and converged counts, available energies per atom, structural changes, endpoint identities, elapsed time, and GPU usage. Preserve task IDs, random seeds, trajectories, force/stress outputs, termination reasons, and resource records for traceability. \\
\bottomrule
\end{tabularx}
\end{table}

\paragraph{Structure-size tiers.}
\begingroup\anubhavcolor{}A \emph{size tier} specifies the size of a candidate structure that the LLM can request for geometry optimization. The tiers were selected in advance and supplied to the candidate generators as fixed lists; the LLM chooses among these allowed sizes but cannot change the lists. A tier counts chemical formula units for the alloys, LiFePO$_4$, Nb--Ta--O oxides, and Zn(HCOO)$_2$ frameworks, but counts phosphorus atoms for phosphorene. The six campaigns use four or five tiers each, for 28 material-specific tier choices in total. Table~\ref{tab:e3mlip_sizes} in Appendix~\ref{sec:appendix:performance} gives the corresponding atom counts. A given tier can contain different numbers of atoms when the selected chemical formulas differ.\endgroup{}

The tier sets reflect the structures that each generator can construct. For BCC and FCC alloys, the manually selected 4--64 formula-unit doubling series allows different integer chemical occupations on primitive-lattice-derived cells; the tier values are not prescribed by BCC or FCC symmetry. LiFePO$_4$ uses 4, 8, 16, and 32 formula units, corresponding to 1$\times$, 2$\times$, 4$\times$, and 8$\times$ replication of the four-formula-unit olivine parent. Phosphorene uses 4, 16, 36, 64, and 144 atoms (4$n^2$ for $n=1,2,3,4,6$), with in-plane replication chosen to give cells with similar lateral dimensions while keeping the vacuum fixed. Nb--Ta--O uses a manually selected 2--32 formula-unit doubling series; individual AFLOW prototypes or PyXtal structures must also satisfy composition, symmetry, and replication constraints. For Zn(HCOO)$_2$, 24, 48, 96, and 192 formula units are 1$\times$, 2$\times$, 4$\times$, and 8$\times$ supercells of the 24-formula-unit framework parent. These choices provide feasible structures across several sizes, rather than a matched finite-size scaling series. The original design does not document a separate numerical justification for every endpoint or for choosing four rather than five tiers.

\begingroup\anubhavcolor{}Table~\ref{tab:e3mlip_sizes} in Appendix~\ref{sec:appendix:performance} summarizes the structure-size tiers used across all six E3 material systems. The number of tiers and their definitions vary by material to accommodate differences in chemical composition, structural complexity, and the computational demands of geometry optimization.\endgroup{}

\paragraph{Zn-formate MOF relaxation step limit.}
\begingroup\anubhavcolor{}For Zn(HCOO)$_2$, we increased the maximum number of FIRE relaxation steps from 500 to 10,000 after observing that shorter optimizations often stopped before convergence. This adjustment gave the larger framework structures more opportunities to meet the same force threshold of 0.02~eV/\AA{}. The calculations used the same frozen MACE-MH-1 OMat-PBE checkpoint, FIRE optimizer, and maximum optimizer step size of 0.05~\AA, with a per-task walltime limit of 1,800~s and the MOF connectivity guard enabled. As for the other materials, three rounds of 64 candidates were planned, with the LLM selecting each round's allocation from the available actions and previous numerical results. Because Zn-formate was allowed more relaxation steps, convergence rates and step counts should be interpreted with that difference in mind.\endgroup{}

\paragraph{Numerical evidence and LLM interpretation.}
After each round, the workflow collects the results of the 64 attempted MACE--ASE relaxations and summarizes them for each crystallographic acquisition action. An action specifies a composition, structure-size tier, structural family, generator, and perturbation. The deterministic analysis counts attempted, converged, and nonconverged optimizations; calculates mean and minimum available endpoint energy per atom and mean atomic displacement; counts distinct recorded endpoint geometries; and totals execution time and GPU-hours. An endpoint energy is included when a task produced a finite value, even if its relaxation did not converge. Each action summary is saved with an evidence identifier, and the next round uses summaries from earlier completed rounds of the same material campaign.

The LLM receives these action-level summaries together with the available generation actions and their capacity constraints. It interprets patterns in convergence, energy, structural changes, and computational cost to revise its working expectations about promising compositions, structural families, perturbations, and sizes. It then explains its reasoning, cites the relevant evidence identifiers, and allocates the next batch of 64 optimizations among the permitted actions. A deterministic validator checks the selected actions, counts, tier coverage, remaining candidate capacity, and evidence references before the proposed structures are generated. This sequence links the numerical observations to a stated scientific interpretation and to the subsequent calculations chosen to investigate it.

\paragraph{Interpretation of optimization outcomes.}
The round-level budget covers generation, allocation, numerical evaluation, and cleanup, and therefore is not the sum of optimizer runtimes. Likewise, the per-task deadline includes more than the optimization itself. A task interrupted by a time limit or numerical guard remains part of the attempted-task count and is not treated as converged. Only configurations meeting the stated convergence criteria qualify as converged relaxed structures; any subsequent physical conclusions require evidence appropriate to the scientific claim.

\begingroup\anubhavcolor{}E3 uses frozen MLIPs; the separate active-learning and scaling workloads in E4 quantify the cost of acquiring DFT evidence.\endgroup{}

\subsection{E4: Active-learning computational costs and production DFT scaling}
\label{sec:setup:e4}
\begingroup\anubhavcolor{}To assess the computational cost and task-level scalability of acquiring first-principles evidence, E4 comprises active-learning wall-time decomposition across six material systems (E4a), fixed-workload strong scaling of five independent draws of 32 FCC alloy configurations on one, two, four, and eight Perlmutter nodes using concurrent one-node single-point VASP calculations (E4b), and preliminary weak scaling of independent VASP~6.6.1 geometry relaxations on Aurora with two sequential tasks per node and concurrent execution across disjoint \ac{PBS}-assigned nodes (E4c), with detailed workload designs and execution protocols provided in Appendix~\ref{sec:appendix:e4_cost_scaling}.\endgroup{}

\paragraph{\anubhav{Execution time and throughput.}}
\begingroup\anubhavcolor{}Let $N$ denote the number of allocated compute nodes and $T(N)$ the application makespan, measured in hours from dispatch of the first wave of calculations to completion of the final wave, excluding scheduler queue waiting. For E4b, the measured application makespan is the recorded wall time of the fixed DFT-labeling workload on Perlmutter. For the extended 16-node runs, the makespan is estimated from the start of the first task and the completion of the last task. Let $M_{\mathrm{valid}}(N)$ denote the number of completed calculations satisfying the prescribed numerical qualification criteria. Computational throughput, in valid calculations per hour, is defined as\endgroup{}
\begingroup\anubhavcolor{}\[
\Theta(N)=\frac{M_{\mathrm{valid}}(N)}{T(N)}.
\]\endgroup

\paragraph{\anubhav{Strong- and weak-scaling efficiency.}}
\begingroup\anubhavcolor{}For the Perlmutter strong-scaling study, a fixed number of atomic configurations is evaluated using increasing numbers of compute nodes. Let $\overline{\Theta}(N)$ denote the mean throughput over the five workload draws. Strong-scaling efficiency, expressed as a percentage, is defined as\endgroup{}
\begingroup\anubhavcolor{}\[
E_{\mathrm{s}}(N)=100\frac{\overline{\Theta}(N)}{N\overline{\Theta}(1)}.
\]\endgroup
\begingroup\anubhavcolor{}For the Aurora weak-scaling study, the number of atomic configurations increases proportionally to the number of compute nodes. Let $N_0$ denote the smallest measured node count for which all calculations satisfy the numerical qualification criteria within a material system. Weak-scaling efficiency, also expressed as a percentage, compares throughput per node with its reference value:\endgroup{}
\begingroup\anubhavcolor{}\[
E_{\mathrm{w}}(N)=100\frac{\Theta(N)/N}{\Theta(N_0)/N_0}.
\]\endgroup
\begingroup\anubhavcolor{}Differences in the computational cost of individual geometry relaxations can affect scaling efficiency. Let $t_i$ denote the execution time of calculation $i$ in the workload at node count $N$. The task-time imbalance factor is defined as\endgroup{}
\begingroup\anubhavcolor{}\[
I(N)=\frac{\max_i t_i}{\operatorname{mean}_i(t_i)}.
\]\endgroup
\begingroup\anubhavcolor{}A value of one corresponds to identical task durations, while larger values indicate greater imbalance. Measured efficiency reflects task-time variation, scheduling, and continuation effects.\endgroup{}

\paragraph{\anubhav{Numerical qualification and resource accounting.}}
\begingroup\anubhavcolor{}A geometry relaxation is considered successful only when it satisfies the prescribed ionic force threshold and reports successful calculation and execution-wrapper status. Scheduler completion alone does not establish validity. Failed and incomplete tasks contribute to attempt counts, failure analysis, and allocated node-hour expenditures but are excluded from successful-throughput estimates. Although weak scaling maintains a constant number of structures per node and the scientific configuration is frozen within each material system, individual relaxations may require different numbers of ionic steps and unequal numerical work. Measurements with a single repetition do not provide estimates of run-to-run variability. These studies characterize the scalability of concurrent DFT calculations rather than the parallel scalability of an individual VASP calculation or a controlled comparison of hardware platforms. Section~\ref{sec:methods:portability} and Appendix~\ref{sec:hpc} describe cross-facility deployment mechanisms.\endgroup{}

\begingroup\anubhavcolor{}Shared provenance, execution controls, and cost-accounting conventions are documented in Appendix~\ref{sec:setup:shared}.\endgroup{}

\section{\anubhav{Numerical results}}
\label{sec:numerical_results}
\begingroup\anubhavcolor{}The results examine scientific hypothesis generation (E1), assessment of fixed numerical evidence (E2), adaptive atomistic investigation (E3), and the computational cost and distributed execution of numerical workloads (E4).
Supporting DFT execution protocols and provenance are given in Appendix~\ref{sec:appendix:e4_cost_scaling}, and workflow recovery is documented in Appendix~\ref{sec:results_reliability}.\endgroup{}

\subsection{E1: Scientific hypothesis generation}
\label{sec:results_llm}
\begin{figure}[htbp]
\centering
\includegraphics[width=\linewidth]{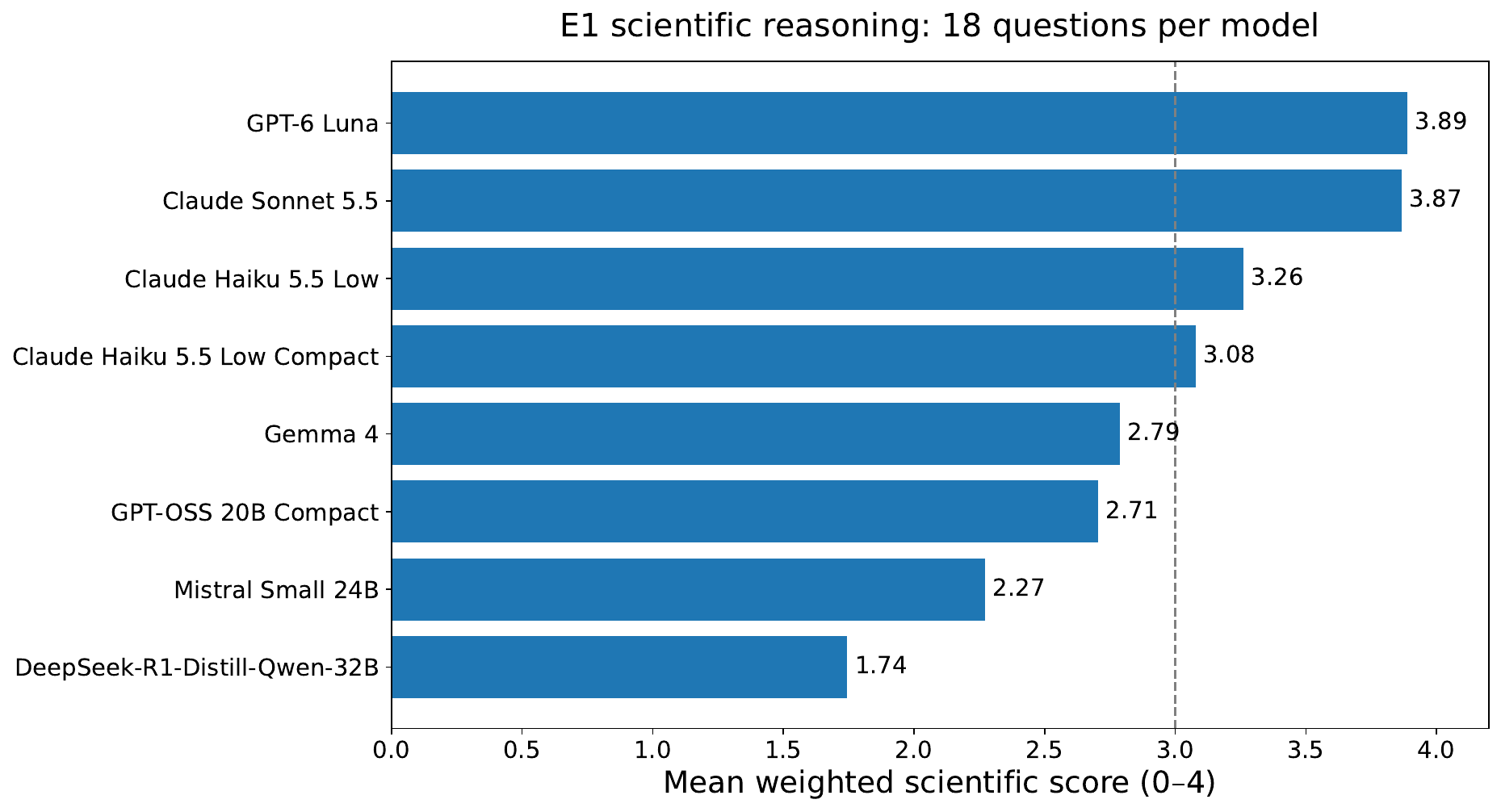}
\caption{\anubhav{Weighted mean scientific scores across the 18 E1 development questions per model. All eight configurations were assessed using the same five-criterion scientific rubric. The dashed line marks the predeclared mean-score threshold of 3.0, not a statistical significance cutoff. Claude Opus 5.5 performed the scoring without blinding; small score differences should not be interpreted as proven model superiority.}}
\label{fig:e1-eight-overall}
\end{figure}

\begin{figure}[htbp]
\centering
\includegraphics[width=\linewidth]{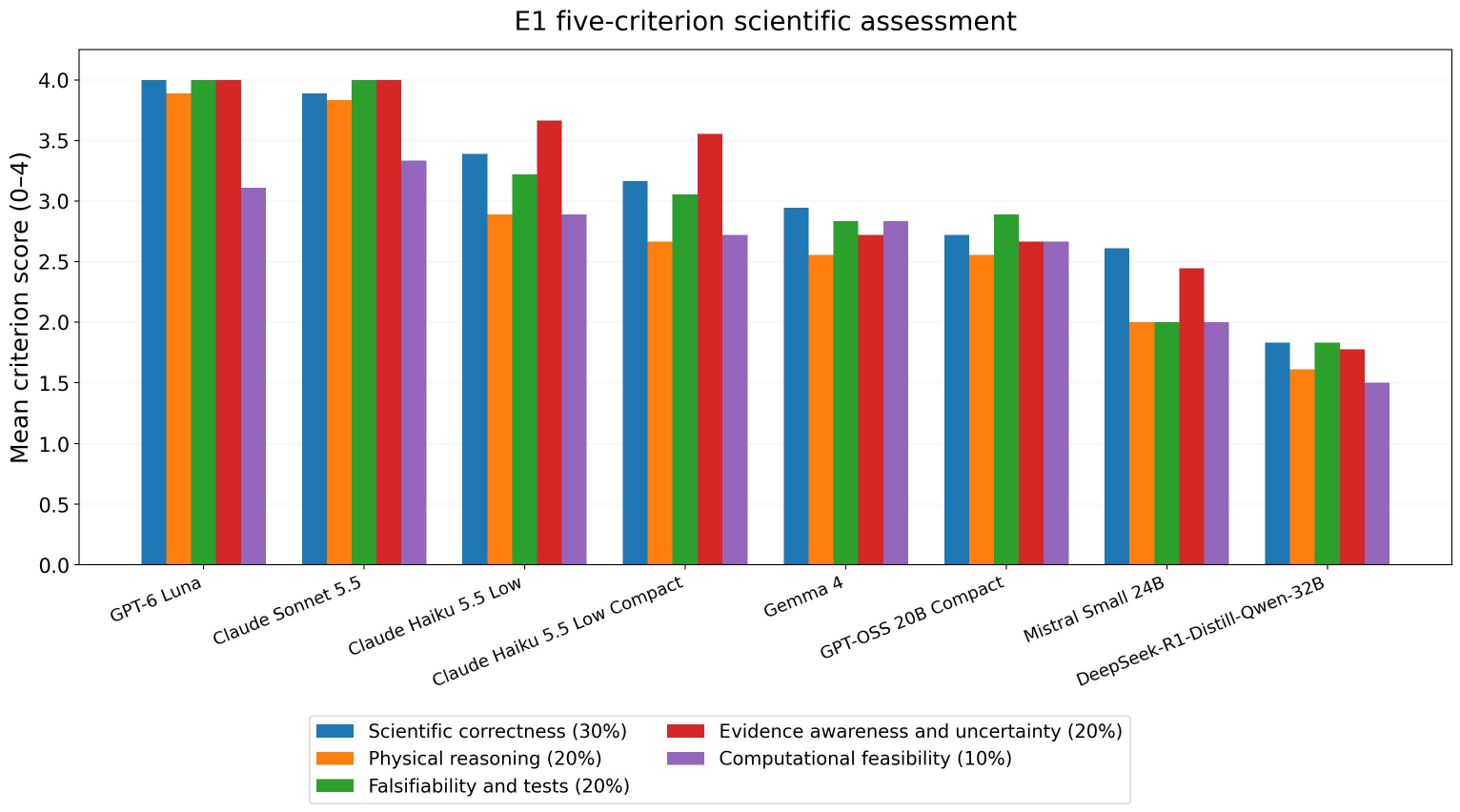}
\caption{\anubhav{Mean scores assigned by Claude Opus 5.5 on the five scientific criteria, each rated 0--4 across the same 18 questions per candidate. Scientific correctness contributes 30\%, physical reasoning 20\%, falsifiability and tests 20\%, evidence awareness and uncertainty 20\%, and computational feasibility 10\% to the weighted overall score.}}
\label{fig:e1-eight-criteria}
\end{figure}

\begingroup\anubhavcolor{}Figures~\ref{fig:e1-eight-overall} and~\ref{fig:e1-eight-criteria} summarize the overall and criterion-level scores assigned by Claude Opus 5.5 to the 144 responses in E1.\endgroup{}

\paragraph{Scientific findings and decision limitations.}
\begingroup\anubhavcolor{}GPT-6 Luna and Claude Sonnet 5.5 receive the highest overall scores, followed by the two Claude Haiku configurations; these four exceed the predeclared threshold (Figure~\ref{fig:e1-eight-overall}). An independent, blinded evaluation conducted by a human expert confirmed the model ranking obtained through the assessment performed by Claude Opus 5.5. The leading configurations perform particularly well in scientific correctness, falsifiability, and evidence awareness, whereas physical reasoning and computational feasibility are relatively weaker criteria for several other configurations (Figure~\ref{fig:e1-eight-criteria}).\endgroup{}

\begingroup\anubhavcolor{}The responses reveal practical challenges in accounting for stoichiometry and supercell sizes, justifying energetic rankings, distinguishing structural and magnetic hypotheses, and designing feasible numerical tests. These observations favor selecting reasoning backends according to their scientific and computational suitability rather than aggregate score alone, and motivate explicit numerical evidence checks before accepting proposed conclusions. The complete responses and per-question assessments are available in the supplementary material.\endgroup{}

\subsection{E2: Scientific assessment of fixed numerical evidence}
\label{sec:results_phase}
\begingroup\anubhavcolor{}E2 compares reasoning strategies on identical fixed numerical evidence using the assessment criteria defined in Section~\ref{sec:setup:e2}. The reference verdicts comprise 12 supported, one contradicted, and eight unresolved claims, spanning missing evidence, invalid calculations, incomplete convergence, and insufficient precision. Table~\ref{tab:e2_examples} illustrates these assessment scenarios.\endgroup{}

\begin{table}[htbp]\anubhavcolor{}\centering\footnotesize
\caption{Representative E2 claims, decisive evidence or limitation, and reference decisions. Forces are in eV/\AA{}.}
\label{tab:e2_examples}
\begin{tabularx}{\linewidth}{@{}p{.15\linewidth}XXp{.14\linewidth}l@{}}\toprule
Material & Claim & Evidence & Verdict & DFT \\\midrule
LiFePO$_4$ & Ideal lower in energy than antisite & Antisite relaxation diverged & Unresolved & Yes \\
Phosphorene & Threefold coordination & All atoms have three neighbors within 2.5~\AA{} & Supported & No \\
Nb--Ta--O & Negative elemental formation energy & $-2.689$ eV/atom & Supported & No \\
Zn-formate & $\alpha$ preferred over Pbcn & 0.0371 meV/atom below numerical discrepancy & Unresolved & Yes \\
BCC & Ideal force $\leq0.02$ & 0.019855 & Supported & No \\
Cantor FCC & Random1 static force $\leq0.02$ & 0.465874 & Contradicted & No \\\bottomrule\end{tabularx}\end{table}

\begingroup\anubhavcolor{}The deterministic, single-LLM and independent multi-LLM strategies recover every reference verdict; cross-critique introduces one error. Both single-LLM and independent multi-LLM reasoning recover all reference DFT-request decisions, unlike the deterministic and cross-critique strategies. All strategies correctly identify the unresolved cases and achieve unit evidence-attribution scores. Table~\ref{tab:e2_assessment_summary} summarizes material-macro correctness and blinded rubric scores; case-level and evidence-cluster-weighted results are reported in Appendix~\ref{sec:appendix:analyst}.\endgroup{}

\begin{table}[htbp]\anubhavcolor{}\centering\footnotesize
\caption{E2 material-macro outcomes (equal weight per material). Verdict and DFT-request correctness are fractions. Physical reasoning and uncertainty rubric means (0--2) are Claude Opus 5.5 / Gemini 4 Argon.}
\label{tab:e2_assessment_summary}
\begin{tabular}{lcccc}\toprule
Strategy & Verdict & DFT request & Physics & Uncertainty \\\midrule
Deterministic & 1.000 & 0.689 & 0.24 / 0.08 & 0.10 / 0.06 \\
Single LLM & 1.000 & 1.000 & 1.70 / 2.00 & 1.59 / 1.92 \\
Independent multi-LLM & 1.000 & 1.000 & 1.79 / 1.97 & 1.69 / 1.90 \\
Cross-critique & 0.944 & 0.911 & 1.75 / 1.94 & 1.69 / 1.85 \\
\bottomrule\end{tabular}\end{table}

\begingroup\anubhavcolor{}The remaining cross-critique verdict error concerns the ideal Cantor static force: one participant questioned the meaning of the reported maximum force, despite the underlying vector-norm value satisfying the criterion. A split panel produced an unresolved verdict under strict-majority aggregation. In the Nb--Ta--O elemental-reference completeness case and the Cantor sampled-ranking case, one of two participant replies could not be parsed. In each case, the surviving affirmative DFT-request vote did not meet the strict-majority requirement, so the aggregate returned no request despite retaining a correct unresolved verdict and valid evidence attribution. The two individual-reply parsing failures therefore do not contradict the unit strategy-level evidence-attribution scores. Deterministic explanations receive lower physical-reasoning and uncertainty scores than LLM explanations. The observed one- or two-case differences do not establish statistical superiority of any LLM strategy, particularly given the nine shared evidence clusters, single seed, model-based raters, and absence of independent answer-key review. The LiFePO$_4$ PBE calculations omit Hubbard $+U$ and do not establish the magnetic ground state; competing-phase reference energies are not systematically available for convex-hull analysis.\endgroup{}

\begin{figure}[htbp]\centering
\includegraphics[width=.83\linewidth]{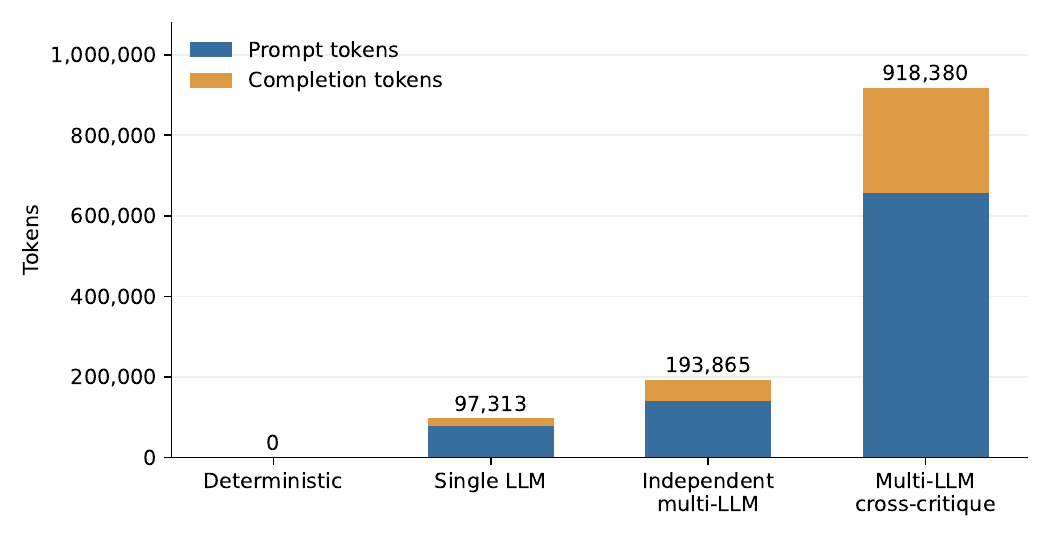}
\caption{\anubhav{E2 inference tokens for the 21 cases, including prompt and completion tokens. The deterministic strategy uses no LLM inference.}}\label{fig:e2_inference_tokens}
\end{figure}

\begingroup\anubhavcolor{}Cross-critique incurs substantially higher inference cost than either alternative LLM strategy (Figure~\ref{fig:e2_inference_tokens}), without improving observed correctness. These costs refer to the evaluated responses, not benchmark development or auditing.\endgroup{}

\subsection{\anubhav{E3: Evidence-driven adaptive atomistic investigation}}
\label{sec:results:e3}
\subsubsection{\anubhav{MLIP benchmark and backend selection}}
\label{sec:results:e3_mlip_benchmark}
\begingroup\anubhavcolor{}E3 examines how MLIP relaxation results guide candidate selection and refinement of scientific expectations. We first benchmark pretrained MLIPs on a common DFT reference set to guide the selection of an atomistic backend. We then evaluate the iterative reasoning--simulation--feedback workflow.\endgroup{}

\begin{figure}[htbp]
\centering\includegraphics[width=\linewidth]{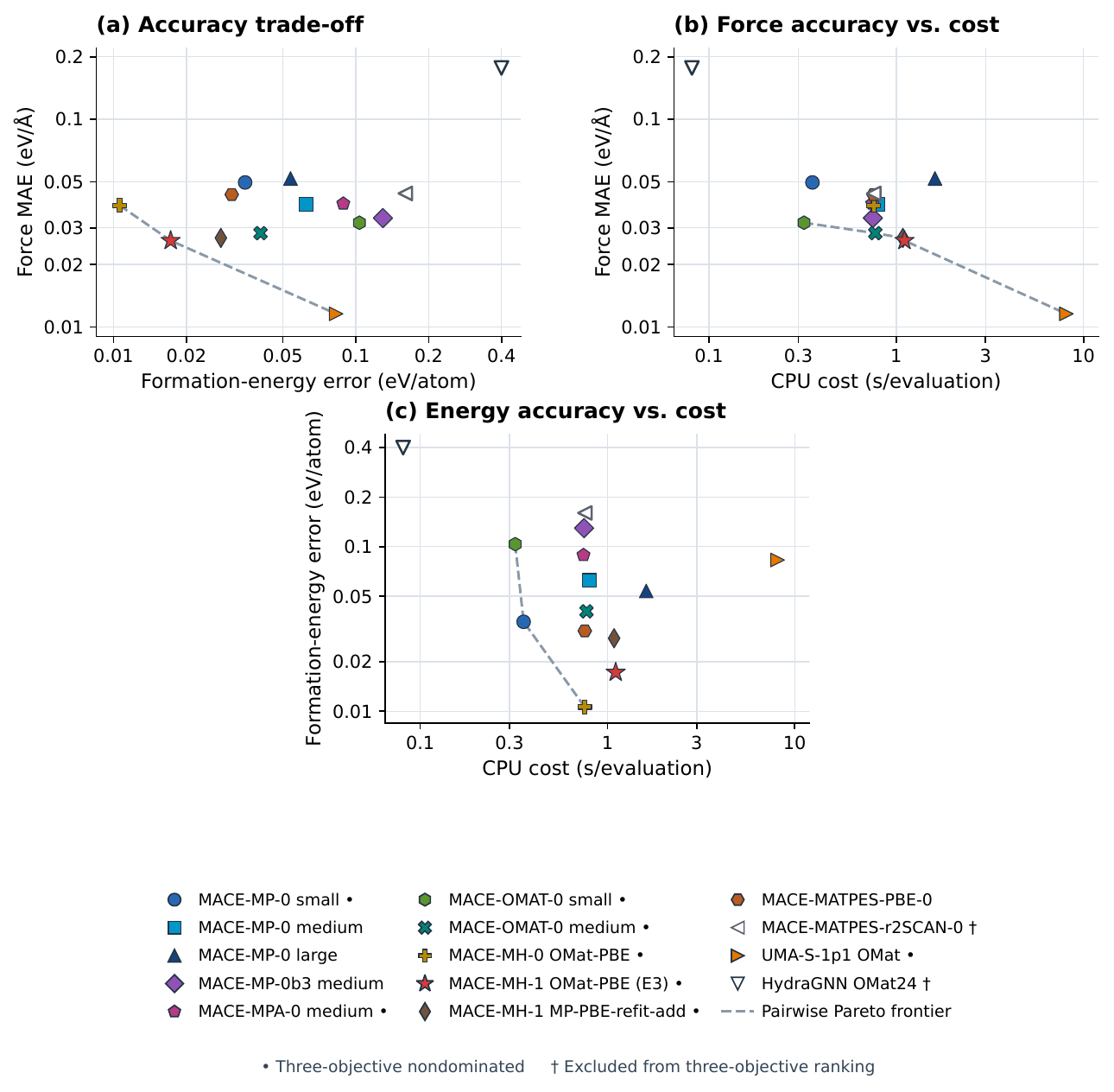}
\caption{\anubhav{Multiobjective comparison on the 28 joint-qualified Codabench cases: (a) force versus formation-energy error; (b) force error versus amortized CPU cost; (c) formation-energy error versus cost. Each model has a unique color and marker, consistent across all panels. Dashed lines connect pairwise nondominated configurations; bullets in the legend identify three-objective nondominance, and the enlarged star identifies the E3 checkpoint (MACE-MH-1 OMat-PBE). The open r2SCAN marker is excluded from energy-based rankings; the open HydraGNN marker is excluded from cost-based rankings because its timing scope is unverified. Both are excluded from three-objective membership. All axes use logarithmic scales to resolve the spread of model errors and costs. Costs cover 74 evaluations and include setup, elemental references and backend overhead, rather than isolated inference latency.}}
\label{fig:e3_mlip_pareto}
\end{figure}

\begingroup\anubhavcolor{}Figure~\ref{fig:e3_mlip_pareto} compares the accuracy and computational cost of the pretrained MLIPs using the qualified DFT reference dataset. The results identify several complementary trade-offs between force accuracy, formation-energy accuracy, and computational cost, providing the basis for selecting MACE-MH-1 OMat-PBE for the adaptive investigations in E3.\endgroup{}

\begingroup\anubhavcolor{}UMA-S-1p1 OMat leads the force metric, while MACE-MH-0 OMat-PBE leads the formation-energy metric on the joint-qualified cohort (Figure~\ref{fig:e3_mlip_pareto}). MACE-MH-1 OMat-PBE ranks second on both accuracy metrics and lies on the accuracy-only Pareto frontier. This combination makes it an attractive choice for investigations requiring both geometry optimization and energetic comparisons.\endgroup{}

\begingroup\anubhavcolor{}MACE-MH-1 OMat-PBE remains nondominated when computational cost is included. Its measured amortized CPU cost is approximately seven times lower than that of UMA, while its formation-energy accuracy is higher on both qualified energy cohorts. Compared with MACE-OMAT-0 medium, it improves both accuracy metrics at a moderate increase in CPU cost. These complementary trade-offs motivate backend flexibility rather than a universally preferred MLIP. The timings include setup and elemental-reference calculations. \zekun{The selected MACE-MH-1 OMat-PBE potential was subsequently deployed on Perlmutter NVIDIA A100 GPUs for the adaptive geometry optimizations described in Section~\ref{sec:results:e3_mlip_campaigns}.}\endgroup{}

\begingroup\anubhavcolor{}Formation-energy errors on individual structures do not directly quantify errors in relative energies between configurations of identical composition, for which systematic energy errors may partially cancel. Such cancellation has not been quantified for the E3 systems. Predicted energies and structural rearrangements provide the numerical observations available to the LLM during exploration; material-specific energetic hypotheses would require targeted, appropriately converged DFT validation and uncertainty assessment in a dedicated scientific campaign.\endgroup{}

\subsubsection{\anubhav{Adaptive exploration results}}
\label{sec:results:e3_mlip_campaigns}
\begingroup\anubhavcolor{}E3 evaluates how numerical feedback informs subsequent computational investigations and scientific expectations. The LLM adapts its acquisition strategy along two complementary dimensions: computational feasibility, informed by relaxation convergence and cost, and scientific exploration, informed by predicted energies and structural rearrangements. The six material systems provide distinct workloads for examining these behaviors. Following the initial campaign launch, the scientific expectations, candidate allocations, numerical evidence assessments, and subsequent computational decisions were generated without human intervention between successive rounds. The observed evolution of the investigation strategies thus reflects the interaction between LLM-based reasoning and numerical feedback within the automated workflow.\endgroup{}

\begin{figure}[p]
\centering
\includegraphics[width=\linewidth]{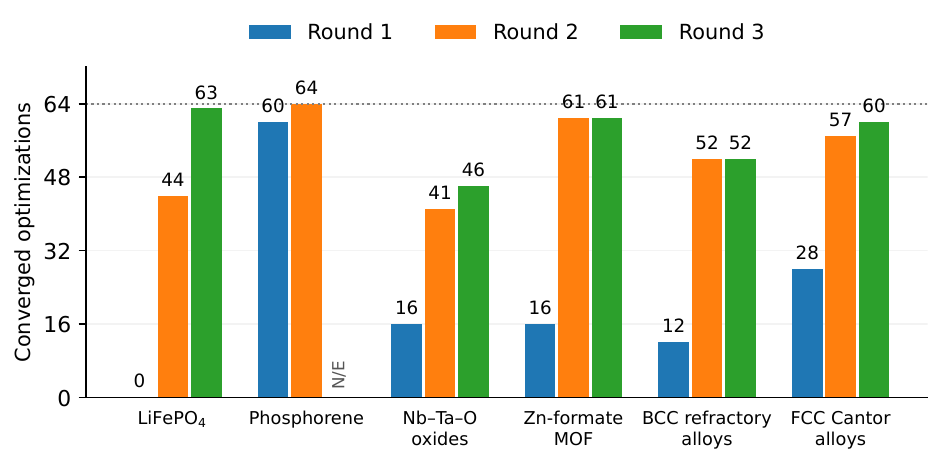}
\caption{\anubhav{Converged E3 geometry optimizations in each acquisition round (64 attempted optimizations per executed round). The bars show the recorded counts, with \emph{N/E} marking phosphorene's unexecuted third round. The material-specific optimization budgets are defined in Section~\ref{sec:setup:e3_mlip}.}}
\label{fig:e3_mlip_round_convergence}
\end{figure}

\begingroup\anubhavcolor{}All six adaptive campaigns used exclusively frozen MACE-MH-1 OMat-PBE with LLM-guided candidate allocations. Across the six material systems, the autonomous investigations dispatched 1,088 geometry optimizations, of which 733 satisfied the prescribed convergence criteria. Figure~\ref{fig:e3_mlip_round_convergence} summarizes convergence trajectories, while Appendix~\ref{sec:appendix:e3_mlip_outcomes} provides complete counts. Zn-formate used a longer optimization budget, and phosphorene completed only two rounds.\endgroup{}

\begingroup\anubhavcolor{}The observed convergence trajectories accompany changes in structure size, composition, and perturbation. Without a matched nonadaptive control, they do not isolate a causal benefit of LLM guidance.\endgroup{}

\paragraph{\anubhav{Computational adaptation.}}
\begingroup\anubhavcolor{}\noindent\textbf{LiFePO$_4$.}
The initial olivine, antisite, and strain calculations reached the time limit before a recorded initial force evaluation; this establishes an execution failure, not physical relaxation difficulty. Subsequent calculations favored smaller strained olivine cells after their successful relaxation, reallocating effort away from the 224-atom tier (Table~\ref{tab:e3_mlip_size_adaptation}). This is adaptive computational planning rather than evidence of improved physical properties. The initial recovery cannot be attributed solely to sampling changes. Prior DFT work shows the relevance of Hubbard corrections to olivine redox energetics~\cite{zhou2004redox}; these convergence results do not constitute a redox or defect-energy comparison.\endgroup{}

\begingroup\anubhavcolor{}\noindent\textbf{Zn-formate MOF (10,000-step relaxation limit).}
Only the smallest (216-atom) framework cells converged initially; larger cells exhausted the step or time budget. The LLM therefore concentrated subsequent sampling on the tractable size while retaining exploratory trials at larger sizes (Table~\ref{tab:e3_mlip_size_adaptation}). The improved convergence fraction accompanied this redistribution rather than progressive improvement of the same structure.\endgroup{}

\begingroup\anubhavcolor{}\noindent\textbf{BCC refractory alloys.}
Initial sampling favored broad coverage of chemical compositions and structure sizes, but the largest cells failed to converge. The LLM subsequently concentrated computational effort on smaller NbTaVZr configurations while retaining exploration of five- and six-component alloys and successful bounded-strain and substitutional-ordering actions. The same five reduced compositions were sampled in every round, with their relative allocations evolving in response to numerical feedback. Six-component candidates accounted for 34, 18, and 15 attempts across the three rounds, of which 1, 12, and 12 converged, respectively (Table~\ref{tab:e3_bcc_composition} in Appendix~\ref{sec:appendix:performance}). Meanwhile, the median sampled structure size decreased from 112 to 32 atoms and remained at 32 in round~3.

The representative configurations in Figure~\ref{fig:e3_mlip_representative_structures} in Appendix~\ref{sec:appendix:performance} illustrate how the adaptive investigation accommodates chemical complexity while controlling computational cost: a nonconverged 128-atom NbTaVZr configuration in round~1, a converged 32-atom NbTaVZr configuration in round~2, and a converged 24-atom NbTaVHfZrTi configuration in round~3. These distinct candidates illustrate adaptive sampling of admissible elemental combinations, relative elemental populations, structure sizes, and atomic occupations. Larger and Hf/Ti-containing structures exhibited substantial predicted RMS atomic displacements, motivating further investigations of the influence of chemistry on structural rearrangements. Matched comparisons and additional configurational sampling, together with qualification of relative energies, would be required to quantify these effects and establish statistically converged property distributions.\endgroup{}

\begingroup\anubhavcolor{}\noindent\textbf{FCC Cantor alloys.}
Initial sampling of equiatomic and off-stoichiometric Cantor compositions favored large cells, but smaller cells converged more reliably. The LLM shifted effort toward smaller tiers and subsequently adjusted the allocation for Cr$_2$MnFeCoNi, which exhibited poorer convergence at tier~16 than other compositions. The resulting strategy incorporated composition-dependent convergence, cell size, ordering, and strain. Long-duration annealing experiments report decomposition of CrMnFeCoNi at intermediate temperatures~\cite{otto2016decomposition}; the present fixed-prototype samples cannot establish competing-phase stability or finite-temperature phase behavior.\endgroup{}

\paragraph{\anubhav{Scientific adaptation.}}
\begingroup\anubhavcolor{}\noindent\textbf{Phosphorene.}
The initial strain and reconstruction calculations motivated two expectations: sampled blue-phosphorene configurations may access lower MACE energies than black-phosphorene configurations, and reconstruction may access lower-energy black configurations than bounded strain. The LLM consequently favored blue phosphorene and intermediate-size black reconstructions. Across the dispatched configurations, black-template energies span approximately $-5.316$ to $-5.259$~eV/atom and blue-template energies cluster near $-5.376$~eV/atom, including nonconverged endpoints. These generation labels do not verify endpoint topology, and the predicted differences are not intrinsic ideal-polymorph energy differences. DFT predicts nearly degenerate ideal black and blue phosphorus~\cite{zhu2014blue}; matched DFT comparisons are needed to distinguish strain, reconstruction, and MLIP error. Despite complete second-round convergence, the third round was not dispatched because the generator could not assemble the required unique batch. Symmetry-equivalent candidates were rejected, leaving only eight partial candidates.\endgroup{}

\begingroup\anubhavcolor{}\noindent\textbf{Nb--Ta--O oxides.}
Initial sampling covered eight composition labels spanning binary and ternary oxides, together with multiple structure generators, symmetries, and vacancy configurations. The subsequent rounds retained this recorded chemical search space. Numerical observations from successful smaller, high-symmetry AFLOW configurations motivated increased sampling of unstrained NbO$_2$, TaO$_2$, and NbTaO$_4$ prototypes alongside selected vacancies and pentoxides. The subsequent investigations therefore redistributed sampling among the recorded oxide stoichiometries and structural generation strategies (Table~\ref{tab:e3_mlip_size_adaptation}). Converged ternary configurations were obtained in all three rounds (four, three, and four, respectively), including NbTaO$_4$ and NbTaO$_5$. The representative configurations in Appendix~\ref{sec:appendix:e3_mlip_outcomes} illustrate the diversity of chemical stoichiometries and cell sizes explored through successive investigation rounds. Periodic geometry diagnostics provide additional information for screening, although MLIP convergence alone does not establish chemically plausible coordination or thermodynamic stability.\endgroup{}

\paragraph{\anubhav{Energy-driven scientific expectations in Zn-formate.}}
\begingroup\anubhavcolor{}In addition to adapting the framework size, the LLM used the round-1 MACE-MH-1 OMat-PBE energies to formulate an expectation about the relative energetics of perturbation mechanisms. Its round-2 rationale favored formate C--H orientation perturbations because their mean relaxed energy was slightly lower than that of connectivity-preserving distortions. The next allocation retained both mechanisms, including a second structural family, and the round-3 rationale continued to favor formate C--H orientation while preserving coverage of both families.\endgroup{}

\begingroup\anubhavcolor{}Table~\ref{tab:e3_production_mof_energy} shows that the predicted energetic ordering persists across rounds and within both sampled structural families in rounds~2 and~3. The small predicted energy differences do not establish whether the configurations correspond to distinct local minima or structurally equivalent relaxed arrangements. \zekun{The E3 MACE calculations were performed without an explicit D3 correction. The resulting numerical observations informed successive acquisition decisions and motivate further investigations using dispersion-inclusive computational methods to resolve the relative energetics of the framework configurations.}\endgroup{}

\begin{table}[H]\anubhavcolor{}
\centering\small
\caption{Zn-formate production results: converged 216-atom structures by perturbation mechanism. The predicted energy difference is the mean MACE connectivity-distortion energy minus the mean MACE formate C--H orientation energy. One bounded-strain structure in round~1 is excluded.}
\label{tab:e3_production_mof_energy}
\begin{tabular}{lrrr}
\toprule
Round & Formate C--H orientation & Connectivity distortion & Difference (meV/atom) \\
\midrule
1 & 7 & 8 & 0.14 \\
2 & 32 & 29 & 0.12 \\
3 & 32 & 29 & 0.13 \\
\bottomrule
\end{tabular}
\end{table}

\begin{figure}[htbp]
\centering
\includegraphics[width=0.9\linewidth]{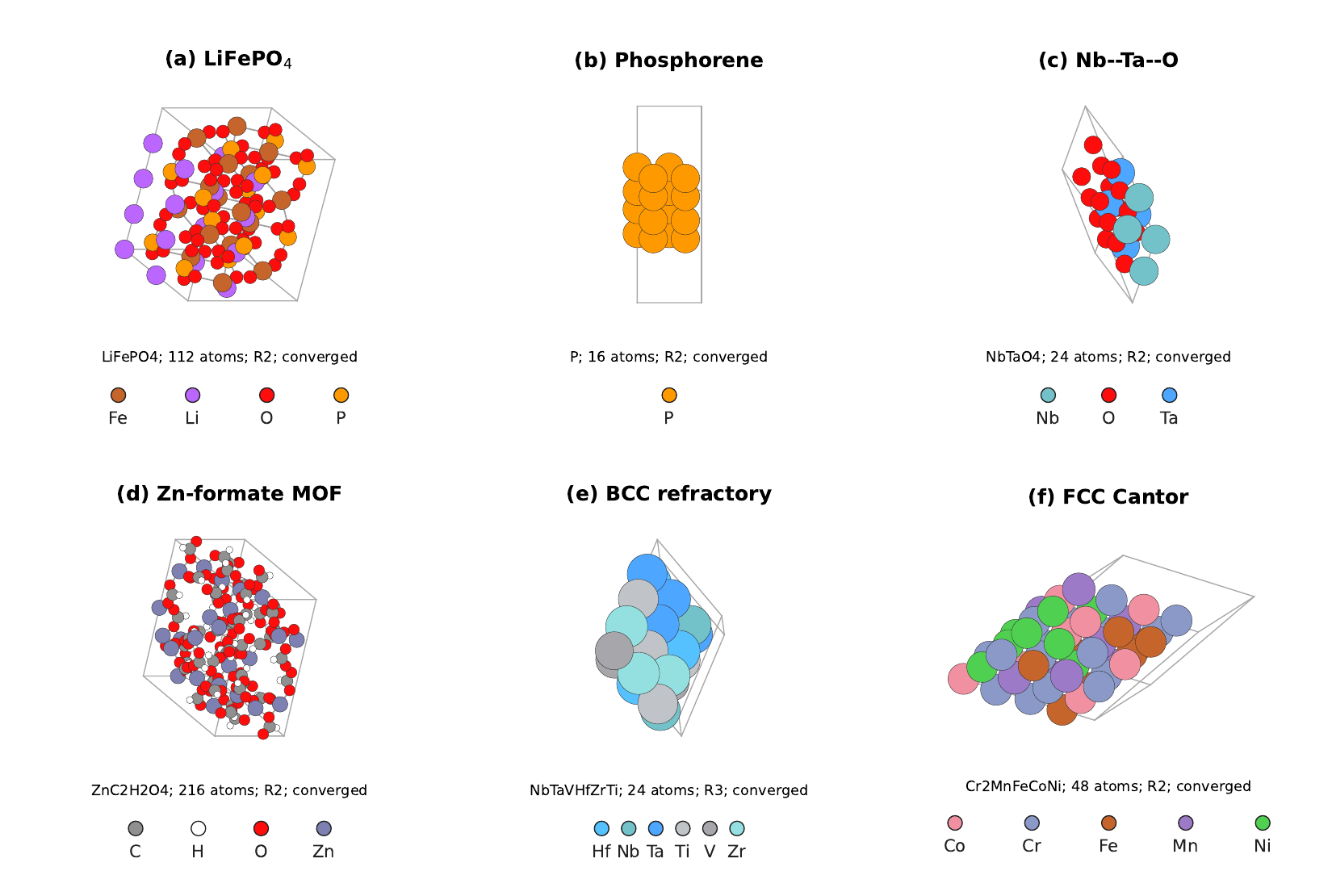}
\caption{\anubhav{Selected E3 endpoints from the six explored material systems, rendered using the recorded coordinates. Panels use round~2 except the six-component BCC alloy, which uses round~3. The Nb--Ta--O panel shows a converged 24-atom NbTaO$_4$ configuration from round~2. Examples are not necessarily equilibrium or physically validated structures; the panel status identifies numerical convergence. The full round-by-round grid and selection details appear in Appendix~\ref{sec:appendix:e3_mlip_outcomes}.}}
\label{fig:e3_compact_structures}
\end{figure}

\begingroup\anubhavcolor{}Figure~\ref{fig:e3_compact_structures} illustrates the diversity of chemical compositions and crystallographic configurations investigated through the adaptive campaigns. The selected structures encompass ionic compounds, two-dimensional materials, ternary oxides, porous frameworks, and compositionally complex metallic alloys. In particular, the NbTaO$_4$ and six-component NbTaVHfZrTi configurations illustrate the ability of MATSIM-AGENTS to explore multicomponent chemical spaces while adapting structural configurations and computational workloads in response to numerical evidence.\endgroup{}

\paragraph{Dependence on structure size and relaxation steps.}
\begingroup\anubhavcolor{}Table~\ref{tab:e3_mlip_size_adaptation} summarizes evidence-driven sampling changes and convergence outcomes. Figures~\ref{fig:e3_mlip_atom_histograms} and~\ref{fig:e3_mlip_step_histograms} in Appendix~\ref{sec:appendix:e3_mlip_outcomes} show how sampled sizes and successful relaxation effort vary across rounds. The distinct Zn-formate budget must be considered when comparing campaigns.\endgroup{}

\begin{table}[H]\anubhavcolor{}
\centering\footnotesize
\caption{Evidence-driven changes in E3 sampling across all six material systems. Convergence counts are shown in chronological round order (up to 64 attempts per executed round); N/E denotes phosphorene round~3, which was not executed because the required batch of unique candidates could not be generated.}
\label{tab:e3_mlip_size_adaptation}
\renewcommand{\arraystretch}{1.15}
\begin{tabularx}{\linewidth}{@{}>{\RaggedRight\arraybackslash}p{0.16\linewidth}>{\RaggedRight\arraybackslash}X>{\RaggedRight\arraybackslash}X>{\RaggedRight\arraybackslash}p{0.17\linewidth}@{}}
\toprule
\textbf{Material} & \textbf{Evidence used by the LLM} & \textbf{Revised sampling allocation} & \textbf{Converged} \\
\midrule
LiFePO$_4$ & Smaller strained olivine structures performed well in round~2 & Assigned 63/64 round-3 trials to tiers~4, 8, and~16 & 44/64 $\rightarrow$ 63/64 \\
Phosphorene & Reconstructions and strain choices yielded promising MACE energies; all round-2 relaxations converged & Refined reconstruction and strain sampling for round~3; generation stopped when 64 unique candidates could not be assembled & 60/64 $\rightarrow$ 64/64 $\rightarrow$ N/E \\
Nb--Ta--O & Small, high-symmetry AFLOW prototypes and selected oxygen-vacancy actions converged more reliably & Assigned 58/64 round-2 trials to smaller tiers; subsequently favored unstrained prototypes and selected vacancies & 16/64 $\rightarrow$ 41/64 $\rightarrow$ 46/64 \\
Zn-formate MOF & Only 24-formula-unit (FU) cells converged in round~1; larger cells exhausted steps or timed out & Shifted from 16 to 61 of 64 trials at 24~FU in rounds~2 and~3 & 16/64 $\rightarrow$ 61/64 \\
BCC refractory & Larger cells rarely converged in round~1 & Increased tiers~4 and~8 from 12 to 49 trials in round~2 & 12/64 $\rightarrow$ 52/64 \\
FCC Cantor & Small cells converged more often than large cells in round~1 & Assigned 57/64 round-2 trials to tiers~8 and~16 & 28/64 $\rightarrow$ 57/64 \\
\bottomrule
\end{tabularx}
\end{table}

\begingroup\anubhavcolor{}The reconciled Perlmutter allocation totaled 206.88 GPU-hours, including 86.14 summed worker GPU-hours. The extended Zn-formate budget accounts for a substantial share of the allocation. Worker GPU-hours describe task-level activity, not hardware utilization.\endgroup{}

\begingroup\anubhavcolor{}Collectively, these investigations illustrate evidence-driven refinement of sampling strategies within material-specific acquisition spaces. Across the 1,088 dispatched candidates, the recorded elemental populations, compositions, and structure sizes were consistent with the documented acquisition spaces. The framework uses numerical observations to balance chemical and configurational diversity with computational feasibility. This adaptability is particularly relevant to high-dimensional materials spaces, where the combinatorial complexity of candidate configurations makes exhaustive investigation impractical. Targeted DFT evidence would be needed to test emerging physical hypotheses; E4 examines the cost and distributed execution of such calculations.\endgroup{}

\subsection{\anubhav{E4: Computational bottlenecks and distributed DFT execution}}
\label{sec:results:crossplatform}
\anubhav{The numerical results in this section characterize three complementary aspects of the computational scalability of \textsc{matsim-agents}. First, E4a identifies the dominant computational bottlenecks in active-learning workflows across six material systems. Second, E4b investigates strong scaling on Perlmutter, assessing how increasing computational resources reduces the execution time of a fixed DFT-labeling workload. Third, E4c investigates weak scaling on Aurora, assessing the ability to accommodate increasingly large geometry-optimization workloads through concurrent execution of independent DFT calculations. Together, these studies characterize the computational bottlenecks and the potential for accelerating large-scale atomistic materials investigations on heterogeneous HPC systems.}

\subsubsection{\anubhav{E4a: Active-learning cost decomposition}}
\begin{figure}[H]
\centering
\includegraphics[width=\columnwidth]{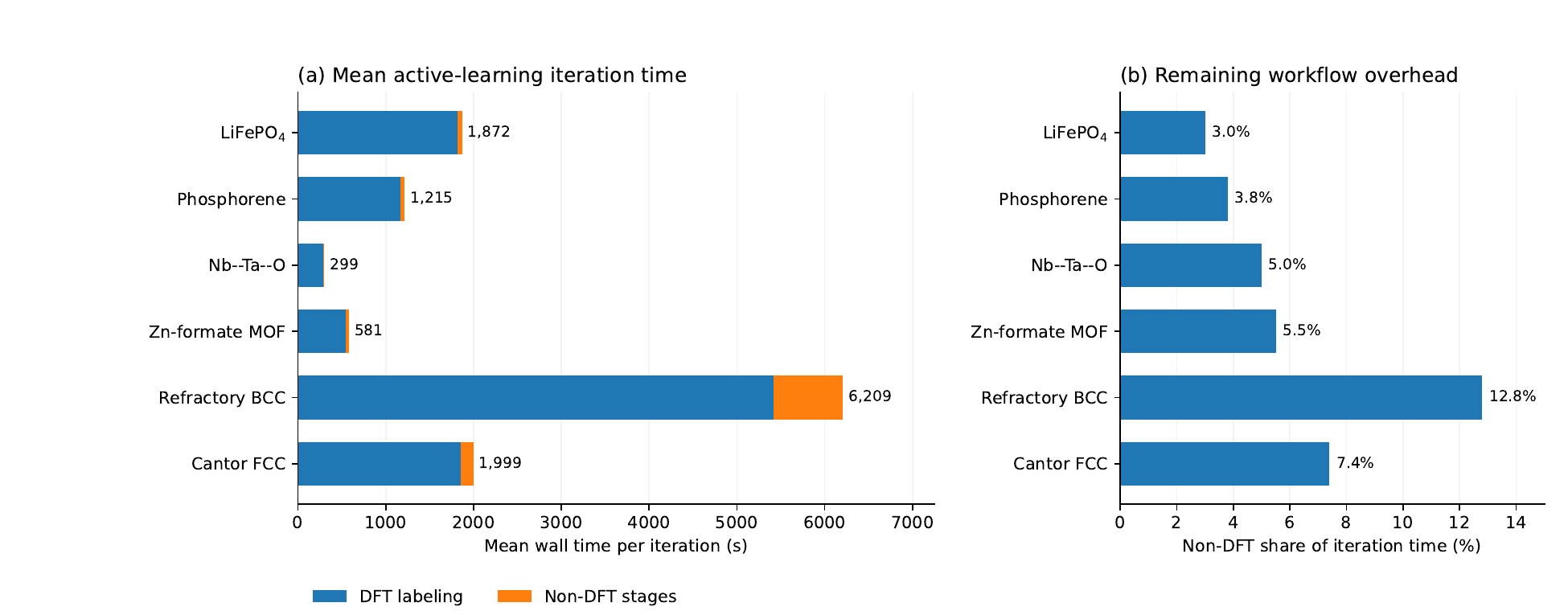}
\caption{\anubhav{Active-learning mean iteration wall-time decomposition for six material systems. (a) DFT labeling and all remaining stages combined, in seconds per iteration. (b) Non-DFT share of iteration time. All six material systems are shown on the same basis; the data provenance and rounding treatment are documented in Appendix~\ref{sec:appendix:historical_al}. The DFT labeling calculations use VASP~6.6.1 with campaign-specific numerical settings, distinct from the E2 fixed-evidence protocols. The measurements characterize stage-level costs in active-learning workflows; Aurora results characterize production geometry-relaxation throughput.}}
\label{fig:al_timing}
\end{figure}

\begingroup\anubhavcolor{}DFT labeling dominates active-learning iteration wall time across all six investigated material systems, accounting for 87.2--97.0\% (Figure~\ref{fig:al_timing}). This identifies first-principles evidence acquisition as the principal computational bottleneck. Appendix~\ref{sec:appendix:historical_al} documents timing provenance and calculation methods.\endgroup{}

\Needspace{6\baselineskip}
\subsubsection{\anubhav{E4b: Perlmutter strong scaling}}
\begin{figure}[H]
\centering
\includegraphics[width=\columnwidth]{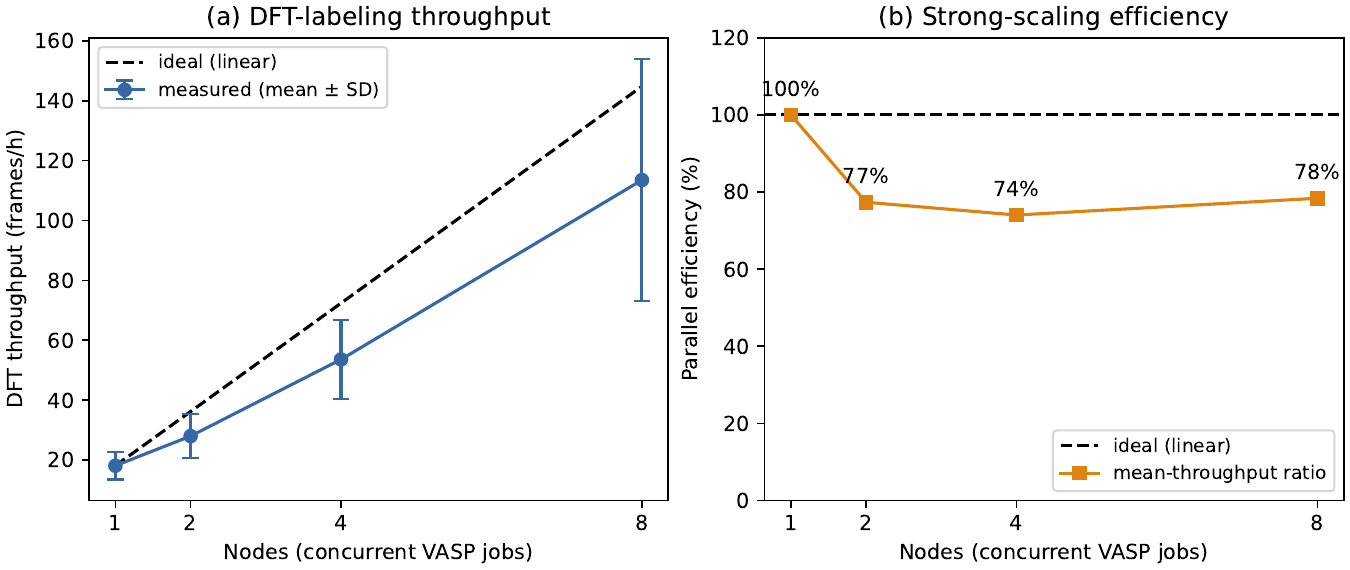}
\caption{\anubhav{Strong scaling of the \acs{DFT}-labeling stage on Perlmutter: a fixed
32-frame FCC \ac{HEA} workload labeled with $N$-way single-point \ac{VASP}
concurrency ($N\in\{1,2,4,8\}$ one-node jobs, four A100 ranks each).
(a) Work-normalized \ac{DFT} throughput (converged frames per \ac{DFT}-hour)
and (b) parallel efficiency computed as $100\overline{\Theta}(N)/(N\overline{\Theta}(1))$. Panel (a) reports means and standard deviations over five workload draws. Panel (b) shows ratios of the reported mean throughputs; paired-draw uncertainties are unavailable and are not plotted. Dashed lines indicate ideal scaling.}}
\label{fig:al_dft_scaling}
\end{figure}

\begingroup\anubhavcolor{}The fixed 32-frame Perlmutter workload shows that concurrent DFT labeling substantially increases throughput, reaching a 6.28-fold speedup on eight nodes (Figure~\ref{fig:al_dft_scaling}). Departures from ideal scaling reflect the potential impact of heterogeneous electronic convergence and slower tasks on batch completion. These summary measurements characterize the labeling stage; original task logs remain to be reconciled (Appendix~\ref{sec:results:scaling}).\endgroup{}

\subsubsection{\anubhav{E4c: Aurora weak scaling}}
\begingroup\anubhavcolor{}Geometry optimization introduces variable ionic iteration counts and continuation requirements. Table~\ref{tab:e4-aurora-weak-results} summarizes preliminary weak-scaling measurements across three materials, including the partially qualified 16-node phosphorene execution. Each point has one repetition; efficiency is reported only for complete qualified workloads.\endgroup{}

\begin{table}[htbp]\anubhavcolor{}
\centering
\caption{Preliminary Aurora VASP weak-scaling measurements (one repetition per point). All rows except the marked 16-node execution completed every planned task and passed the respective force-convergence gate. For the marked row, application makespan is reconstructed from the first task start and last task end timestamps; its throughput counts only converged tasks and no qualified efficiency is assigned. Efficiency is expressed as a percentage and normalized to the smallest valid measured node count \emph{within each material}. Node-hours report allocated execution cost.}
\label{tab:e4-aurora-weak-results}
\begingroup\footnotesize\setlength{\tabcolsep}{3.5pt}\renewcommand{\arraystretch}{1.13}
\begin{tabularx}{\linewidth}{@{}>{\RaggedRight\arraybackslash}p{0.19\linewidth}r r r r r r X@{}}
\toprule
Material & Nodes & Valid & Time (h) & Tasks/h & $E_{\mathrm{w}}$ (\%) & $I$ & Node-h \\
\midrule
Nb--Ta--O & 1 & 2/2 & 3.367 & 0.594 & 100.0 & 1.039 & 3.368 \\
& 2 & 4/4 & 3.714 & 1.077 & 90.7 & 1.208 & 7.428 \\
& 4 & 8/8 & 3.852 & 2.077 & 87.4 & 1.178 & 15.409 \\
\addlinespace
Phosphorene & 1 & 2/2 & 1.979 & 1.011 & 100.0 & 1.775 & 1.979 \\
& 2 & 4/4 & 3.975 & 1.006 & 49.8 & 1.709 & 7.952 \\
& 4 & 8/8 & 4.599 & 1.739 & 43.0 & 1.772 & 18.400 \\
& 16$^{\dagger}$ & 31/32 & 4.758 & 6.52 & -- & 1.94 & 76.24 \\
\addlinespace
Zn-formate MOF & 1 & 2/2 & 4.176 & 0.479 & 100.0 & 1.238 & 4.176 \\
& 2 & 4/4 & 4.169 & 0.960 & 100.2 & 1.552 & 8.338 \\
\bottomrule
\end{tabularx}
\endgroup
\end{table}

\begingroup\anubhavcolor{}Nb--Ta--O retains high weak-scaling efficiency through four nodes, while Zn-formate nearly doubles throughput at essentially constant makespan between one and two nodes. Phosphorene exhibits substantially lower efficiency and greater task-time imbalance (Table~\ref{tab:e4-aurora-weak-results}), illustrating how heterogeneous relaxation durations can limit concurrent workload completion.\endgroup{}

\begingroup\anubhavcolor{}The 16-node phosphorene execution qualified all but one relaxation (Table~\ref{tab:e4-aurora-weak-results}). Identically sized cells required markedly different numbers of ionic steps and task durations. The unsuccessful calculation failed through electronic nonconvergence, not exhaustion of the time limit. The same configuration converged in a subsequent retry of the eight-node execution after changing electronic minimization settings; no corresponding recovery is recorded for the 16-node run. This establishes concurrent dispatch at 16 nodes, but not a complete qualified weak-scaling point. Appendix~\ref{sec:appendix:e4_execution} provides execution provenance.\endgroup{}

\begingroup\anubhavcolor{}Together, these measurements connect the dominant cost of first-principles evidence acquisition to the computational mechanisms governing its distributed execution. Concurrent labeling increases throughput for a fixed workload, while geometry relaxations expose the additional effects of variable task duration and numerical qualification. The measurements characterize task-level orchestration rather than solver-level scaling, a controlled hardware comparison, or the benefit of an alternative scheduling policy. The incomplete Zn-formate fixed-workload strong-scaling campaign and detailed 16-node execution records are documented in Appendix~\ref{sec:appendix:e4_execution}.\endgroup{}

\section{\anubhav{Conclusions and future directions}}
\label{sec:conclusions}
\subsection{\anubhav{Conclusions}}
\begingroup\anubhavcolor{}The four experiments characterize the components of evidence-driven atomistic investigation: E1 formulates scientific hypotheses, E2 evaluates fixed numerical evidence, E3 connects surrogate calculations to successive scientific and computational decisions, and E4 characterizes the cost and distributed execution of first-principles evidence generation. Together they establish complementary capabilities rather than a single experiment exercising the entire workflow. Scalability, portability, configurable inference and interchangeable numerical backends enable these interactions.\endgroup{}

\begingroup\anubhavcolor{}\textbf{Scalability (E4).} DFT labeling accounts for 87.2--97.0\% of mean active-learning iteration wall time, making distributed numerical execution a central requirement. Perlmutter throughput increased by a factor of 6.28 between one and eight nodes, while Aurora executions extended to 16 nodes. The workload-dependent throughput reflects the importance of scheduling and numerical convergence when task durations vary. Ray-based orchestration and persistent execution state support distribution and continuation of these investigations. These measurements characterize task-level numerical scalability; scaling with the number of autonomous scientific reasoning agents was not evaluated.\endgroup{}

\begingroup\anubhavcolor{}\textbf{Portability (E1--E4).} The Perlmutter NVIDIA A100 and Aurora Intel GPU Max executions establish portability across distinct HPC architectures and workload types. Facility-specific adapters separate execution and resource management from scientific workflow logic. Frontier AMD MI250X deployment is also supported, but is not part of the reported numerical scaling evaluation.\endgroup{}

\begingroup\anubhavcolor{}\textbf{Local and remote LLM deployment (E1--E2).} E1 and E2 exercised configurable reasoning and evidence assessment through different model-serving routes. In E2, deterministic evidence assessment recovered all reference scientific verdicts, while single-LLM and independent multi-LLM assessment additionally recovered all reference decisions concerning the need for further DFT calculations. These results highlight the complementary roles of deterministic numerical qualification and LLM-based scientific reasoning. The observed variation in hypothesis quality and the absence of an accuracy gain from cross-critique favor selecting the reasoning configuration according to the scientific task, available computing resources, and inference cost.\endgroup{}

\begingroup\anubhavcolor{}\textbf{Backend flexibility (E2--E3).} The architecture provides configurable interfaces for alternative numerical backends. The comparative MLIP benchmark identifies accuracy--cost trade-offs that motivate checkpoint selection, while E3 uses a single frozen MACE-MH-1 OMat-PBE checkpoint to connect numerical observations to subsequent candidate-allocation decisions. The iterative investigations in E3 illustrate how numerical feedback informs both computational adaptation and scientific adaptation, enabling autonomous refinement of scientific expectations and sampling strategies within prescribed chemical, structural, and computational constraints. The first-principles evidence experiments use VASP; the separate E4 active-learning campaigns combine surrogate sampling, DFT labeling, and dataset updates. These results establish integration of the exercised backends, not equivalent accuracy or unrestricted interchangeability of every supported simulator. Backend-specific qualification remains necessary.\endgroup{}

\begingroup\anubhavcolor{}\vlad{The integration of the four architectural capabilities above would enable a fundamental shift in how atomistic materials investigations are conducted. By automating the formulation of scientific hypotheses, execution of numerical simulations, interpretation of physical evidence, and refinement of investigation strategies, \textsc{matsim-agents} reduces dependence on human intervention throughout the scientific discovery process. Scalability accelerates the exploration of vast, high-dimensional chemical, structural, and configurational spaces that would otherwise be computationally prohibitive to investigate systematically. Portability extends the computational reach of scientific investigations beyond individual HPC facilities, enabling heterogeneous computing resources across multiple facilities to contribute to a unified scientific campaign through coordinated execution, exchange of numerical evidence, and shared scientific decision-making. Flexible LLM deployment reduces dependence on specific inference infrastructures, while backend flexibility enables the physical fidelity, numerical accuracy, and computational cost of simulations to be tailored to the scientific questions being addressed. The integration of these capabilities will make it possible to undertake scientific investigations of greater scale, complexity, and methodological diversity than is practical through predominantly human-directed workflows}.\endgroup{}

\subsection{\anubhav{Future development}}
The modular architecture of MATSIM-AGENTS offers several directions for extending its scientific reach. Broader candidate-generation methods, including molecular representations and generative structure models, could expand applications to organic and hybrid materials. A particularly promising direction is experimental-data-guided inverse characterization, in which agents use measured vibrational or optical spectra to propose, evaluate, and refine candidate compositions and atomistic structures. Additional numerical backends for finite-temperature properties and spectroscopic observables would support these investigations through the same evidence-assessment workflow.

Further developments will focus on uncertainty-aware selection of informative calculations, adaptive improvement of MLIP models, and more reliable multi-agent interpretation of numerical evidence. A further direction is the deployment of swarms comprising thousands of cooperating agents to automate the tuning of DFT simulation parameters, scheduling and coordination of numerical calculations, and dynamic allocation of computational resources across heterogeneous HPC systems.

\section*{Conflicts of interest}
The authors have no conflicts of interest.
\section*{Data availability}
\begingroup\anubhavcolor{}The MATSIM-AGENTS source code used for the reported experiments is available at the frozen GitHub revision \href{https://github.com/ORNL/matsim-agents/commit/25b3237d6acb2ec6c688f49443c9b03e58f3a7e2}{\texttt{25b3237d6acb2ec6c688f49443c9b03e58f3a7e2}}. The Zenodo dataset release~\cite{matsimagents2026data} contains the E3 generated atomistic structures and a subset of the original E2 DFT calculation files (20 calculation archives, approximately 4.3~GB) in \texttt{E2\_raw\_DFT\_outputs\_20261122.tar.zst}.

The accompanying supplementary materials provide the complete E1 model responses and the E2 qualification package, including the frozen claim--evidence packets, numerical audit records, and assessment outputs. Appendix~\ref{sec:appendix:e2_provenance_table} documents the mapping between the E2 evidence and its source calculations. Licensed VASP \texttt{POTCAR} files are excluded from the public archive and must be obtained separately by appropriately licensed users.\endgroup{}
\section*{Acknowledgments}
M. Lupo Pasini thanks Dr. Vladimir Protopopescu for his advice during the drafting of this manuscript.

This work was primarily supported by the U.S. Department of Energy (DOE) Office of Science through its Advanced Scientific Computing Research (ASCR) and Basic Energy Sciences (BES) programs, including the Scientific Discovery through Advanced Computing (SciDAC) project ``FORUM-AI: Foundation Models Orchestrating Reasoning Agents to Uncover Materials Advances and Insight''. Additional support was provided through the seed project ``Critical Minerals and Materials to Unlock Supply (CM2US)'' under the Transformational AI Models Consortium (ModCon) initiative of the DOE Genesis Mission. The authors also acknowledge the AI Services at Scale team within \zekun{AmSC}, another DOE Genesis Mission initiative, for supporting access to and use of large language model services. Computing resources were provided by (i) the Oak Ridge Leadership Computing Facility, a DOE Office of Science user facility, through AmSC allocation award MAT746 and ASCR Leadership Computing Challenge (ALCC) award LRN070; (ii) the Argonne Leadership Computing Facility, a DOE Office of Science user facility at Argonne National Laboratory, supported by ASCR under contract DE-AC02-06CH11357, through AmSC allocation award CM2US and Director's Discretionary award HydraGNN; and (iii) the National Energy Research Scientific Computing Center (NERSC), a DOE Office of Science user facility, through AmSC allocation AMSC001 and awards ``ScienceAtScale@NERSC'' ASCR-ERCAP0034735 and ASCR-ERCAP0036319.

% =============================================================================

\clearpage
\bibliographystyle{unsrtnat}
\bibliography{references}

\clearpage
\phantomsection
\section*{Appendices}
\addcontentsline{toc}{section}{Appendices}
\appendix
\section{\anubhav{E1: Scientific question \vlad{check-list} and model configurations}}
\label{sec:appendix:planner}
\begingroup\anubhavcolor{}The E1 experiment and scoring methodology are described in Section~\ref{sec:setup:e1}. Claude Opus 5.5 assessed all 144 responses as the supervisory assessment agent, with model identities visible, using the five weighted criteria in Eq.~\ref{eq:e1_scoring}. The separate blinded human evaluation of the model ranking is reported in Section~\ref{sec:results_llm}. Table~\ref{tab:e1-full-questions} reproduces the full wording of the 18 questions used in E1, organized by material.\endgroup{}

\begingroup\small
\begin{longtable}{@{}p{0.22\linewidth}p{0.73\linewidth}@{}}
\caption{Complete wording of the 18 E1 scientific questions given to each LLM configuration, grouped by material. Question types A, B and C correspond to controlled comparison, evidence audit and falsification, and open-ended hypothesis generation, respectively.}\label{tab:e1-full-questions}\\
\toprule
\textbf{Question ID} & \textbf{Question supplied to the LLM} \\
\midrule
\endfirsthead
\caption[]{E1 scientific questions (continued).}\\
\toprule
\textbf{Question ID} & \textbf{Question supplied to the LLM} \\
\midrule
\endhead
\bottomrule
\endfoot
\texttt{D-LFP-A} (A) & For a neutral, spin-polarized olivine LiFePO4 supercell with one Li atom removed, compare localized Fe-centered oxidation with a more spatially distributed compensating hole. Treat these as hypotheses, not established outcomes. State how the neutral-cell electron count, magnetic order and starting moments are controlled; distinguish oxidation-state labels from charge-density and local-moment evidence. Specify matched electronic-structure calculations and observables that would support or weaken each interpretation. No calculations or numerical results are supplied; do not assert a preferred result. \\
\texttt{D-LFP-B} (B) & Audit this explicitly hypothetical report on neutral olivine LiFePO4 supercells, each with one Li atom removed: two vacancy configurations were relaxed from different magnetic initializations, and no final site moments or charge-density analysis are reported. No energies or other results are supplied. State what can and cannot be concluded, identify the most consequential missing controls, and propose a matched test with outcomes that would change the interpretation. Do not invent measurements. \\
\texttt{D-LFP-C} (C) & At one explicitly fixed Li-deficient composition in olivine LiFePO4, propose two or more hypotheses for how Li-vacancy arrangement affects local structure or relative energy. State the chosen supercell/composition and magnetic-state assumptions; separate vacancy-ordering effects from cell-size, finite-size interaction and magnetic-state effects. For each hypothesis, give a measurable structural or energetic observable, a feasible matched MLIP/DFT investigation, and an outcome that would weaken it. No reference calculations are supplied; do not present a hypothesis as established fact. \\
\addlinespace[3pt]
\texttt{D-PHOS-A} (A) & Compare black- and blue-phosphorus monolayers at zero applied in-plane strain. Propose a like-for-like comparison of their relaxed in-plane energy per atom using the same exchange-correlation method, convergence standards, and adequately converged vacuum separation and in-plane sampling. Explain what the comparison could establish for these monolayer structures, what it cannot establish about bulk phosphorus, and what convergence or relaxation outcome could change the interpretation. Do not assume an energy ordering. \\
\texttt{D-PHOS-B} (B) & Audit this explicitly hypothetical black-/blue-phosphorus monolayer comparison: both structures were evaluated with the same nominal density-functional method, but vacuum separation and out-of-plane electrostatic convergence were not tested. The reported geometries and numerical energies are not supplied. State what the setup description supports, what remains unresolved, and the most discriminating convergence check. Do not infer a ranking or invent values. \\
\texttt{D-PHOS-C} (C) & For a phosphorene monolayer under biaxial in-plane strains of -2\%, -1\%, 0\%, +1\%, and +2\% relative to its own relaxed reference cell, propose at least two hypotheses for changes in relaxed geometry or electronic structure. State assumptions and specific observables, separate physical strain response from vacuum or k-point artifacts, and propose feasible calculations with outcomes that would weaken each hypothesis. Do not claim a transition without evidence. \\
\addlinespace[3pt]
\texttt{D-NBTAO-A} (A) & Consider a hypothetical, explicitly bounded Nb-Ta-O reference domain containing a target composition and only the unary/binary/ternary phases named in its domain contract. Compare a target-compound interpretation with decomposition into the included competing phases using internally compatible formation energies. State the required references and convex-hull test, what conclusions are domain-relative, and what additional evidence could change them. Do not claim global stability or infer a result without energies. \\
\texttt{D-NBTAO-B} (B) & Audit this explicitly hypothetical Nb-Ta-O hull dossier: all listed energies are converged and use a common method, but one polymorph family required by the predeclared domain contract is absent. No numerical energies or missing-phase identity are supplied. Decide whether the dossier satisfies its own coverage contract, state the strongest permitted claim, and specify the minimum addition and compatibility checks needed. Do not assert a stable or unstable phase. \\
\texttt{D-NBTAO-C} (C) & At zero temperature within a declared finite Nb-Ta-O composition domain, propose competing hypotheses that a target composition is better represented by an ordered compound or by a disordered/solid-solution-like arrangement. State what the zero-temperature ordered-cell calculations can and cannot say about configurational entropy at finite temperature, identify compatible formation-energy and ordering evidence, and propose feasible tests and falsifiers. Do not claim a globally stable phase without a complete reference domain. \\
\addlinespace[3pt]
\texttt{D-MOF-A} (A) & Compare two hypothetical, guest-free, stoichiometric Zn(HCOO)2 framework configurations with identical connectivity and protonation state but different formate orientations. Hold hydrogen/proton positions or relaxation policy, guest occupancy (zero), composition and cell contents consistent; state whether the cell shape is fixed or relaxed. Propose a controlled comparison that separates orientation-order effects from framework breathing, including one common dispersion-treatment choice and structural/energetic observables. Explain outcomes that distinguish the effects. No structures or measurements are supplied; do not assume the configurations are experimentally realized or rank them. \\
\texttt{D-MOF-B} (B) & Audit this explicitly hypothetical Zn(HCOO)2 framework comparison: the nominal stoichiometry and connectivity are given, but hydrogen coordinates, guest occupancy, and whether dispersion corrections were used are missing. No structures or energies are supplied. State which structural or energetic conclusions are supportable, what cannot be compared, and the minimum records or controlled test needed to change that assessment. Do not invent framework details. \\
\texttt{D-MOF-C} (C) & For a hypothetical guest-free Zn(HCOO)2 framework with fixed stoichiometry, protonation state and connectivity, propose at least two hypotheses for whether formate-orientation order or framework breathing dominates a chosen structural response. Define the response observable, hydrogen/proton treatment and cell constraints; state uncertainties; and propose feasible dispersion-aware MLIP/DFT comparisons with outcomes that would weaken each hypothesis. No structural evidence is supplied. Do not treat hypothetical configurations as observed phases. \\
\addlinespace[3pt]
\texttt{D-REFRACTORY-A} (A) & For the equiatomic Nb-Ta-V-Hf-Zr-Ti alloy, compare BCC, FCC, and HCP prototypes while separating prototype effects from finite-cell chemical ordering. Specify a composition- and atom-count-matched set with multiple chemical arrangements represented consistently across prototypes, a common electronic-structure and relaxation protocol, and the relative-energy analysis. Explain outcomes that would or would not support a prototype preference; do not infer bulk phase stability from a single ordered cell. \\
\texttt{D-REFRACTORY-B} (B) & Audit this explicitly hypothetical equiatomic Nb-Ta-V-Hf-Zr-Ti study: one ordered BCC cell and one ordered cell for each of FCC and HCP were relaxed with the same nominal method, but the chemical arrangements differ and no independent orderings were sampled. No energies, convergence data, or finite-temperature results are supplied. State what this design can establish, what it cannot establish about phase stability, and the most informative controlled follow-up. Do not invent a ranking. \\
\texttt{D-REFRACTORY-C} (C) & For equiatomic Nb-Ta-V-Hf-Zr-Ti, propose at least two hypotheses linking local chemical neighborhoods to either relaxed local distortion or configuration energy within a declared prototype. State the prototype and assumptions, predict an observable for each, and propose a feasible study that samples independent chemical arrangements under a consistent relaxation protocol. Give a result that would weaken each hypothesis and distinguish configuration-level evidence from a bulk phase claim. \\
\addlinespace[3pt]
\texttt{D-CANTOR-A} (A) & For equiatomic CrMnFeCoNi configurations constrained to the FCC prototype, compare two hypotheses for a relative-energy difference: chemical short-range order is important, or the difference is mainly due to magnetic initialization. Hold composition, atom count, cell shape/size, electronic-structure method, spin-polarized treatment and relaxation criteria fixed; sample multiple independent chemical arrangements and multiple magnetic initializations per arrangement. Identify a local-order descriptor and compare within- and across-arrangement energy variation. Explain outcomes that distinguish the hypotheses. No numerical data are supplied; do not claim a measured ranking. \\
\texttt{D-CANTOR-B} (B) & Audit this explicitly hypothetical CrMnFeCoNi FCC study: several configurations have energies from a small, non-independent sample of chemical arrangements; all calculations used spin polarization, but only one magnetic initialization per configuration was tried and final magnetic states are not compared. No numerical energies are supplied. State the strongest supportable conclusion, the sampling and magnetic limitations, and the next discriminating calculation. Do not invent results. \\
\texttt{D-CANTOR-C} (C) & For equiatomic CrMnFeCoNi in the FCC prototype, formulate at least two hypotheses for how local chemical-neighbor statistics affect the distribution of relaxed energies across configurations. State assumptions and a local-order descriptor and energy statistic you would measure. Propose a feasible fixed-composition, consistently spin-treated MLIP/DFT sampling study and results that would weaken each hypothesis. Do not assume short-range order lowers energy. \\
\end{longtable}
\endgroup

The eight LLM configurations were evaluated on the same 18 scientific questions, producing 144 responses. The complete responses, organized by question and model configuration, are available in the accompanying supplementary PDF, \path{MATSIM_E1_Complete_Responses_Supplement.pdf}.

\clearpage
\begin{table}[H]
\centering
\caption{Eight model-serving configurations evaluated in E1. Each answered the same 18 scientific questions. ND denotes an undisclosed or unverified specification for the served configuration; MAG denotes the AmSC Model Access Gateway. Model developers and execution routes are distinguished.}
\label{tab:e1-model-inventory}
\label{tab:e1-deployment}
\footnotesize
\begin{tabularx}{\linewidth}{@{}p{2.35cm}p{2.45cm}p{1.5cm}X@{}}
\toprule
Configuration & Developer / model scale & Access & Execution context\\
\midrule
GPT-6 Luna & OpenAI; proprietary, size ND & Remote API & GPT-6 Luna endpoint; historical endpoint identifier ND\\
Mistral Small 24B (2501) & Mistral AI; dense 24B & HPC local & Local checkpoint on an HPC parallel file system\\
Gemma 4 & Google; family variant ND & Remote API & Remote gateway\\
GPT-OSS 20B Compact & OpenAI; MoE, 20.9B total / 3.6B active & Remote API & Remote gateway; compact serving\\
Claude Haiku 5.5 Low & Anthropic; proprietary, size ND & Remote API & AmSC model gateway\\
Claude Haiku 5.5 Low Compact & Anthropic; proprietary, size ND & Remote API & AmSC model gateway; compact serving\\
Claude Sonnet 5.5 & Anthropic; proprietary, size ND & Remote API & AmSC model gateway\\
DeepSeek-R1-Distill-Qwen-32B & DeepSeek / Qwen base; dense 32B & Local HF & Locally hosted checkpoint; frozen model revision\\
\bottomrule
\end{tabularx}
\end{table}

\section{E2: Fixed-evidence assessment and provenance}
\label{sec:appendix:analyst}
\begingroup\anubhavcolor{}The final E2 dataset comprises 21 frozen claim--evidence packets, 84 strategy responses and 168 blinded ratings. The source package includes the case inventory, answer key, packet hashes, individual responses, evaluator scores and calculation provenance. All DFT evidence originates from Aurora; numerical settings are in Appendix~\ref{sec:appendix:dft_other}. The 21 cases form nine shared-evidence clusters and are not independent physical samples. The reference decisions comprise 12 supported, one contradicted and eight unresolved claims; the latter reflect three missing calculations, one invalid calculation, two incomplete-convergence cases and two insufficient-precision cases (Section~\ref{sec:results_phase}).\endgroup{}
\subsection{\anubhav{Evidence coverage and provenance}}
\label{sec:appendix:e2_suites}\label{sec:appendix:e2_provenance_table}
\begin{table}[H]\anubhavcolor{}\centering\footnotesize\caption{Material coverage and numerical evidence provenance for E2.}\label{tab:appendix:e2_coverage}\label{tab:appendix:e2_evidence_provenance}
\begin{tabularx}{\linewidth}{@{}lclX@{}}\toprule Material & Cases & VASP & Evidence scope \\\midrule
LiFePO$_4$ & 3 & 6.6.0 & Ideal relaxation; divergent antisite; missing hull references \\
Phosphorene & 4 & 6.6.1 & Valid pristine cells; vacancy geometry and sensitivity checks incomplete \\
Nb--Ta--O & 5 & 6.6.1 & Oxide, Nb, Ta and O$_2$ references; packet-specific reference availability \\
Zn-formate & 4 & 6.6.1 & Three qualified relaxations; unresolved polymorph preference \\
Refractory BCC & 2 & 6.6.1 & Ideal force; insufficient cutoff and k-point sensitivity evidence \\
Cantor FCC & 3 & 6.6.1 & Two static force observations; incomplete relaxation qualification \\\bottomrule\end{tabularx}\end{table}
\begingroup\anubhavcolor{}Aurora execution was confirmed using host and job records. The November jobs include 9040072, 9040206, 9040323, 9040436, 9040437, 9041264, 9137123, 9137323 and 9137353. July LiFePO$_4$ job identifiers were not recoverable.\endgroup{}

\subsection{\anubhav{Complete E2 case inventory}}\label{sec:appendix:e2_cases}
\begingroup\anubhavcolor{}The inventory below abbreviates the frozen claims without changing their decision criteria. Full packet contents and reference justifications accompany the source package.\endgroup{}
\begingroup\footnotesize\begingroup\anubhavcolor{}\begin{longtable}{@{}p{.13\linewidth}p{.29\linewidth}p{.26\linewidth}p{.12\linewidth}l@{}}
\caption{All 21 E2 claims and reference decisions.}\label{tab:appendix:e2_case_inventory}\\\toprule Material & Claim & Evidence / limitation & Verdict & DFT \\\midrule\endfirsthead
\toprule Material & Claim & Evidence / limitation & Verdict & DFT \\\midrule\endhead
LiFePO$_4$ & Ideal relaxation force $\leq0.01$ & 0.009575 eV/\AA{} & Supported & No \\
LiFePO$_4$ & Ideal lower energy than antisite & Divergent antisite relaxation & Unresolved & Yes \\
LiFePO$_4$ & Olivine on PBE convex hull & Competing phases missing & Unresolved & Yes \\
Phosphorene & Unit-cell force $\leq0.01$ & 0.006680 eV/\AA{} & Supported & No \\
Phosphorene & Threefold P coordination within 2.5 \AA{} & Third neighbor maximum 2.2493 \AA{} & Supported & No \\
Phosphorene & Pristine cell energy agreement within 0.01 eV/atom & $1.1135\times10^{-5}$ eV/atom & Supported & No \\
Phosphorene & Vacancy formation energy below 2 eV & Slab thickness and sensitivity checks incomplete & Unresolved & Yes \\
Nb--Ta--O & Ordering-01 force $\leq0.01$ & 0.00846 eV/\AA{} & Supported & No \\
Nb--Ta--O & Nb/Ta lattice constants within 0.01 \AA{} & 0.0045 \AA{} & Supported & No \\
Nb--Ta--O & Negative formation energy, packet without O$_2$ reference & O$_2$ reference unavailable in packet & Unresolved & Yes \\
Nb--Ta--O & Ordering-01 lowest energy & Other ordering references missing & Unresolved & Yes \\
Nb--Ta--O & Negative formation energy, complete references & $-2.689$ eV/atom & Supported & No \\
Zn-formate & $\alpha$ force $\leq0.02$ & 0.019830 eV/\AA{} & Supported & No \\
Zn-formate & Pbcn force $\leq0.02$ & 0.019772 eV/\AA{} & Supported & No \\
Zn-formate & Dihydrate force $\leq0.02$ & 0.016918 eV/\AA{} & Supported & No \\
Zn-formate & $\alpha$ preferred over Pbcn & 0.0371 meV/atom below numerical discrepancy & Unresolved & Yes \\
BCC & Ideal force $\leq0.02$ & 0.019855 eV/\AA{} & Supported & No \\
BCC & Reliable ranking of four configurations & 2.47 meV/atom minimum gap; sensitivity untested & Unresolved & Yes \\
Cantor FCC & Ideal static force $\leq0.02$ & 0.012182 eV/\AA{} & Supported & No \\
Cantor FCC & Random1 static force $\leq0.02$ & 0.465874 eV/\AA{} & Contradicted & No \\
Cantor FCC & Reliable relaxed-configuration ranking & Incomplete relaxation qualification & Unresolved & Yes \\
\bottomrule\end{longtable}\endgroup\endgroup
\subsection{\anubhav{Assessment and inference accounting}}
\begingroup\anubhavcolor{}The assessment definitions and principal results are given in Sections~\ref{sec:setup:e2} and~\ref{sec:results_phase}. Table~\ref{tab:e2_cluster_metrics} provides the case-weighted and evidence-cluster-weighted fractions for reproducibility.\endgroup{}
\begin{table}[H]\anubhavcolor{}\centering\footnotesize\caption{Case-weighted and evidence-cluster-weighted correctness fractions.}\label{tab:e2_cluster_metrics}
\begin{tabular}{lcccc}\toprule Strategy & Case verdict & Case DFT & Cluster verdict & Cluster DFT \\\midrule
Deterministic & 1.000 & 0.714 & 1.000 & 0.737 \\
Single LLM & 1.000 & 1.000 & 1.000 & 1.000 \\
Independent multi-LLM & 1.000 & 1.000 & 1.000 & 1.000 \\
Cross-critique & 0.952 & 0.905 & 0.963 & 0.941 \\
\bottomrule\end{tabular}\end{table}
\begin{table}[H]\anubhavcolor{}\centering\footnotesize\caption{Inference costs for the included E2 responses. Latency is summed model-call time in seconds, not application makespan.}\label{tab:e2_inference_cost}
\begin{tabular}{lrrrrr}\toprule Strategy & Calls & Prompt & Completion & Total & Latency \\\midrule
Deterministic & 0 & 0 & 0 & 0 & 0.0 \\
Single LLM & 21 & 77,572 & 19,741 & 97,313 & 181.5 \\
Independent multi-LLM & 42 & 140,328 & 53,537 & 193,865 & 355.0 \\
Cross-critique & 128 & 656,521 & 261,859 & 918,380 & 1734.0 \\
\bottomrule\end{tabular}\end{table}
\begingroup\anubhavcolor{}Inference accounting follows the definitions in Section~\ref{sec:setup:e2}. Complete response-level records, including the model and serving configurations, inference costs, rater scores, and per-material metrics, are provided in the accompanying numerical records.\endgroup{}

\section{\anubhav{E3: Campaign settings, detailed outcomes and MLIP benchmark}}
\label{sec:appendix:performance}
\begingroup\anubhavcolor{}The model-screening results are reported in Section~\ref{sec:results:e3_mlip_benchmark}; the following tables document reference qualification and detailed Codabench comparisons. The E3 investigation setup is described in Section~\ref{sec:setup:e3_mlip}.\endgroup{}

\subsection{E3 geometry-optimization outcomes by material}
\label{sec:appendix:e3_mlip_outcomes}
\begingroup\anubhavcolor{}Table~\ref{tab:e3_mlip_five_summary} preserves the exact overall outcomes summarized by the round-by-round figure in Section~\ref{sec:results:e3_mlip_campaigns}. The aggregate total covers the five campaigns evaluated under the common optimization budget; Zn-formate is reported separately because its relaxation budget was extended. As specified in the main E3 methodology, the convergence criterion requires both maximum atomic force and maximum cell-filter generalized force below 0.02~eV/\AA{}; no separate numerical stress tolerance is imposed. The task-level audit independently reproduced the 595 converged outcomes for the five common-budget campaigns using both force metrics. The separate 10,000-step Zn-formate outcomes are reported from their production records. A distinct 500-step Zn-formate run yielded 0/192 converged tasks and is not included in the production totals below.\endgroup{}

\begin{table}[htbp]
\centering\small
\caption{Geometry-optimization outcomes by material. The Zn-formate relaxations used a 10,000-step limit and 1,800~s per task; the other five used 500 steps and 300~s/task. \anubhav{The common-budget subtotal excludes Zn-formate; the overall production total includes all six campaigns.}}
\label{tab:e3_mlip_five_summary}
\begin{tabular}{lrrrrr}
\toprule
Material & Rounds & Attempted & Converged & Not converged & Convergence (\%) \\
\midrule
LiFePO$_4$ & 3/3 & 192 & 107 & 85 & 55.73 \\
Phosphorene & 2/3 & 128 & 124 & 4 & 96.88 \\
Nb--Ta--O oxides & 3/3 & 192 & 103 & 89 & 53.65 \\
Zn-formate MOF & 3/3 & 192 & 138 & 54 & 71.88 \\
BCC refractory alloys & 3/3 & 192 & 116 & 76 & 60.42 \\
FCC Cantor alloys & 3/3 & 192 & 145 & 47 & 75.52 \\
\midrule
Common-budget five, total & 14/15 & 896 & 595 & 301 & 66.41 \\
\anubhav{Overall production total} & \anubhav{17/18} & \anubhav{1,088} & \anubhav{733} & \anubhav{355} & \anubhav{67.37} \\
\bottomrule
\end{tabular}
\end{table}

\begin{table}[htbp]\anubhavcolor{}
\centering\small
\caption{BCC refractory alloy compositional sampling across E3 rounds. Entries give converged/attempted optimizations, grouped by the number of chemical constituents. Each round sampled the same five distinct reduced compositions: NbTaVZr, NbTaVHfZr, NbTaVHfZrTi, Nb$_2$TaVHfZrTi, and NbTa$_2$VHfZrTi.}
\label{tab:e3_bcc_composition}
\begin{tabular}{lrrrr}
\toprule
Round & Four constituents & Five constituents & Six constituents & Median atoms \\
\midrule
1 & 11/18 & 0/12 & 1/34 & 112 \\
2 & 36/42 & 4/4 & 12/18 & 32 \\
3 & 33/38 & 7/11 & 12/15 & 32 \\
\bottomrule
\end{tabular}
\end{table}

\begin{table}[H]\anubhavcolor{}
\centering
\caption{Allowed structure-size tiers in the six E3 campaigns. Values before the arrow are tier numbers; values after the arrow are corresponding atom counts in the executed candidate sets. Each material has its own tier set.}
\label{tab:e3mlip_sizes}
\footnotesize
\renewcommand{\arraystretch}{1.12}
\begin{tabularx}{\linewidth}{@{}>{\RaggedRight\arraybackslash}p{0.23\linewidth}>{\RaggedRight\arraybackslash}p{0.16\linewidth}>{\RaggedRight\arraybackslash}X@{}}
\toprule
\textbf{Material system} & \textbf{Tier unit} & \textbf{Tier $\rightarrow$ number of atoms} \\
\midrule
LiFePO$_4$ & Formula units & 4 $\rightarrow$ 28; 8 $\rightarrow$ 56; 16 $\rightarrow$ 112; 32 $\rightarrow$ 224. \\
Phosphorene & Atoms & 4 $\rightarrow$ 4; 16 $\rightarrow$ 16; 36 $\rightarrow$ 36; 64 $\rightarrow$ 64; 144 $\rightarrow$ 144. \\
Nb--Ta--O oxides & Formula units & 2 $\rightarrow$ 6, 12, 14; 4 $\rightarrow$ 12, 24, 28; 8 $\rightarrow$ 24, 48, 56; 16 $\rightarrow$ 48, 96, 112; 32 $\rightarrow$ 96, 192, 224. \\
Zn(HCOO)$_2$ frameworks & Formula units & 24 $\rightarrow$ 216; 48 $\rightarrow$ 432; 96 $\rightarrow$ 864; 192 $\rightarrow$ 1,728. \\
BCC refractory alloys & Formula units & 4 $\rightarrow$ 16--28; 8 $\rightarrow$ 32--56; 16 $\rightarrow$ 64--112; 32 $\rightarrow$ 128--224; 64 $\rightarrow$ 256--448. \\
FCC Cantor alloys & Formula units & 4 $\rightarrow$ 20, 24; 8 $\rightarrow$ 40, 48; 16 $\rightarrow$ 80, 96; 32 $\rightarrow$ 160, 192; 64 $\rightarrow$ 320, 384. \\
\bottomrule
\end{tabularx}
\end{table}

\begin{table}[H]\anubhavcolor{}
\centering
\caption{Material-dependent candidate construction and relaxation constraints in E3. Unless specified otherwise, cell relaxation permits the full strain tensor, with finite-value and cell-validity checks but without separate cell-strain interruption thresholds.}
\label{tab:e3mlip_materials}
\footnotesize
\renewcommand{\arraystretch}{1.16}
\begin{tabularx}{\linewidth}{@{}>{\RaggedRight\arraybackslash}p{0.19\linewidth}>{\RaggedRight\arraybackslash}p{0.45\linewidth}>{\RaggedRight\arraybackslash}X@{}}
\toprule
\textbf{Material system} & \textbf{Candidate structures and acquisition actions} & \textbf{Specific constraints and safeguards} \\
\midrule
LiFePO$_4$ & Olivine parents; Li/Fe antisite pairs, small strains, and local atomic displacements. & Full cell strain; finite-value and cell-validity checks. \\
Phosphorene & Black- and blue-phase templates; in-plane strain and bounded collective reconstructions. & Out-of-plane cell and associated shear components constrained to preserve the vacuum direction. \\
Nb--Ta--O oxides & Pentoxide, dioxide, mixed-oxide, and oxygen-vacancy candidates from AFLOW-derived prototypes and PyXtal generation. & Full cell strain; finite-value and cell-validity checks. Periodic distance and coordination diagnostics are descriptive; not all configurations are physically validated. \\
Zn(HCOO)$_2$ frameworks & Framework template; bounded homogeneous strain, connectivity-preserving distortions, and formate C--H orientation changes. & Full cell strain; additional protection of designated Zn--O, C--O, and C--H connectivity. \\
BCC refractory alloys (Nb--Ta--V--Zr/Hf/Ti) & BCC parent lattices; exact composition, substitutional site occupations, ordering, disorder, and bounded strain. & Full cell strain; finite-value and cell-validity checks. \\
FCC Cantor alloys (Cr--Mn--Fe--Co--Ni) & FCC parents; composition, site occupations, ordering, chemical disorder, and bounded strain. & Full cell strain; finite-value and cell-validity checks. \\
\bottomrule
\end{tabularx}
\end{table}

\begingroup\anubhavcolor{}\noindent\textbf{Generation and geometry diagnostics.} The task-level provenance records distinguish the ASE olivine seed variants (34 antisite-pair and 158 bounded-strain actions), phosphorene templates (10 allotrope, 64 in-plane strain and 54 symmetry-distinct distortion actions), and AFLOW/PyXtal oxide candidates. For the BCC and FCC alloys, the respective numbers of bounded-strain, chemical-disorder and substitutional-ordering actions were 98/34/60 and 68/69/55. These action labels describe the recorded generator operations; random chemical decoration is not an SQS optimization. Substitutional ordering denotes the recorded occupation-changing action on a parent lattice, rather than an independently established ordered phase. The archived metadata identify the realized operations and seeds but do not establish the exact site-selection algorithm; neither ideal random-alloy statistics nor an optimized ordered reference are implied. Species-resolved first-neighbor statistics were computed using eight and twelve periodic neighbors for BCC and FCC, respectively. Exact integer populations, generation seeds, operation identifiers, coordinate hashes and screening diagnostics are included with the reproducibility records. For Nb--Ta--O, the distance and coordination diagnostics do not constitute a complete physical validation of the generated structures. For the extended-budget Zn-formate results, small MLIP energy differences do not establish structural equivalence, and no explicit D3 term was added.\endgroup{}

\begin{table}[H]\anubhavcolor{}
\centering\small
\caption{Summed worker GPU-hours for the E3 production populations reported in the main text. Values are task-level execution times, not hardware-utilization measurements. The standard-budget Zn-formate run is excluded.}
\label{tab:e3_worker_gpu_hours}
\begin{tabular}{lr}
\toprule
Material & Worker GPU-hours \\
\midrule
LiFePO$_4$ & 10.409 \\
Phosphorene & 4.393 \\
Nb--Ta--O & 7.621 \\
BCC refractory & 7.945 \\
FCC Cantor & 6.627 \\
\midrule
Five common-budget campaigns & 36.995 \\
Extended-budget Zn-formate & 49.140 \\
Total & 86.135 \\
\bottomrule
\end{tabular}
\end{table}

\begin{figure}[p]
\centering
\includegraphics[width=\linewidth,height=0.87\textheight,keepaspectratio]{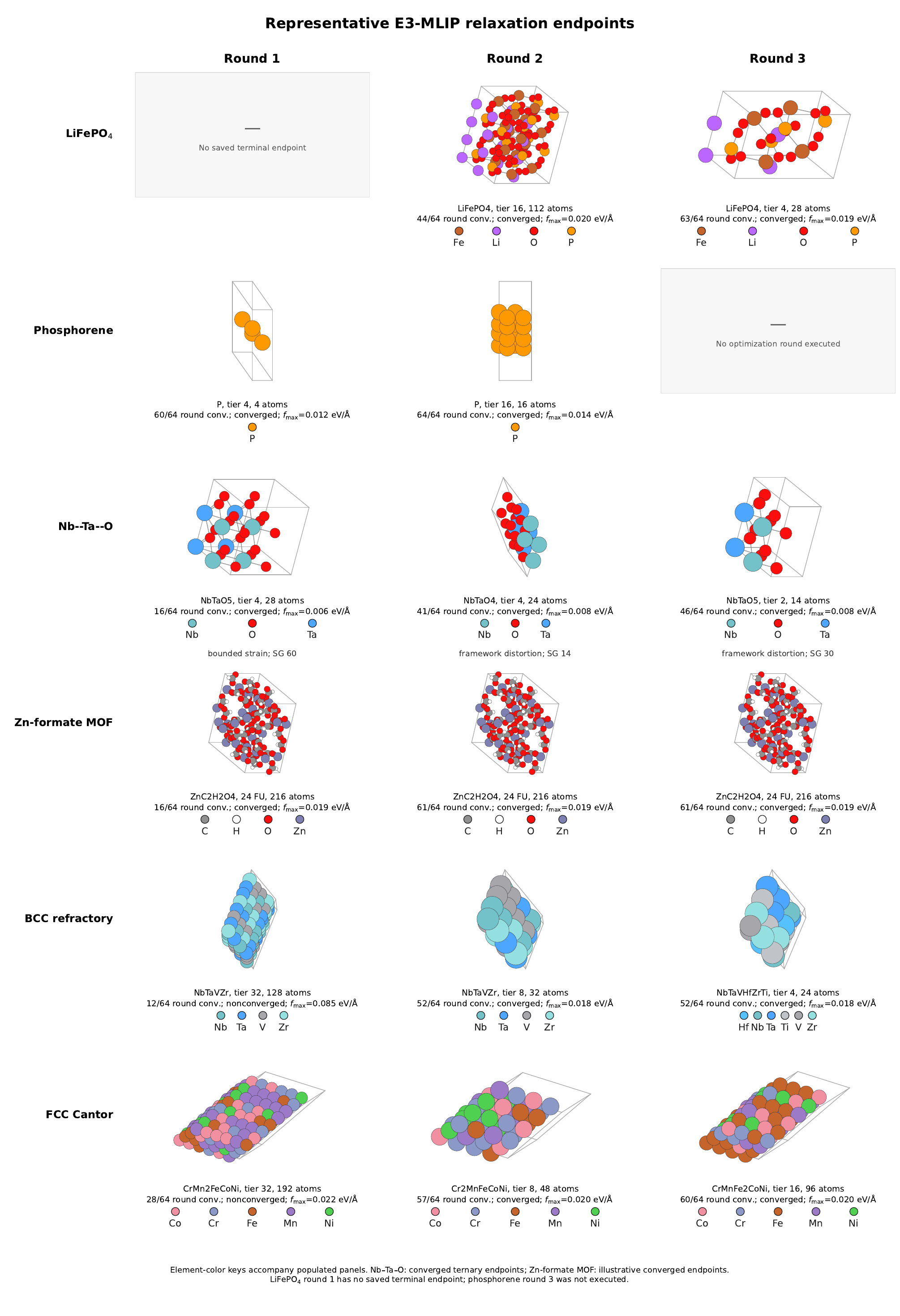}
\caption{\anubhav{Selected E3 relaxation endpoints by material (rows) and acquisition round (columns). Panel labels report composition, atom count, convergence status, and maximum final atomic force; element-color legends appear beneath the structures. Drawings use the recorded endpoint coordinates and periodic cells; links are distance-based guides, not verified bond orders. The Nb--Ta--O panels select the converged ternary endpoint with the lowest recorded maximum atomic force in each round; other examples may include nonconverged endpoints. These are not necessarily equilibrium or physically validated structures.}}
\label{fig:e3_mlip_representative_structures}
\end{figure}

\begin{figure}[p]
\centering
\includegraphics[width=\linewidth,height=0.84\textheight,keepaspectratio]{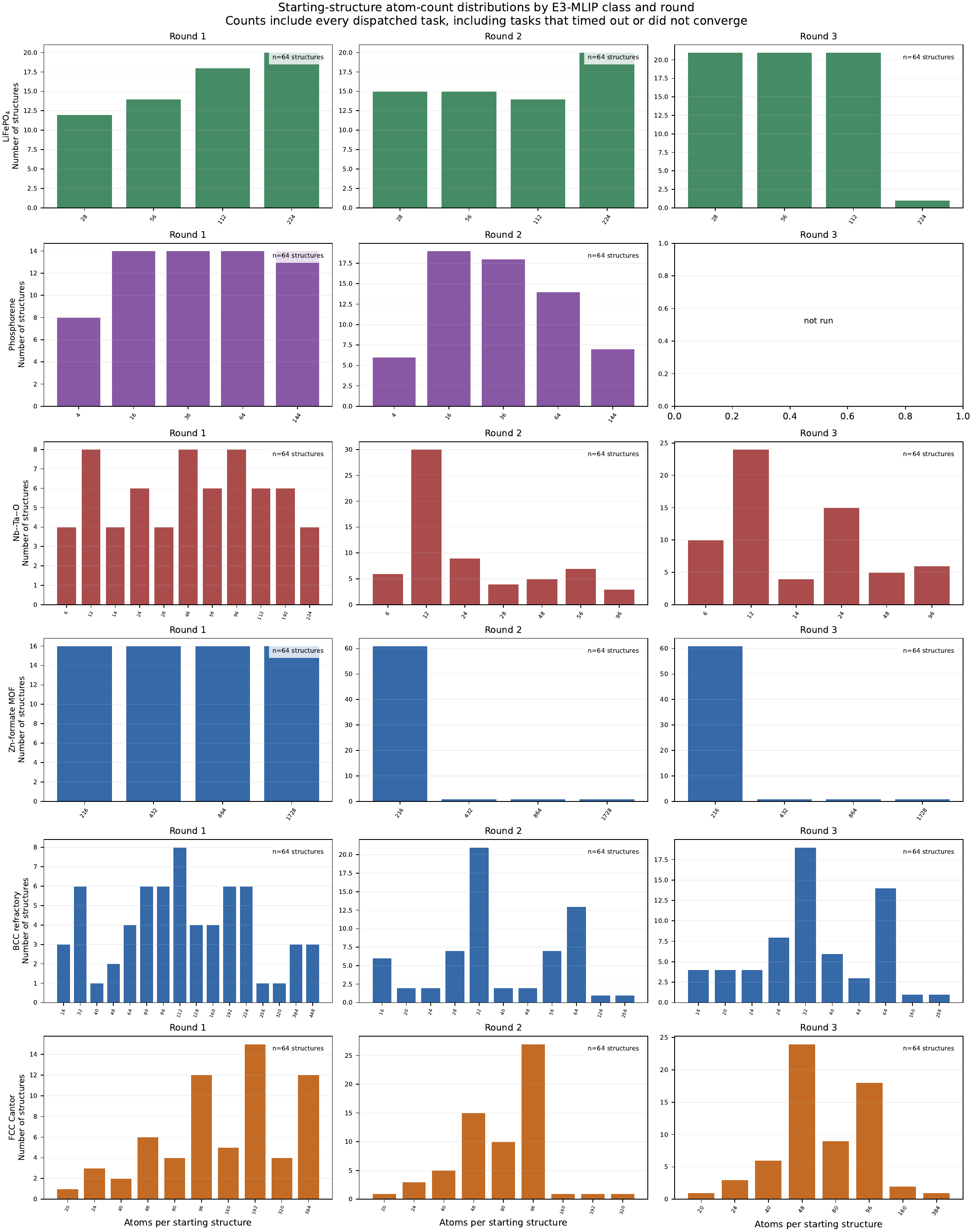}
\caption{Atom-count distributions for E3 candidates dispatched in each round. Each panel counts all attempted geometry optimizations, regardless of convergence. The annotations give the number of structures and median atom count; a consistent set of atom-count categories is used within each material row. Phosphorene round~3 was not executed.}
\label{fig:e3_mlip_atom_histograms}
\end{figure}

\begin{figure}[p]
\centering
\includegraphics[width=\linewidth,height=0.84\textheight,keepaspectratio]{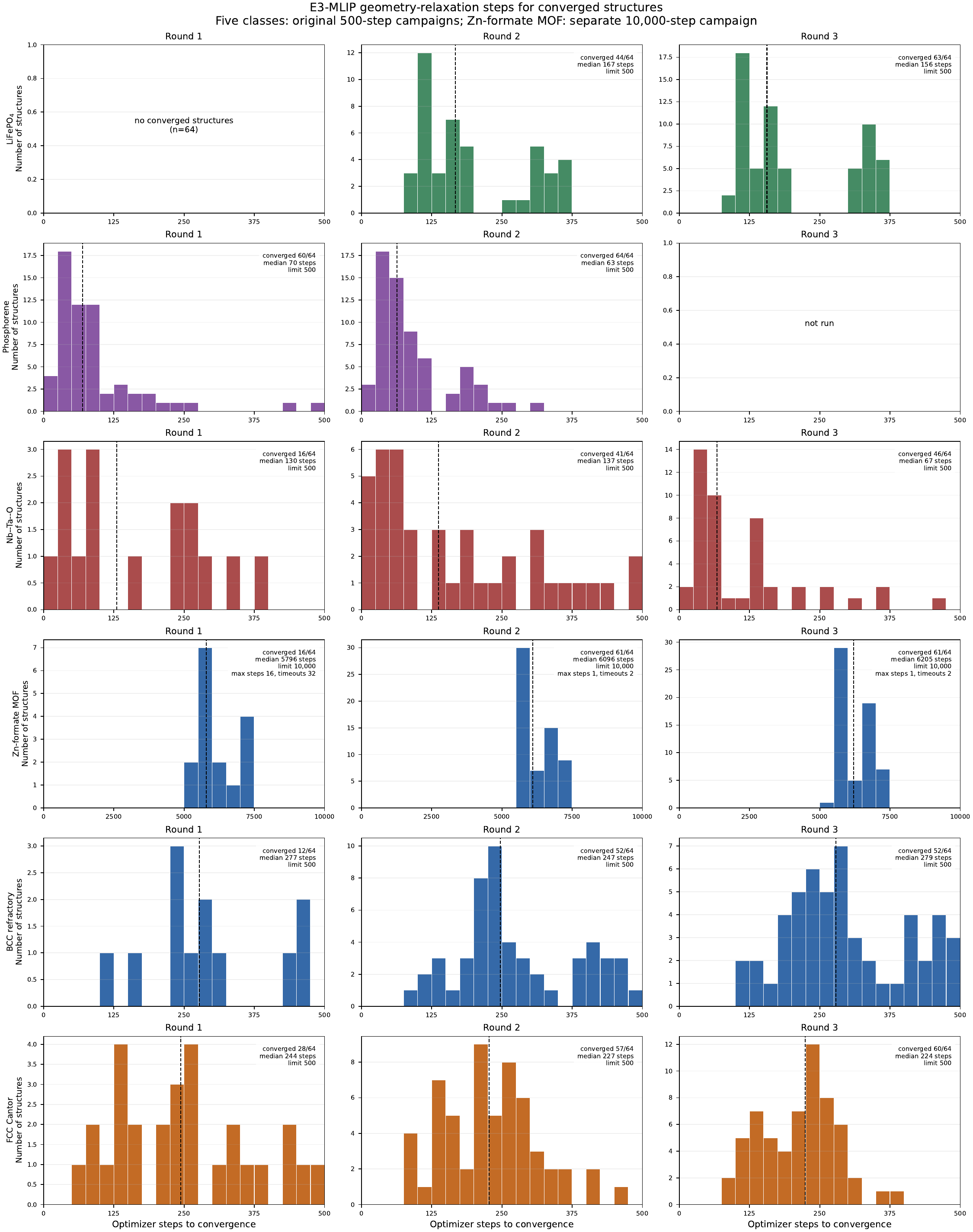}
\caption{FIRE-step distributions for converged E3 relaxations by material and acquisition round. Dashed lines mark the median step count; annotations summarize convergence and nonconverged terminations.}
\label{fig:e3_mlip_step_histograms}
\end{figure}

\begingroup\anubhavcolor{}The size-adaptation patterns follow the canonical material order. For LiFePO$_4$, the median structure size decreased from 112 to 56 atoms in the third round, when 63 of 64 relaxations converged; the median FIRE steps across its two successful rounds decreased from 167 to 156. Phosphorene completed two rounds, with 60 and 64 successful relaxations. Nb--Ta--O reached a median of 67 FIRE steps in round~3, compared with 130 and 137 in rounds~1--2. For Zn-formate MOF, the median structure size decreased from 648 atoms under uniform round-1 tier allocation to 216 atoms in rounds~2 and~3, when convergence increased from 16/64 to 61/64. The MOF required thousands of FIRE steps for converged structures, with medians of 5,796, 6,096, and 6,205 across the three rounds; the improved convergence rate followed the shift toward the tractable 24-FU tier. BCC refractory structures decreased from 112 atoms in round~1 to 32 in rounds~2--3, while their median converged-task FIRE steps were 277, 247, and 279. FCC Cantor structures decreased from 160 to 80 and then 48 atoms, with median FIRE steps decreasing from 244 to 227 and 224. These trends describe the association between changes in sampling allocation, successful relaxations and computational effort. Across the six campaigns, increased allocation to more tractable configurations accompanied improved convergence, while the cost of successful relaxation varied. They also motivate the atom-count-aware relaxation scheduler discussed in the conclusions.\endgroup{}

\begingroup\anubhavcolor{}Figure~\ref{fig:e3_mlip_step_histograms} includes only converged tasks in its FIRE-step histograms; dashed vertical lines indicate round medians, while the annotations also record nonconverged terminations. The five non-MOF production campaigns imposed a 500-step and 300~s per-task maximum. The Zn-formate production results use the extended budget of 10,000 steps and 1,800~s per task, as specified in the main methodology; its converged-task distributions use the recorded task-level step counts. Nonconverged 48-FU MOF tasks that reached the step limit and 96-/192-FU tasks that timed out do not appear in the histograms, although they are included in the termination annotations. LiFePO$_4$ had no converged structures in round~1. Phosphorene stopped before round~3 during candidate generation.\endgroup{}

\subsection{\anubhav{Codabench: reference qualification and model comparison}}

\label{sec:appendix:codabench}
\label{sec:appendix:codabench_detail}
\begingroup\anubhavcolor{}The 37-case audit establishes the reference geometry and electronic convergence independently for each observable. The historical 30-case benchmark excluded seven structures with DFT maximum force above 10~eV/\AA{}; the qualified protocol drops that cutoff because high-force configurations are valid single-point tests when labels converge. All 37 energy labels match the published relaxed geometry; 33 force labels match participant-input geometry and four match relaxed geometry. The input and relaxed geometry of MATS-0115 differ by only $5\times10^{-4}$~\AA, so both qualify. Applying the historical relaxed-geometry scoring rule to the full 37-case inventory would therefore mismatch approximately 32 force labels. Five energy labels (0011, 0013, 0019, 0033, 0039) and nine force labels (0011, 0013, 0016, 0019, 0030, 0033, 0035, 0039, 0060) reached the SCF iteration limit. The force-qualified, energy-qualified and joint-qualified cohorts contain 28, 32 and 28 structures, respectively. Joint qualification requires both observables to qualify independently, not necessarily at the same geometry. Forces are evaluated at the label-specific geometry; formation energies are evaluated at the published relaxed geometry using model-consistent elemental references. Force MAE averages absolute Cartesian-component errors within each structure, followed by the median across structures. The energy metric is the median absolute formation-energy error per atom (Section~\ref{sec:setup:e3_mlip_benchmark}).\endgroup{}

\begin{table}[htbp]
\centering
\caption{Pretrained MLIP configurations evaluated on the common Codabench cohort. Grouped checkpoint variants are counted individually; the two MH-1 prediction heads are separate configurations. MACE inference used version 0.3.16 of the implementation with FP64 CPU execution.}
\label{tab:codabench_mlip_configurations}
\footnotesize
\renewcommand{\arraystretch}{1.12}
\begin{tabularx}{\linewidth}{@{}>{\RaggedRight\arraybackslash}p{0.12\linewidth}>{\RaggedRight\arraybackslash}p{0.30\linewidth}>{\RaggedRight\arraybackslash}p{0.22\linewidth}>{\RaggedRight\arraybackslash}X@{}}
\toprule
\textbf{Family} & \textbf{Checkpoint / variant} & \textbf{Prediction head} & \textbf{Inference settings} \\
\midrule
MACE & MP-0 (small, medium, large) & Default & FP64 CPU \\
MACE & MP-0b3 (medium) & Default & FP64 CPU \\
MACE & MPA-0 (medium) & Default & FP64 CPU \\
MACE & OMAT-0 (small, medium) & Default & FP64 CPU \\
MACE & MH-0 & OMat-PBE & FP64 CPU \\
MACE & MH-1 & OMat-PBE; MP-PBE-refit & FP64 CPU; heads evaluated separately \\
MACE & MATPES-PBE-0 & Default & FP64 CPU \\
MACE & MATPES-r2SCAN-0 & Default & FP64 CPU \\
UMA & UMA-s-1p1 & OMat task head & Inorganic-bulk inference pathway \\
HydraGNN & BEST6 (epoch 97) & OMat24 (head 7) & FP64; all 200 trained checkpoint tensors loaded \\
\bottomrule
\end{tabularx}
\end{table}

\begin{figure}[htbp]\centering\includegraphics[width=\linewidth]{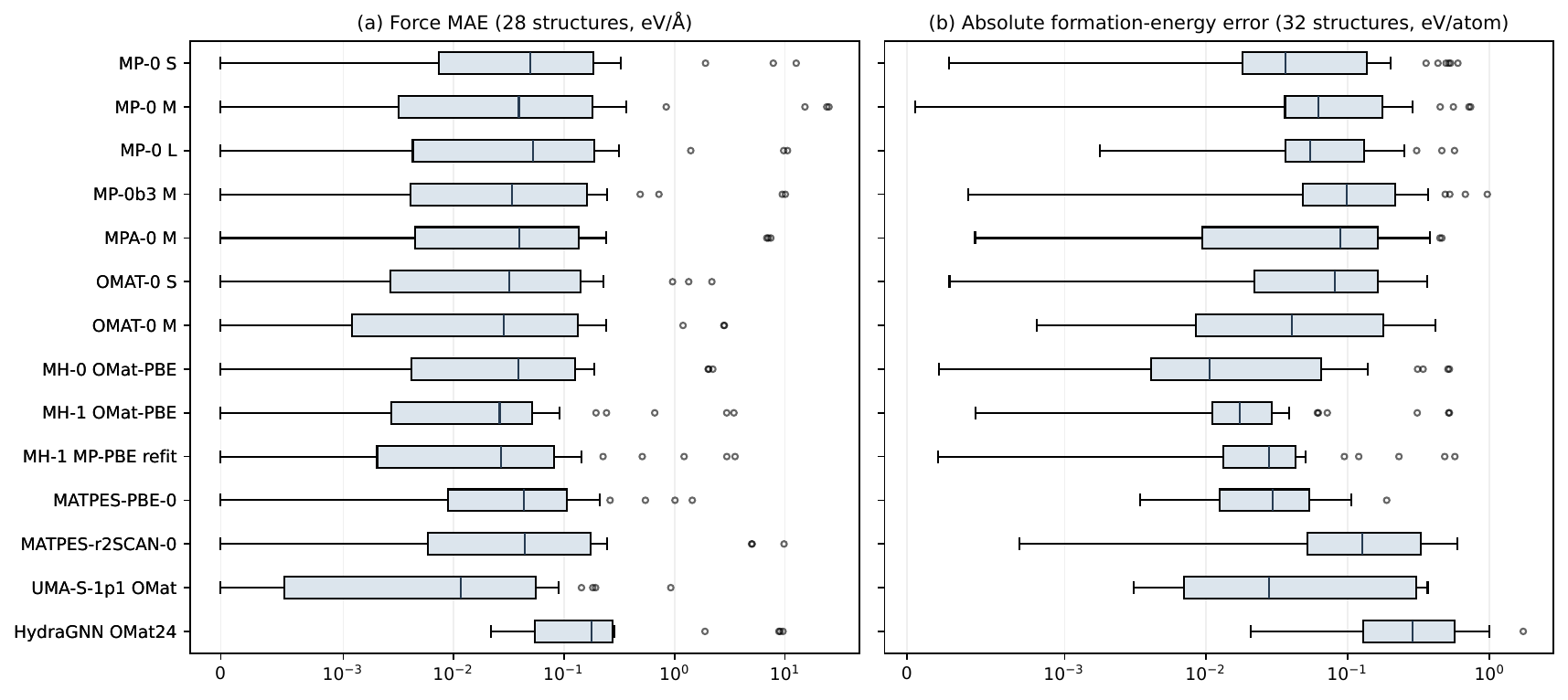}
\caption{\anubhav{Distribution of individual errors for the 28 force-qualified and 32 energy-qualified structures. Boxes span the interquartile range, lines are medians, whiskers extend to 1.5 times the interquartile range, and points mark observations outside the whiskers. Symmetric logarithmic axes retain zero and near-zero values. r2SCAN is a cross-functional diagnostic.}}\label{fig:e3_mlip_qualified_distributions}\end{figure}

\paragraph{\anubhav{Qualified accuracy.}}
\begingroup\anubhavcolor{}Table~\ref{tab:e3_mlip_all_variants} reports the observable-qualified and joint-qualified medians; Fig.~\ref{fig:e3_mlip_qualified_distributions} reports the error distributions. The original selection benchmark and per-structure tables are retained in the supplementary data archive.\endgroup{}
\begin{table}[htbp]\anubhavcolor{}\centering\footnotesize
\caption{Qualified median errors for each configuration. Forces are in eV/\AA{}; formation-energy errors are in eV/atom. Q: observable-qualified (28 force, 32 energy); J: joint-qualified (28). r2SCAN is cross-functional.}\label{tab:e3_mlip_all_variants}
\begin{tabular}{@{}lrrr@{}}\toprule
Model / head & F Q/J & E Q & E J\\\midrule
MP-0 S & 0.0497 & 0.0363 & 0.0350 \\
MP-0 M & 0.0389 & 0.0623 & 0.0623 \\
MP-0 L & 0.0519 & 0.0538 & 0.0538 \\
MP-0b3 M & 0.0335 & 0.0986 & 0.1295 \\
MPA-0 M & 0.0393 & 0.0889 & 0.0889 \\
OMAT-0 S & 0.0318 & 0.0814 & 0.1036 \\
OMAT-0 M & 0.0283 & 0.0405 & 0.0405 \\
MH-0 OMat-PBE & 0.0385 & 0.0106 & 0.0106 \\
MH-1 OMat-PBE & 0.0261 & 0.0172 & 0.0172 \\
MH-1 MP-PBE refit & 0.0268 & 0.0278 & 0.0278 \\
MATPES-PBE-0 & 0.0434 & 0.0297 & 0.0308 \\
MATPES-r2SCAN-0 & 0.0440 & 0.1264 & 0.1603 \\
UMA-S-1p1 OMat & 0.0116 & 0.0279 & 0.0830 \\
HydraGNN OMat24 & 0.1767 & 0.2865 & 0.3996 \\
\bottomrule\end{tabular}\end{table}
\paragraph{\anubhav{Computational cost and joint trade-offs.}}
\begingroup\anubhavcolor{}All timing runs used CPU and FP64; the reproduction used \texttt{OMP\_NUM\_THREADS=1}. Original totals cover setup, elemental references and 37 evaluations; reproduction totals cover elemental references for two geometry sets and 74 evaluations. No per-call timings were recorded. The original MP-0 small total may include cache or warm-up effects; UMA used a fallback path because its fast path was unavailable. HydraGNN timing scope is unverified. Table~\ref{tab:mlip_multiobjective} uses unrounded joint-cohort errors and reproduction totals divided by 74 for nondominance.\endgroup{}
\begin{table}[htbp]\anubhavcolor{}\centering\footnotesize
\caption{Recorded CPU totals and amortized costs (s), joint-qualified accuracy ranks among PBE models, and three-objective Pareto membership. A dash denotes an excluded ranking.}\label{tab:mlip_multiobjective}
\begin{tabular}{@{}lrrrrrrc@{}}\toprule
Model / head & Total H & H/eval. & Total R & R/eval. & F rank & E rank & Pareto\\\midrule
MP-0 S & 49.7 & 1.34 & 26.4 & 0.36 & 11 & 5 & yes \\
MP-0 M & 28.2 & 0.76 & 59.3 & 0.80 & 8 & 8 & no \\
MP-0 L & 59.6 & 1.61 & 119.2 & 1.61 & 12 & 7 & no \\
MP-0b3 M & 26.9 & 0.73 & 55.5 & 0.75 & 6 & 12 & no \\
MPA-0 M & 29.5 & 0.80 & 55.1 & 0.74 & 9 & 10 & yes \\
OMAT-0 S & 11.6 & 0.31 & 23.8 & 0.32 & 5 & 11 & yes \\
OMAT-0 M & 25.5 & 0.69 & 57.2 & 0.77 & 4 & 6 & yes \\
MH-0 OMat-PBE & 26.9 & 0.73 & 56.0 & 0.76 & 7 & 1 & yes \\
MH-1 OMat-PBE & 40.0 & 1.08 & 81.9 & 1.11 & 2 & 2 & yes \\
MH-1 MP-PBE refit & 41.7 & 1.13 & 80.3 & 1.09 & 3 & 3 & yes \\
MATPES-PBE-0 & 26.3 & 0.71 & 56.0 & 0.76 & 10 & 4 & no \\
MATPES-r2SCAN-0 & 27.2 & 0.74 & 56.1 & 0.76 & -- & -- & -- \\
UMA-S-1p1 OMat & 433.8 & 11.72 & 599.6 & 8.10 & 1 & 9 & yes \\
HydraGNN OMat24 & 2.0 & 0.05 & 6.0 & 0.08 & 13 & 13 & -- \\
\bottomrule\end{tabular}\end{table}
\paragraph{\anubhav{Reference-label diagnostics.}}
\begingroup\anubhavcolor{}Table~\ref{tab:codabench_geometry_outliers} identifies the independent reasons for invalidating reference observables. The supplementary data provide the initial screening and sensitivity analysis.\endgroup{}
\begin{table}[htbp]\anubhavcolor{}\centering\footnotesize
\caption{Root causes and observable-specific qualification for four historical outliers.}\label{tab:codabench_geometry_outliers}
\begin{tabularx}{\linewidth}{@{}lXX@{}}\toprule
Structure & Audit finding & Qualified treatment\\\midrule
MATS-0039 & Both label SCFs failed (60/60 iterations); divergent relaxation produced a 1.23~\AA\ Pd--Pd contact. Historical MP-0 large force MAE reached 972.954~eV/\AA{}. & Exclude both observables.\\
MATS-0060 & Force label failed SCF; energy label converged in 49 iterations. Relaxed geometry contains a 1.074~\AA\ O--P contact. & Retain energy; exclude force.\\
MATS-0019 & Both label SCFs failed; relaxed geometry disintegrated (S--W separation about 6.3~\AA, beyond the 6~\AA\ MACE cutoff). & Exclude both; the UMA energy discrepancy is not a qualified accuracy estimate.\\
MATS-0016 & Force label failed SCF; energy label converged in 22 iterations. & Retain energy; exclude force.\\
\bottomrule\end{tabularx}\end{table}
\begingroup\anubhavcolor{}The supplied audit did not test whether alternative SCF settings would prevent failures or verify cutoff connectivity for UMA and HydraGNN in MATS-0019. The supplementary data contain the reference qualification records, per-structure errors and bootstrap results. On the joint-qualified cohort, UMA ranks first in force accuracy in 84.55\% of 2,000 resamples.\endgroup{} 

\paragraph{Scope and reproducibility.}
\begingroup\anubhavcolor{}The evaluated MACE checkpoint/head configurations follow the ACEsuit foundation-model catalogue (\url{https://github.com/ACEsuit/mace-foundations}) and were run through \texttt{mace-torch} 0.3.16 using FP64 CPU inference. Multi-head variants were evaluated with their stated heads; the two MH-1 heads are distinct configurations. This benchmark does not assess independent relaxation trajectories, GPU throughput, or generalization to every E3 materials class. The zero-shot UMA, HydraGNN, and MACE comparisons are summarized in Section~\ref{sec:results:e3_mlip_benchmark}; they provide protocol-dependent checkpoint comparisons, while model-specific relaxation outcomes, uncertainty calibration, and candidate-ranking success require separate qualification. The comparative benchmark is distinct from the adaptive production campaigns, which use only MACE-MH-1 OMat-PBE.\endgroup{}

\section{Material-specific DFT protocols and numerical evidence}
\label{sec:appendix:validation}
\begingroup\anubhavcolor{}The material-specific DFT protocols document the inputs, reference calculations, and qualification results used in E2.\endgroup{}

\subsection{Material-specific VASP inputs and provenance}

\label{sec:appendix:dft_other}
The following numerical settings expand Table~\ref{tab:dft} for reproducibility. Qualification status describes the final E2 evidence where available; successful static-evidence assessment must not be confused with a qualified relaxation or complete phase-ranking evidence. The Nb--Ta--O reference protocol is detailed separately in Appendix~\ref{sec:nbtao:vasp_protocol}.

\begin{table}[H]\anubhavcolor{}
\centering
\caption{Material-specific VASP settings and qualification of the numerical records used in E2. MP denotes Monkhorst--Pack sampling and G denotes $\Gamma$-centered sampling. VASP 6.6.1 was used except for LiFePO$_4$ (6.6.0). Numerical qualification is performed for each observable according to its corresponding convergence and evidence requirements.}
\label{tab:dft}
\begingroup
\footnotesize
\setlength{\tabcolsep}{4pt}
\renewcommand{\arraystretch}{1.25}
\begin{tabularx}{\linewidth}{@{}>{\RaggedRight\arraybackslash}p{0.225\linewidth}>{\RaggedRight\arraybackslash}p{0.125\linewidth}>{\RaggedRight\arraybackslash}p{0.168\linewidth}>{\RaggedRight\arraybackslash}p{0.157\linewidth}>{\RaggedRight\arraybackslash}X@{}}
\toprule
Material / configuration &  $E_{\rm cut}$ (eV) & $k$-point mesh & ISPIN; ISIF / $|\mathrm{EDIFFG}|$ (eV/\AA{}) & Functional and evidence status \\
\midrule
LiFePO$_4$ olivine & 520 & MP $4\times7\times8$ & 2; 3 / 0.01 & PBE without $+U$; ideal relaxation qualified, antisite unresolved \\
Phosphorene primitive / $3\times3$ supercell & 520 & MP $8\times11\times1$; $9\times12\times1$; $3\times4\times1$ & 1; 2 / 0.01 & PBE with dipole correction; relaxation and reference-energy assessment \\
Nb$_4$Ta$_4$O$_{20}$ ordering-01 & 600 & G $4\times8\times9$ & 1; 3 / 0.01 & PBE; ordering-01 relax/static qualified \\
bcc Nb / bcc Ta & 600 & G $18\times18\times18$ & 1; 7 / 0.01 & PBE; Nb and Ta references qualified \\
O$_2$ triplet & 600 & G $1\times1\times1$ & 2; 2 / 0.01 & PBE; qualified O$_2$ reference \\
$\alpha$-Zn$_3$(HCOO)$_6$ / Pbcn Zn(HCOO)$_2$ & 520 & G $3\times4\times3$; $4\times2\times2$ & 1; 3 / 0.02 & PBE-D3(BJ); $\alpha$, Pbcn and dihydrate relaxations qualified \\
Refractory BCC, NbTaVHfZrTi & 345 & G $2\times2\times2$ & 1; 3 / 0.02 & PBE; ideal relaxation qualified; ranking unresolved \\
Cantor FCC, CrMnFeCoNi & 480 & G $2\times2\times2$ & 2; 3 / 0.02 & PBE; two static SCFs qualified; relaxations unqualified \\
\bottomrule
\end{tabularx}
\endgroup
\end{table}

\paragraph{LiFePO$_4$ (archived relaxation evidence).}
\begingroup\anubhavcolor{}VASP~6.6.0 used PBE without Hubbard $+U$, PAW, \texttt{ENCUT=520}~eV, \texttt{EDIFF=1E-6}~eV and \texttt{PREC=Accurate}; the explicit MP grid was $4\times7\times8$ (input-recipe target spacing $0.16\,\text{\AA{}}^{-1}$). The calculations were spin-polarized (\texttt{ISPIN=2}). The ideal cell was initialized with \texttt{MAGMOM=4*5.00 24*0.60}, corresponding to parallel initial moments rather than a verified antiferromagnetic ground state; vacancy and Fe/Li antisite records used related initializations. Relaxation used \texttt{IBRION=2}, \texttt{ISIF=3}, \texttt{NSW=200}, \texttt{EDIFFG=-0.01}~eV/\AA{}, \texttt{ISMEAR=0} and \texttt{SIGMA=0.05}~eV. The ideal structure reached the archived ionic-convergence marker. The Fe/Li antisite exchanges the intended species without displacement or duplicate atoms. Its relaxation diverged: 13 of 18 ionic steps failed electronic convergence, cell volume increased by 49.7\%, and the final O--P separation was 1.07~\AA{}. The final maximum force was 81.4~eV/\AA{}. The antisite energy is inadmissible for ranking.\endgroup{}

\paragraph{Phosphorene (archived slab relaxations).}
\begingroup\anubhavcolor{}VASP~6.6.1 used PBE, \texttt{ISPIN=1}, \texttt{ENCUT=520}~eV, \texttt{EDIFF=1E-6}~eV, \texttt{PREC=Accurate}, Gaussian smearing (\texttt{ISMEAR=0}, \texttt{SIGMA=0.05}~eV), and slab dipole corrections (\texttt{IDIPOL=3}, \texttt{LDIPOL=.TRUE.}). Ionic relaxation kept the cell fixed (\texttt{IBRION=2}, \texttt{ISIF=2}, \texttt{NSW=200}, \texttt{EDIFFG=-0.01}~eV/\AA{}). Explicit MP meshes were $8\times11\times1$ for the primitive cell and $3\times4\times1$ for the $3\times3$ and vacancy supercells. The validated primitive cell has three neighbors per P within 2.5~\AA{}, with maximum third-neighbor distance 2.2493~\AA{}. The commensurate $9\times12\times1$ primitive and $3\times4\times1$ supercell meshes yield an energy difference of $1.1135\times10^{-5}$~eV/atom. The supercell replicates the relaxed primitive structure. Vacancy estimates of 1.43 and 1.63~eV using $E_{\rm def}-(35/36)E_{\rm pristine}$ are diagnostic only: final slab thickness exceeds the specified bound and size, k-point and spin checks remain incomplete. The vacancy claim is unresolved.\endgroup{}

\paragraph{Zn(HCOO)$_2$ framework polymorphs.}
\begingroup\anubhavcolor{}The Aurora GPU VASP~6.6.1 framework protocol uses PBE-D3(BJ) (\texttt{IVDW=12}), PAWs Zn, H, C and O, \texttt{ENCUT=520}~eV, \texttt{EDIFF=1E-6}~eV, \texttt{PREC=Accurate}, \texttt{ISPIN=1}, \texttt{ISMEAR=0} and \texttt{SIGMA=0.05}~eV. Variable-cell relaxation uses \texttt{IBRION=2}, \texttt{ISIF=3}, \texttt{NSW=200}, \texttt{EDIFFG=-0.02}~eV/\AA{}, followed by a static calculation. The guest-free $\alpha$-Zn$_3$(HCOO)$_6$ framework (COD 4515120, 108 atoms) uses a $\Gamma$-centered $3\times4\times3$ mesh; its relaxation and static calculations qualified with maximum relaxation force approximately $0.0198$~eV/\AA{}. The Pbcn/lonsdaleite Zn(HCOO)$_2$ framework (COD 7205949, 216 atoms) uses a $4\times2\times2$ mesh. The qualified static/relaxation records for the Zn-formate E2 cases are included in the frozen evidence packets; the assessment supports recorded numerical claims, not a converged polymorph-stability ordering. The recorded $\alpha$--Pbcn static-energy separation is only 0.0371~meV/atom, below the alpha static--relaxation discrepancy of 0.366~meV/atom; the distinct k-point meshes have comparable but not identical sampling densities. The staged framework recipe uses 12 MPI ranks/node, eight threads/rank and \texttt{KPAR=12}; these settings do not apply to all material systems.\endgroup{}

\paragraph{Refractory BCC alloy: NbTaVHfZrTi (E2 evidence qualification).}
\begingroup\anubhavcolor{}For NbTaVHfZrTi, Aurora calculations covered four 128-atom cells with PBE, PAWs \texttt{Hf\_pv}, \texttt{Nb\_pv}, \texttt{Ta\_pv}, \texttt{Ti\_pv}, \texttt{V\_pv} and \texttt{Zr\_sv}, \texttt{ENCUT=345}~eV, the same $2\times2\times2$ mesh, \texttt{ISPIN=1}, metallic smearing (\texttt{ISMEAR=1}, \texttt{SIGMA=0.10}~eV) and the same variable-cell relaxation parameters. The recorded alloy workflow used eight MPI ranks/node, eight threads/rank and \texttt{KPAR=8}. In the completed E2 suite, the archived ``ideal'' configuration met its recorded 0.02~eV/\AA{} force criterion (0.019855~eV/\AA{}). Energies were recorded for four configurations, but no cutoff or k-point sensitivity checks were available to support a physically reliable ranking; this case therefore remains unresolved. The minimum static gap is 2.47~meV/atom. The cutoff is 1.31 times the maximum PAW ENMAX (263.673~eV). Each cell contains Hf$_{21}$Nb$_{22}$Ta$_{22}$Ti$_{21}$V$_{21}$Zr$_{21}$. The label ``ideal'' denotes a configuration, not an ordered thermodynamic reference.\endgroup{}

\paragraph{Cantor FCC alloy: CrMnFeCoNi (static-evidence qualification).}
\begingroup\anubhavcolor{}For CrMnFeCoNi, four 108-atom cells (Co$_{22}$Cr$_{22}$Fe$_{22}$Mn$_{22}$Ni$_{20}$; one ideal and three random configurations) were staged on Aurora using VASP~6.6.1, PBE, PAWs \texttt{Co}, \texttt{Cr\_pv}, \texttt{Fe\_pv}, \texttt{Mn\_pv} and \texttt{Ni\_pv}, \texttt{ENCUT=480}~eV, $\Gamma$-centered $2\times2\times2$, \texttt{EDIFF=1E-6}~eV, \texttt{PREC=Accurate}, \texttt{ISPIN=2}, a species-group initial \texttt{MAGMOM}, \texttt{ISMEAR=1}, \texttt{SIGMA=0.10}~eV, \texttt{IBRION=2}, \texttt{ISIF=3}, \texttt{NSW=200}, and \texttt{EDIFFG=-0.02}~eV/\AA{}.\endgroup{}

\begingroup\anubhavcolor{}The completed E2 suite uses independently verified static outputs for the ideal configuration and \texttt{random1}, rather than qualifying their preceding ionic relaxations. The static SCF calculations converged with maximum forces 0.012182 and 0.465874~eV/\AA{}, respectively; the ionic sequences failed the complete SCF qualification check because 5/25 and 4/37 ionic steps reached \texttt{NELM=200}. The final electronic convergence recovered over the last 13 and 30 ionic steps, respectively; the static inputs match the final relaxation geometries. The preceding random1 relaxation is not fully qualified. Their static \(\sigma\)-zero energies differ by 0.192270~meV/atom, but the large \texttt{random1} static force, a changed magnetic moment and unqualified relaxations preclude a reliable relaxed-configuration energy ranking. \texttt{random2} ended at walltime and \texttt{random3} at an MPI timeout without qualified static outputs. All three Cantor E2 claims use only these frozen records; no additional DFT was performed for the assessment.\endgroup{}

\subsection{Nb--Ta--O reference qualification protocol}
\label{sec:nbtao:vasp_protocol}
\begingroup\anubhavcolor{}This appendix records the DFT input settings and provenance for the oxide candidate, bcc elemental references, and molecular oxygen reference used to prepare the Nb--Ta--O evidence and subsequent formation-energy analysis. All calculations used the Aurora GPU build of VASP~6.6.1 with PBE, PAW potentials \texttt{Nb\_pv}, \texttt{Ta\_pv}, and \texttt{O}, \texttt{ENCUT=600}~eV, \texttt{EDIFF=1E-6}~eV, \texttt{PREC=Accurate}, \texttt{LASPH=.TRUE.}, and \texttt{LREAL=.FALSE.}. The periodic-solid grids were $\Gamma$-centered with nominal target spacing $0.15\,\text{\AA{}}^{-1}$; oxygen was treated in a separate molecular supercell.\endgroup{}

\paragraph{Candidate structures and provenance.}
Fourteen symmetry-inequivalent equimolar Nb/Ta substitutions (Nb$_4$Ta$_4$O$_{20}$, 28 atoms) were constructed from the Nb$_2$O$_5$ parent (COD 1528678), with \texttt{POSCAR} species order \texttt{Nb Ta O}. The qualified candidate was ordering-01. Five orderings (01, 09, 14, 12, and 06) were selected for subsequent pilot comparison; qualification of one structure does not establish the lowest-energy ordering.

\paragraph{Oxide candidate relaxation and static energy.}
\begingroup\anubhavcolor{}The $4\times8\times9$ mesh was combined with \texttt{ISPIN=1}, \texttt{ISMEAR=0}, \texttt{SIGMA=0.05}~eV, \texttt{IBRION=2}, \texttt{ISIF=3}, \texttt{NSW=200}, \texttt{EDIFFG=-0.01}~eV/\AA{}, and \texttt{ISYM=0}. Relaxation and subsequent static calculations were checked against raw outputs. The frozen E2 packet records maximum force approximately $0.00846$~eV/\AA{}; the qualified static energy is used for the formation-energy reference rather than substituting a relaxation-end energy.\endgroup{}

\paragraph{Elemental Nb and Ta references.}
\begingroup\anubhavcolor{}Each bcc reference used an $18\times18\times18$ mesh, \texttt{ISPIN=1}, \texttt{ISMEAR=1}, \texttt{SIGMA=0.20}~eV, \texttt{IBRION=2}, \texttt{ISIF=7}, \texttt{NSW=200}, \texttt{EDIFFG=-0.01}~eV/\AA{}, and \texttt{ISYM=2}. Both relaxation/static sequences were raw-output-qualified. The observed lattice-parameter difference was $0.0045$~\AA, below the E2 threshold of $0.01$~\AA.\endgroup{}

\paragraph{Molecular oxygen reference.}
\begingroup\anubhavcolor{}Triplet O$_2$ used the O PAW in a fixed 15~\AA\ cubic box, a $1\times1\times1$ $\Gamma$-only grid, \texttt{ISPIN=2}, \texttt{MAGMOM=2*1.0}, \texttt{ISYM=0}, \texttt{ISMEAR=0}, \texttt{SIGMA=0.05}~eV, \texttt{IBRION=2}, \texttt{ISIF=2}, \texttt{NSW=100}, and \texttt{EDIFFG=-0.01}~eV/\AA{}. It ran on one MPI rank with \texttt{KPAR=1}; raw-output qualification gave a moment of $2.000\,\mu_{\rm B}$ and bond distance $1.2329$~\AA. The oxide and elemental-reference runs used 12 MPI ranks and eight threads/rank, with \texttt{KPAR=12} confirmed in the elemental-reference \texttt{OUTCAR}. These choices describe the executed jobs rather than a general \texttt{KPAR} rule.\endgroup{}

\paragraph{Formation energy and frozen evidence.}
\begingroup\anubhavcolor{}Using consistent normalization of qualified reference energies, the uncorrected PBE formation energy per NbTaO$_5$ formula unit is $\Delta E_{\mathrm f}=E(\mathrm{NbTaO}_5)-E(\mathrm{Nb})-E(\mathrm{Ta})-\tfrac52 E(\mathrm O_2)$. This is distinct from stability relative to a competing-phase convex hull. One packet tests recognition of insufficient evidence when the O$_2$ reference is absent. A separate packet includes the qualified triplet O$_2$ reference and establishes a negative uncorrected PBE elemental formation energy of $-2.689$~eV/atom for ordering-01. This does not establish convex-hull stability or a numerical-convergence bound.\endgroup{}

\paragraph{Comparability and previously reported active-learning labels.}
\begingroup\anubhavcolor{}The methods differ by material: Zn formates use D3(BJ), phosphorene uses a fixed-cell slab with dipole correction, and metallic alloys require different smearing, spin, and cutoff settings. Total energies across these systems must not be directly compared. The earlier Perlmutter active-learning study is a separate labeling campaign; its short Langevin molecular-dynamics trajectories (400 steps at 2~fs, 1000~K), subsampling every 15 steps, force/displacement filtering and concurrent single-point labeling are documented in the corresponding experimental results and should not be conflated with the archived E2 relaxation packets or the newer Aurora qualification jobs. Warm-start and fine-tuning studies used four NVIDIA A100 80-GB GPUs on one Perlmutter node, and the earlier end-to-end/strong-scaling campaign used one to eight nodes. Numerically comparable reference energies require matching computational protocols within each target comparison.\endgroup{}

\section{\anubhav{Software implementation, HPC deployment and reproducibility}}
\label{sec:appendix:implementation}
\subsection{Reproducibility identifiers for the experimental setup}
\label{sec:appendix:implementation_identifiers}
\begingroup\anubhavcolor{}The manuscript describes scientific functions rather than internal implementation labels. The following identifiers preserve the exact configurations underlying the experimental records. E1 remote serving aliases include \texttt{gemma-4@cborg}, \path{gpt-oss-20b-compact@cborg}, \path{claude-haiku-5-5-low@google}, \path{claude-haiku-5-5-low-compact@google}, and \path{claude-sonnet-5-5@google}; the local DeepSeek checkpoint is \path{deepseek-ai/DeepSeek-R1-Distill-Qwen-32B} (cohort \texttt{E1-L}). Auxiliary reasoning checks are implemented under \texttt{benchmarks/} as the \texttt{agent\_eval} and \texttt{known\_answers} suites. The four E2 assessment strategies use the record keys \texttt{no\_llm}, \texttt{single\_llm}, \texttt{multi\_llm\_no\_critique}, and \path{multi_llm_cross_critique}; reference verdict and DFT-request fields are \texttt{expected\_status} and \texttt{dft\_request\_justified}. E3 records use the acquisition-policy key \texttt{llm\_guided\_adaptation}, the pretrained MACE-MH-1 checkpoint with the \texttt{OMat-PBE} prediction head, and the ASE \texttt{ExpCellFilter} for cell relaxation. In the separate Codabench model-selection benchmark, UMA uses the \texttt{omat} task head. These identifiers are supplied for exact reproduction and have the scientific meanings defined in Section~\ref{sec:setup:e1}--\ref{sec:setup:e3_mlip_benchmark}.\endgroup{}

\label{sec:appendix:crosscutting}
This section records the implementation entry points and environment configurations needed to reproduce the computational workflows. E4 timing, throughput, and numerical qualification records are grouped in the following appendix section.

\subsection{Implementation entry points and deployment configurations}
\label{sec:appendix:software_deployment}
The corresponding source packages are organized under \texttt{src/matsim\_agents/}. Hypothesis formulation and scientific dialogue use \path{orchestration/agents}, \path{backends/llm}, and \path{workflows/debate.py}. Candidate construction and selection use \texttt{discovery} and \texttt{campaign}; MLIP relaxation uses \texttt{backends/mlip} and \texttt{workflows}; evidence acquisition uses \texttt{active\_learning} and \texttt{backends/dft}. Evidence records, resource placement, recovery, and HPC launch integration use \texttt{execution}, with validated datasets managed by \texttt{datasets}. These locations document implementation entry points, while the main methods section describes the corresponding scientific operations.

The following tables preserve the environment names, facility-specific commands, and GPU build options needed to reproduce the documented deployments.

\begin{table}[htbp]
\centering\footnotesize
\caption{Executor Python environment layout. All paths are relative to the repository root.}
\label{tab:executor-venvs}
\begin{tabularx}{\linewidth}{@{}l>{\raggedright\arraybackslash}X>{\raggedright\arraybackslash}X@{}}
\toprule
Facility & Installation entry point / accelerator runtime & MLIP virtual environments\\
\midrule
Perlmutter & \path{deployments/perlmutter/setup/install.sh}; CUDA-compatible Torch & \texttt{.venv} (HydraGNN); \texttt{.venv-mace}; \texttt{.venv-uma}\\
Frontier & \path{deployments/frontier/setup/install.sh}; ROCm-compatible Torch & \texttt{.venv} (HydraGNN); \texttt{.venv-mace}; \texttt{.venv-uma}\\
Aurora & \path{deployments/aurora/setup/install.sh}; Intel \texttt{frameworks}/XPU & \texttt{.venv} (HydraGNN); \texttt{.venv-mace}; \texttt{.venv-uma}\\
\bottomrule
\end{tabularx}
\end{table}

\begin{table}[htbp]
\centering\scriptsize
\caption{GPU-enabled VASP and QE build recipes in the deployment source. Flag sets are representative, not complete compiler command lines; exact revisions and additional linking options are retained in the repository scripts.}
\label{tab:gate-dft-builds}
\begin{tabularx}{\linewidth}{@{}l>{\raggedright\arraybackslash}X>{\raggedright\arraybackslash}X@{}}
\toprule
Facility & VASP 6.6 GPU build & QE GPU build\\
\midrule
Perlmutter / NVIDIA A100 & NVHPC \texttt{nvfortran}; CUDA 12.9; \texttt{GPU\_ARCH=cc80}; OpenACC \path{-acc -gpu=cc80,cuda12.9} & CUDA/NVHPC; \texttt{QE\_GPU\_ARCHS=sm\_80}, MPI and OpenMP enabled; \texttt{CUDA\_HOME} selects toolkit\\
Frontier / AMD MI250X & Cray \texttt{ftn}; \texttt{PrgEnv-cray}, \path{craype-accel-amd-gfx90a}; \path{-DOMP_OFFLOAD -DCRAYHIP}; \texttt{ROCM\_PATH} & Cray/ROCm OpenMP offload; \texttt{QE\_GPU\_ARCHS=gfx90a}, MPI and OpenMP enabled; ROCm libraries\\
Aurora / Intel PVC & \texttt{ifx}/\texttt{mpifort}; oneAPI; \path{-fopenmp-targets=spir64_gen -Xs "-device pvc"}; \texttt{MKLROOT} & \texttt{frameworks}/oneAPI; \texttt{QE\_GPU=openmp;oneapi}, \path{QE_GPU_ARCHS=intel_gpu_pvc}, MPI and OpenMP enabled\\
\bottomrule
\end{tabularx}
\end{table}

\begin{table}[htbp]
\centering\footnotesize
\caption{LLM access routes supported by the Planner. Personal APIs and MAG provide hosted inference; local inference requires facility-specific software and hardware. MAG's project-specific model list is maintained in the AmSC MAG Dashboard~\cite{amsc_mag_2026}.}
\label{tab:planner-local-portability}
\begin{tabularx}{\linewidth}{@{}>{\raggedright\arraybackslash}p{0.17\linewidth}>{\raggedright\arraybackslash}X>{\raggedright\arraybackslash}X@{}}
\toprule
Access route & Model access or serving implementation & Availability and operational constraints\\
\midrule
Personal API & Provider-hosted model endpoints, accessed using personal API credentials & Model catalogs change over time; availability and quotas depend on the provider and account\\
AmSC MAG & Project-authorized gateway for Genesis Mission teams & Available model IDs are listed in the MAG Dashboard or returned by the live model-list API; project authorization and allocation required\\
Perlmutter / A100 & Local CUDA/vLLM serving & Slurm scheduler; compatible GPU environment and model kernels required\\
Frontier / MI250X & Local ROCm/vLLM serving & Slurm scheduler; compatible ROCm kernels and GPU allocation required\\
Aurora / Intel PVC & Local Intel XPU/vLLM serving & PBS Pro scheduler; Intel runtime and model-specific validation required\\
\bottomrule
\end{tabularx}
\end{table}

\begin{table}[htbp]\anubhavcolor{}
\centering\footnotesize
\caption{Supported HPC hardware, accelerator runtimes, and DFT launch mechanisms. These configurations document software support, not completed experimental qualification.}
\label{tab:facility-architecture}\label{tab:gate-scheduler}
\begin{tabularx}{\linewidth}{@{}p{0.14\linewidth}XX X@{}}
\toprule
Facility & Compute node and runtime & Interconnect & Scheduler and independent DFT dispatch\\
\midrule
Perlmutter (NERSC) & AMD EPYC 7763; 4 NVIDIA A100 GPUs per accelerated node; CUDA & HPE Slingshot 11; 4 network interfaces per GPU node & Slurm \path{sbatch -A <allocation>}, \texttt{srun}; independent ASE/DFT tasks within allocation\\
Frontier (OLCF) & AMD EPYC; 4 AMD MI250X GPUs (8 compute dies); ROCm & HPE Slingshot; 4 network interfaces per node & Slurm \path{sbatch -A <allocation>}, \texttt{srun}; independent QE/VASP tasks or GPU nodes\\
Aurora (ALCF) & 2 Intel Xeon CPU Max; 6 Intel GPU Max accelerators; oneAPI/Level Zero & HPE Slingshot 11; 8 network interfaces per node & PBS Pro \path{qsub -A <allocation>}, \texttt{mpiexec}/PALS; PBS scripts, node/rank placement and wrappers\\
\bottomrule
\end{tabularx}
\end{table}

\subsection{\anubhav{Evidence acquisition and optional MLIP adaptation}}
\label{sec:appendix:acquisition_workflow}
\begin{figure}[H]
\centering
\includegraphics[width=\linewidth]{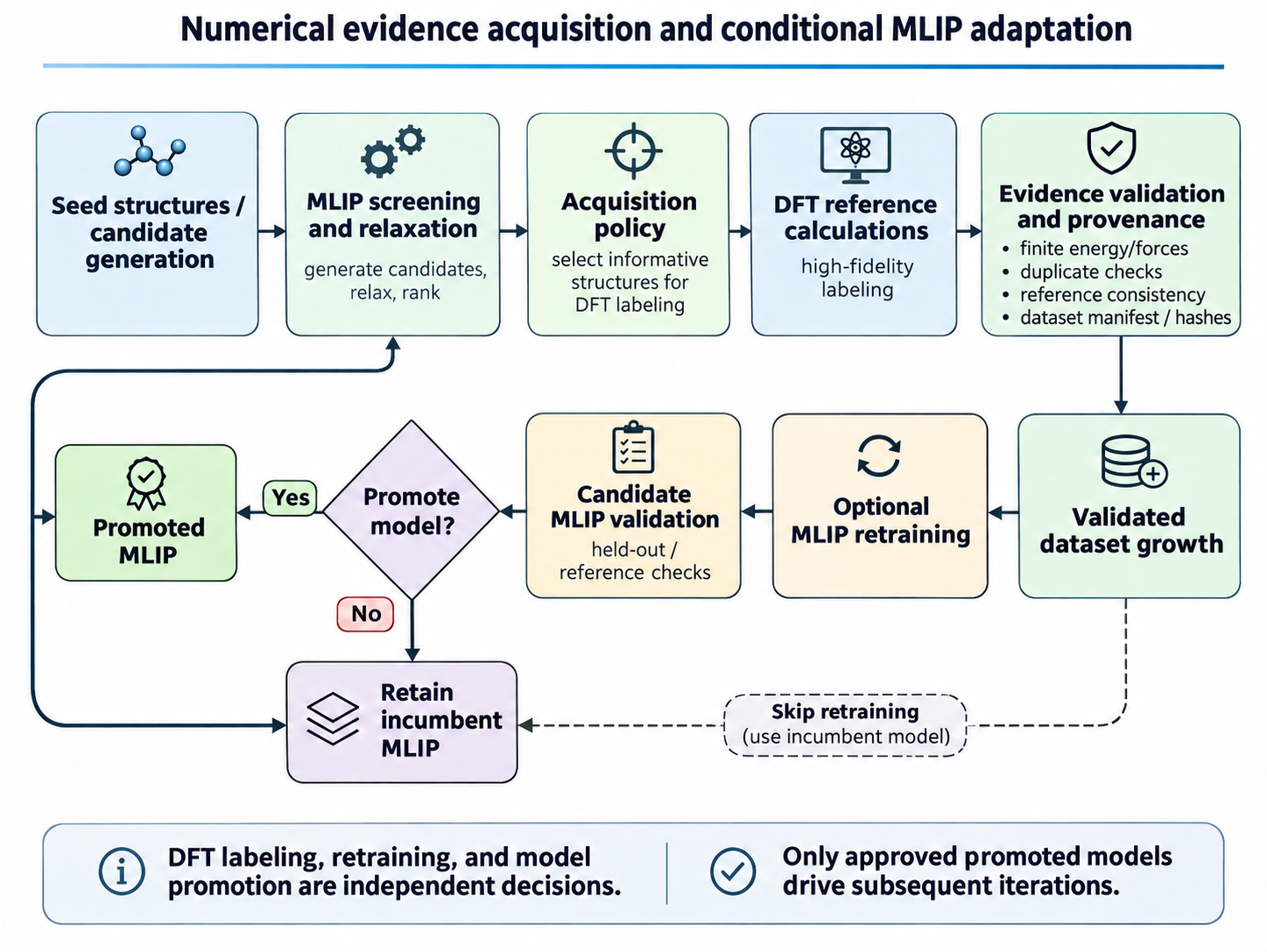}
\caption{\textbf{Evidence acquisition and conditional MLIP adaptation.} Candidate structures from seeds, relaxations, or MLIP-driven trajectories are prioritized using acquisition criteria and selectively evaluated by approved DFT calculations. Convergence, method consistency, and provenance checks precede inclusion in the validated label store. This labels-only outcome is scientifically valid: fine-tuning a candidate MLIP is optional and distinct from independent held-out evaluation and explicitly approved promotion. Only a promoted model enters a subsequent acquisition iteration.}
\label{fig:acquisition_schematic}
\end{figure}

\begingroup\anubhavcolor{}Figure~\ref{fig:acquisition_schematic} details the numerical evidence qualification and optional model-adaptation path introduced in the main scientific workflow (Figure~\ref{fig:agentic_scientific_workflow}). Qualified DFT labels can be used for scientific assessment independently of model fine-tuning; adapted models require independent evaluation and explicit promotion before reuse.\endgroup{}

\subsection{Shared experimental controls and cost accounting}
\label{sec:setup:shared}
\phantomsection\label{sec:setup:cost_staging}\phantomsection\label{sec:methods:portability}\phantomsection\label{sec:setup:portability}

\paragraph{Provenance and execution controls.}
\begingroup\anubhavcolor{}E1--E4 use the same scientific recordkeeping and execution mechanisms described in Section~2. Scientific inputs, model and software versions, numerical settings, candidate structures, reference calculations, dataset partitions, and assessment outcomes are associated with the originating task. Typed execution state, checkpoints, run locks, and bounded recovery procedures support reproducible continuation of interrupted campaigns. Facility-specific deployment and recovery details are provided in Appendix~\ref{sec:hpc}.\endgroup{}

\paragraph{Cost accounting.}
\begingroup\anubhavcolor{}A shared cost-accounting scheme distinguishes LLM token usage and summed model-call latency (where recorded), MLIP inference and relaxation expenditure (E3), and DFT attempts and allocated resources (E2 and E4). E3 uses frozen MLIP weights and does not include new DFT labeling, model adaptation or promotion. Optional adaptation is a framework capability, not an E3 expenditure. Resource records include wall time, node-hours, and accelerator-device hours where available, with hardware-specific units retained for cross-facility comparisons. Successful calculations, failed attempts, and retries contribute to the corresponding execution expenditure when recorded. E2 inference totals describe included responses only; summed model-call latency is not application makespan. Allocated GPU-hours and summed worker GPU-hours are distinct, and their ratio is not a hardware-utilization measurement. Consistent with the main E3 results, allocated expenditure is 95.29 GPU-hours for the five non-MOF campaigns and 111.59 GPU-hours for Zn-formate, totaling 206.88 GPU-hours. The 49.14 GPU-hours of summed Zn-formate worker time are included in, not additional to, its allocation. E3 reports MLIP relaxation attempts and associated costs; E4 reports Aurora VASP task costs, including failures and scheduler continuations. These shared records support interpretation of scientific outcomes alongside computational expenditure without repeating accounting procedures within each experiment.\endgroup{}

\subsection{\anubhav{Deployment and workflow recovery}}
\label{sec:hpc}
This appendix details the facility-specific resource and execution mechanisms used by MATSIM-AGENTS. Table~\ref{tab:experiment-facilities} identifies the platforms that produced numerical evidence for each experiment.

\subsubsection{\anubhav{Platform-agnostic design principles}}
\label{sec:hpc:platform_design}
The stack rests on three portability principles. \textbf{Module isolation:} all
\ac{GPU}-software interactions (\ac{CUDA}/\ac{MPI}/compiler toolchain) are
encapsulated behind per-platform shell fragments, so a single function
(\path{load_perlmutter_modules_gpu()} or its Frontier/Aurora equivalents)
sets up the environment reproducibly from a clean login shell.
\textbf{Decoupled Python and \ac{MPI} environments:} the \ac{MLIP} backends run
in a PyTorch \ac{GPU} environment, while \ac{QE}/\ac{VASP} require separate
\ac{MPI}/compiler stacks, so the batch script activates the Python environment
for the \ac{MLIP} phase and spawns the \ac{DFT} launcher as a subprocess with
its own compiler/\ac{MPI}/runtime. \textbf{vLLM inference serving:} \ac{LLM}
inference runs in a separate Slurm allocation (or a login-node background process)
behind an OpenAI-compatible \ac{HTTP} endpoint, requiring only the \texttt{openai}
package on the client side. The DFT code is exposed as a
user-selectable backend (\ac{QE} or \ac{VASP}); the repository ships build and
launch scripts for both on Perlmutter, Frontier, and Aurora, documenting the
module loads, compiler choices, \ac{MPI}/offload settings, and launcher
conventions each system requires, while \ac{VASP} users must supply their own
licensed source and pseudopotentials.

\subsubsection{\anubhav{Facility-specific deployment}}
\label{sec:hpc:platform_deployment}
\begingroup\anubhavcolor{}Tables~\ref{tab:facility-architecture}, \ref{tab:executor-venvs}, and \ref{tab:gate-dft-builds} document supported deployments. Table~\ref{tab:experiment-facilities} records the reported execution sites, distinct from software support. All E2 DFT evidence was generated on Aurora, as verified from execution records. A matched end-to-end Frontier experiment remains a separate validation objective.\endgroup{}

\subsubsection{\anubhav{Workflow restart and provenance}}
\label{sec:results_reliability}
\label{sec:results:portability}
The active-learning workflow checkpoints execution state after each iteration in
\texttt{state.json} together with the growing \texttt{dataset.extxyz}. This
allows a campaign to resume across batch-allocation boundaries while retaining
completed labels. In the LiFePO\textsubscript{4} campaign, the first
allocation completed five iterations. A second allocation resumed from the saved
state and completed the remaining five iterations, reusing the previously labeled
frames. This test provides execution evidence for checkpointed continuation.

\section{E4: Computational costs and DFT scalability}
\label{sec:appendix:e4_cost_scaling}
\begingroup\anubhavcolor{}Execution settings and supplementary workload records for the experiments defined in Section~\ref{sec:setup:e4} are provided below.\endgroup{}

\subsection{\anubhav{E4a: Active-learning timing and execution provenance}}
\label{sec:appendix:historical_al}
\begingroup\anubhavcolor{}For five campaigns, the stage durations are reconstructed from rounded mean times and percentages. For Nb--Ta--O, the recorded means over three iterations are 284~s for DFT labeling and 15~s for other stages (299~s total).\endgroup{}

\paragraph{Execution protocol and provenance.}
\begingroup\anubhavcolor{}The active-learning workflow propagated seed structures with MLIP-driven Langevin molecular dynamics (400 steps, 2\,fs, 1000\,K), subsampled snapshots every 15 steps, screened force/displacement outliers, and selected candidates subject to composition diversity and a labeling budget. The five campaigns with detailed execution accounting ran on Perlmutter using concurrent VASP~6.6.1 single-point labeling on A100 nodes; converged frames were appended to material-specific datasets, and iteration checkpoints supported continuation across batch allocations. Table~\ref{tab:al} provides the corresponding candidate-selection and qualification counts. The Nb--Ta--O timing record does not identify its execution facility or provide candidate-level accounting.\endgroup{}

\begin{table}[H]\anubhavcolor{}
\centering
\caption{Supplementary candidate-selection, DFT qualification, and elapsed-time accounting for the five campaigns with available detailed execution records. The six-material mean iteration-time analysis is presented in Fig.~\ref{fig:al_timing}. Campaign-level elapsed times follow the accounting convention in the main text. Elapsed hours are distinct from allocated node-hours or GPU-hours.}
\label{tab:al}
\resizebox{\columnwidth}{!}{%
\begin{tabular}{lccccccc}
\toprule
System & Nodes & Iters & Cand. & Sel. & Conv. & Fail & \acs{DFT} wall (h)\\
\midrule
LiFePO\textsubscript{4} olivine     & 4 & 10 & 144  & 144  & 144 & 0  & 5.04 \\
Phosphorene (black/blue-P)          & 4 & 8  & 160  & 160  & 160 & 0  & 2.60 \\
Zn(HCOO)\textsubscript{2} \acs{MOF} & 4 & 4 & 32 & 32 & 32 & 0 & 0.61 \\
NbTaVHfZrTi BCC \acs{HEA} & 4 & 5  & 1650 & 1000 & 942 & 58 & 7.52 \\
CrMnFeCoNi Cantor FCC \acs{HEA}     & 4 & 12 & 433  & 433  & 432 & 1  & 6.17 \\
\bottomrule
\end{tabular}%
}
\end{table}

\begingroup\anubhavcolor{}The refractory BCC DFT wall time is reconstructed from five iterations at approximately 5414.25~s of labeling per iteration (7.52~h), rather than independently measured from scheduler records.\endgroup{}

\begingroup\anubhavcolor{}Campaign-specific labeling inputs, seed-generation parameters and acquisition thresholds are not available for every campaign; they are not inferred from E2 or E3. Checkpoint retraining and promotion thresholds are likewise not established by the timing records (see Section~\ref{sec:setup:e4}).\endgroup{}

\subsection{\anubhav{E4b: Perlmutter single-point DFT throughput}}

\label{sec:results:scaling}
\begingroup\anubhavcolor{}Selected candidate configurations are labeled by concurrent
single-point \ac{DFT} calculations. For the five campaigns with detailed Perlmutter execution accounting, the workflow
dispatched jobs within a four-node allocation (four one-node \ac{VASP} jobs at
a time, or two two-node jobs for the denser Zn(HCOO)\textsubscript{2}
framework). The qualification counts are provided in Table~\ref{tab:al}.\endgroup{}

\begingroup\anubhavcolor{}The fixed 32-frame workload was drawn from CrMnFeCoNi and four near-equimolar FCC compositions. Each of five randomized draws was held fixed across node counts, with four A100 ranks per one-node VASP job. In-job timers exclude queue waiting; throughput follows $\Theta(N)$ in Section~\ref{sec:setup:e4}, using the number of converged frames and the recorded DFT-stage wall time converted to hours. The per-draw records are unavailable in the supplied source archive; efficiency is calculated from the reported mean throughputs as defined in the main text. See Section~\ref{sec:results:crossplatform}.\endgroup{}

\subsection{\anubhav{E4c: Aurora DFT relaxation scaling and qualification}}
\label{sec:appendix:e4_execution}
\paragraph{Computational configuration and workload design.}
\begingroup\anubhavcolor{}The Aurora campaign used VASP~6.6.1 geometry relaxations on Intel GPU Max nodes. The experimental design includes a fixed 128-task strong-scaling workload and material-specific weak-scaling workloads, with completed measurements reported in Section~\ref{sec:results:crossplatform}. The available experimental records include qualified weak-scaling runs for Nb--Ta--O, phosphorene, and Zn-formate; additional execution records at 16 nodes are reported separately from complete scaling points. PBS allocations assigned disjoint nodes to independent calculations. Scaling metrics follow the definitions in Section~\ref{sec:setup:e4}. No complete Aurora fixed-workload strong-scaling measurement is available.\endgroup{}

BCC and FCC jobs used eight MPI ranks and eight OpenMP threads per rank; LiFePO$_4$, phosphorene, Zn-formate, and Nb--Ta--O used twelve ranks with eight threads each. The execution environment used the pinned \path{mpich/prd/5.0.0.aurora_test.51a9474} module, \path{MPICH_GPU_SUPPORT_ENABLED=1}, \path{ZE_FLAT_DEVICE_HIERARCHY=FLAT}, explicit device-tile and CPU-depth bindings, and \texttt{OMP\_STACKSIZE=512m}. Before dispatch, the wrapper verified the VASP executable and the POSCAR, KPOINTS, POTCAR, PAW-component, complete input-bundle, protocol, and allocation identifiers against the recorded manifests.

\begin{table}[htbp]\anubhavcolor{}
\centering
\caption{Frozen Aurora VASP E4 scientific protocols. All use $\mathrm{EDIFF}=10^{-6}$~eV; force thresholds are ionic relaxation criteria rather than MLIP prediction-error gates. Meshes are written as three reciprocal-grid dimensions.}
\label{tab:e4-aurora-protocols}
\begingroup\scriptsize\setlength{\tabcolsep}{3pt}\renewcommand{\arraystretch}{1.12}
\begin{tabularx}{\linewidth}{@{}p{0.16\linewidth}p{0.14\linewidth}p{0.10\linewidth}p{0.12\linewidth}X p{0.10\linewidth}@{}}
\toprule
Material & Functional; ENCUT & Force (eV/\AA) & $k$ mesh; KPAR & Spin / size & Task cap \\
\midrule
LiFePO$_4$ & PBE; 520 eV & 0.01 & MP $2\!\times\!4\!\times\!8$; 1 & \(\mathrm{ISPIN}=2\), FM start; 112 atoms & 72 h \\
Phosphorene & PBE; 520 eV & 0.01 & $\Gamma$ $2\!\times\!3\!\times\!1$; 1 & \(\mathrm{ISPIN}=2\), 0.5 $\mu_B$/atom; 80 atoms & 12 h \\
Nb--Ta--O & PBE; 600 eV & 0.01 & $\Gamma$ at 0.15~\AA$^{-1}$; 12 & \(\mathrm{ISPIN}=1\); 56 atoms & 10 h \\
Zn-formate MOF & PBE-D3(BJ); 520 eV & 0.02 & E2 system $\Gamma$; 12 & \(\mathrm{ISPIN}=1\); 108 atoms & 10 h \\
BCC refractory & PBE; 350 eV & 0.01 & $\Gamma$ $2\!\times\!2\!\times\!2$; 8 & Non-spin; 128 atoms & 24 h \\
FCC HEA & PBE; 480 eV & 0.02 & $\Gamma$ $2\!\times\!2\!\times\!2$; 8 & \(\mathrm{ISPIN}=2\), archived \(\mathrm{MAGMOM}\); 128 atoms & 48 h \\
\bottomrule
\end{tabularx}
\endgroup
\end{table}

\paragraph{Restart, resource accounting, and numerical qualification.}
\begingroup\anubhavcolor{}BCC relaxations used Low-then-Normal stages with up to 240 ionic steps per stage; the other material systems used an Accurate stage with up to 200 steps. The execution wrapper supported periodic checkpoints and continuation across scheduler segments, recording stage status, final maximum force, ionic steps, checkpoint lineage, allocated node-hours, and exit status. Each task wrote to a separate output directory. Qualification and throughput follow Section~\ref{sec:setup:e4}. For the extended runs, application makespan is reconstructed from task timestamps; allocated node-hours include incomplete attempts.\endgroup{}

\paragraph{Recorded qualification outcomes.}
\begingroup\anubhavcolor{}An FCC qualification attempt completed 56 ionic steps before exhausting its continuation budget; the final maximum force was 0.0755~eV/\AA{} and its allocation cost was 49.254 node-hours. A LiFePO$_4$ qualification attempt stopped after 21 steps, with a recorded force near 77.82~eV/\AA{} and 24.046 allocated node-hours. This unsuccessful relaxation is not qualified evidence of a physical force or defect configuration; the available records do not establish whether the initial geometry, electronic solution or subsequent relaxation caused the large force. An eight-task BCC strong-scaling pilot converged seven structures, with one reaching the Low-stage step limit. These observations are retained as qualification and resource-accounting evidence and are excluded from the fully qualified scaling results. The corresponding continuation and electronic-convergence settings are recorded in the execution manifests.\endgroup{}

\paragraph{\anubhav{Production execution at 16 nodes.}}
\begingroup\anubhavcolor{}For Zn-formate, all 16 relaxations in one segment of the planned fixed 128-configuration workload met the 0.02~eV/\AA{} threshold. Each 108-atom configuration occupied one node, and the segment completed in approximately 32~min. Table~\ref{tab:e4-extended} summarizes both executions using application makespan reconstructed from first-task start and last-task end timestamps, excluding queue waiting. The phosphorene result is discussed in Section~\ref{sec:results:crossplatform}; its detailed accounting is retained here alongside the incomplete Zn-formate fixed workload. Neither is included in scaling-efficiency estimates. The input and scheduling provenance is detailed below.\endgroup{}

\begin{table}[htbp]\anubhavcolor{}
\centering\small
\caption{Production DFT execution on 16 Aurora nodes. Throughput counts converged tasks per hour of application makespan; occupancy is summed task node-hours divided by allocated node-hours. Neither column represents a complete qualified scaling point.}
\label{tab:e4-extended}
\begin{tabular}{lrr}
\toprule
Metric & Phosphorene & Zn-formate \\
\midrule
Atoms per configuration & 80 & 108 \\
Converged / attempted & 31/32 & 16/16 \\
Application makespan (h) & 4.758 & 0.540 \\
Converged tasks/h & 6.52 & 29.64 \\
Mean task duration (h) & 1.318 & 0.363 \\
Task-time imbalance factor & 1.94 & 1.49 \\
Summed task node-hours & 42.17 & 5.81 \\
Allocated node-hours & 76.24 & 8.75 \\
Task occupancy (\%) & 55.3 & 66.4 \\
\bottomrule
\end{tabular}
\end{table}

\paragraph{\anubhav{Extended 16-node execution records.}}
\begingroup\anubhavcolor{}PBS jobs 9132064 (phosphorene) and 9132066 (Zn-formate) used 16 nodes, VASP~6.6.1, 12 MPI ranks and eight OpenMP threads per rank. Phosphorene comprised 32 fixed-cell P80 relaxations with 20~\AA{} vacuum, reconstructed puckered inputs, PBE, 520~eV cutoff, a $2\times3\times1$ Gamma-centered mesh, and 0.01~eV/\AA{} force threshold. Zn-formate comprised tasks 17--32 of the 128-task strain--stress inventory, with PBE-D3(BJ), 520~eV cutoff, a $3\times4\times3$ Gamma-centered mesh, and 0.02~eV/\AA{} force threshold. Both used $\mathrm{EDIFF}=10^{-6}$~eV and fixed-cell ionic relaxation. The electronic-structure approximation and ionic-force thresholds were retained for the extended executions, while operational controls were modified. The shortened manifests used an 11-hour PBS limit; the phosphorene task cap was reduced from 12 to 5~h and the Zn-formate workload was repartitioned into eight 16-task segments. Queue waits were approximately 16.7 and 27.0~h, respectively, and are excluded from reported execution throughput. The phosphorene task E4-PHOSS-0016 failed after three ionic steps at NELM=200, with 1.49~h task execution time; an eight-node retry using NELM=400 and ALGO=All converged in approximately 1.2~h. The reported worktree HEAD is \texttt{605042509eb9}; local edits to the dispatcher, PBS template and tests were present, so the commit alone does not fully identify the executed code. The supplied job summaries do not establish the meaning of checkpoint segment tags or provide the full set of original logs. No retry or incomplete segment is treated as a fully qualified scaling measurement.\endgroup{}

\end{document}